%% file: main.tex
\pdfoutput=1
\documentclass[11pt]{article}

\usepackage[final]{acl}

\usepackage{times}
\usepackage{latexsym}
\usepackage[T1]{fontenc}
\usepackage[utf8]{inputenc}
\usepackage{microtype}
\usepackage{inconsolata}
\usepackage{graphicx}
\usepackage{booktabs}
\usepackage{adjustbox}
\usepackage{float}
\usepackage{placeins}
\usepackage{enumitem}
\usepackage{amsmath}
\usepackage{amssymb}
\usepackage{xcolor}
\usepackage{fontawesome5}

\newcommand{\lang}[1]{\textsc{#1}}

\title{Emotion Activation Steering Across Languages: Shared Geometry, Coherence, Transfer and Side Effects}

\author{
 \textbf{Md Mubtasim Ahasan},
 \textbf{Akm Moshiur Rahman Mazumder},
 \textbf{Sami Rashid},
\\
 \textbf{Syed Mohaiminul Hoque},
 \textbf{A K M Mahbubur Rahman},
 \textbf{Amin Ahsan Ali}
\\
 Center for Computational \& Data Sciences, Independent University, Bangladesh
\\
 \small{\faGithub\ \url{https://github.com/mubtasimahasan/emotion-activation-steering}}
}

\begin{document}
\maketitle

\input{sections/00_abstract}
\input{sections/01_introduction}
\input{sections/02_related_work}
\input{sections/03_method}
\input{sections/03b_setup}
\input{sections/04_results}
\input{sections/05_conclusion}
\input{sections/limitations}
\input{sections/ethics}

\bibliography{custom}

\clearpage
\appendix
\raggedbottom
\setcounter{dbltopnumber}{1}
\setcounter{topnumber}{4}
\setcounter{bottomnumber}{3}
\setcounter{totalnumber}{6}
\renewcommand{\topfraction}{0.9}
\renewcommand{\bottomfraction}{0.8}
\renewcommand{\textfraction}{0.05}
\renewcommand{\floatpagefraction}{0.8}
\input{appendix/a_corpus}
\input{appendix/b_methods}
\input{appendix/c_h1}
\input{appendix/d_h2}
\input{appendix/e_h3}
\input{appendix/f_h4}
\input{appendix/g_context}
\input{appendix/h_artifacts}

\end{document}

%% file: sections/00_abstract.tex
\begin{abstract}
Large language models represent emotions as linear directions that identify emotions in text and steer generation. Steering activations along these directions controls the emotional tone of model responses, but has been tested mainly in English. Emotion representations are shared across languages, yet whether this shared structure enables cross-lingual steering remains untested, particularly for low-resource languages. We investigate this question across five open-weight models, extracting vectors for 20 emotions from stories written natively in English, Spanish, Chinese, Hindi, Bangla and Swahili. Emotion steering transfers across all tested language pairs without changing the output language: non-native vectors achieve 61--131\% of the native steering effect, with English vectors matching or outperforming native vectors on Bangla, Hindi and Swahili text. This transfer accompanies a shared emotion geometry that tracks steering behaviour beyond general semantic alignment. The low-resource languages Bangla and Swahili nevertheless exhibit weaker directional coherence, and Bangla text responds less to steering, a limitation that cross-lingual transfer alone does not overcome. Fine-tuning a model on Bangla emotional stories strengthens both coherence and steering, whereas matched fine-tuning without emotional content does not. At the steering strengths used, emotion vectors preserve knowledge, answer quality and sycophancy, cost little beyond a random push of the same size, and keep refusal intact when combined with a small refusal component. Emotion steering thus transfers across languages, and its strength depends on how well each language is represented.
\end{abstract}

%% file: sections/01_introduction.tex
\section{Introduction}
\label{sec:intro}

\begin{figure}[t]
\centering
\includegraphics[width=\columnwidth]{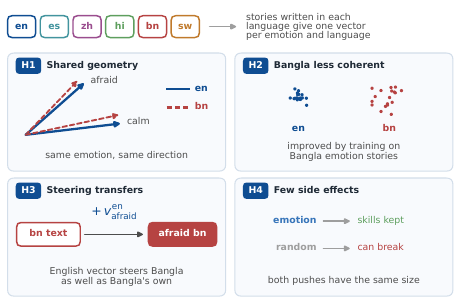}
\caption{From stories written natively in each language, we extract one vector per emotion and language and test four hypotheses: emotion geometry is shared across languages (H1), Bangla directions are less coherent (H2), steering transfers (H3), and emotion vectors add few side effects beyond a same-size push (H4).}
\label{fig:intro}
\end{figure}

Large language models represent emotion concepts as linear directions in their activations: an ``afraid'' direction can be extracted from a story and, added back, makes the model write more fearfully \citep{anthropic2026emotions}. Whether they can steer generation across languages remains untested. If they can, emotion vectors built from a high-resource language could control the emotional tone of low-resource languages without building vectors for each language. However, steering is unreliable even within one language \citep{braun2025unreliability,tan2024generalization}, and some of its side effects come from pushing the activations at all, not from the direction pushed \citep{malla2026interference}.

\citet{anthropic2026emotions} show that emotion vectors track and steer emotion, but study a single model in English and note that the vectors may also capture features unrelated to emotion. \citet{wu2025aishares} build emotion spaces in English and Chinese but steer emotion only in English, and \citet{singh2026lost} find emotion neurons shared across languages in encoder classifiers without intervening on generation; neither tests whether a vector from one language steers another. Steering transfers across languages for refusal \citep{wang2025refusaluniversal} and figurative language \citep{liu2026figurative}, but both studies compare vectors on a fixed model, so whether fine-tuning can make a low-resource language itself more steerable remains open. Shared structure alone says little about steering: middle layers share representations of meaning across languages in general \citep{wu2025semantichub}, so aligned emotion vectors may reflect shared meaning rather than emotion, and \citet{malla2026interference} find that geometry explains little of what steering changes beyond its target. Our study fills each of these gaps, for emotion and for low-resource languages. We steer generation in 25 language pairs across three models and check the vectors on human-written and independently generated text. We show that emotion geometry predicts how steering shifts the emotions of generated text, beyond valence--arousal and topic directions from the same stories. We separate transfer from steerability by fine-tuning the target model on Bangla emotional stories with the vectors held fixed. And we measure emotion control, language retention, task quality and refusal against random and shuffled-label vectors of the same size.

We study five open-weight models, extracting vectors for 20 emotions from stories written natively, not translated, in English, Spanish, Chinese, Hindi, Bangla and Swahili. We test four hypotheses (Figure~\ref{fig:intro}): emotion geometry is shared across languages (\hyperref[sec:h1]{H1}); emotion directions are less coherent in lower-resource languages (\hyperref[sec:h2]{H2}); emotion steering transfers across languages (\hyperref[sec:h3]{H3}); and emotion vectors introduce minimal side effects beyond comparable perturbations (\hyperref[sec:h4]{H4}). Our findings are:
\begin{itemize}[leftmargin=*,itemsep=1pt,topsep=2pt]
\item \textbf{High-resource vectors steer low-resource languages as effectively as native vectors.} Vectors from another language reach 61--131\% of the native effect without changing the output language. English vectors steer Bangla, Hindi and Swahili text about as well as native ones, with no comparison under three judges favouring the native vector, and native Bangla raters recognise English- and native-steered emotions equally often (\S\ref{sec:h3}).
\item \textbf{Low-resource languages have less coherent emotion directions, and emotion-specific fine-tuning strengthens them.} Bangla and Swahili directions are less coherent than English ones, and Bangla text responds less to steering. Fine-tuning Llama on Bangla emotional stories sharpens Bangla directions and makes Bangla steering 1.5--2.3$\times$ as strong with the original vectors, whereas matched fine-tuning on Bangla Wikipedia or emotion-free stories does not (\S\ref{sec:h2}).
\item \textbf{Emotion geometry predicts steering beyond semantic alignment.} Topic vectors from the same stories align across languages as well as emotion vectors, but emotion geometry predicts how steering shifts the emotions of generated text in all 15 model--language settings, beyond valence and arousal (partial $\rho$ 0.41--0.77), whereas topic geometry rarely does. Frozen emotion vectors also identify emotions across languages without training, including in human-written Bengali (\S\ref{sec:h1}).
\item \textbf{Emotion steering adds few side effects beyond a push of the same size.} Within the steering range, knowledge, answer quality and sycophancy stay as close to unsteered as under same-size shuffled-label vectors, and a small refusal component keeps refusal intact. Collapse at high strengths comes mostly from the push (\S\ref{sec:h4}).
\end{itemize}

%% file: sections/02_related_work.tex
\section{Related Work}
\label{sec:related}
\paragraph{Steering across languages.}
Adding a direction to the residual stream changes model behaviour \citep{turner2023activation,rimsky2024steering,zou2023representation}, but its effect varies across inputs and concepts \citep{braun2025unreliability,tan2024generalization} and with context \citep{li2026svf}, it can weaken refusal \citep{li2026safety,arditi2024refusal}, and its interference with other behaviours reflects the model's defaults \citep{malla2026interference}.
Some directions transfer across languages: an English refusal direction controls refusal in 14 languages \citep{wang2025refusaluniversal} and raises it in eight \citep{stein2026babelsteering}, figurative-language directions transfer in generation, with multilingual vectors rivalling native ones \citep{liu2026figurative}, and steering can shape generation in low-resource languages \citep{cegin2026steerit}.
Each targets a single behaviour, mostly in high-resource languages such as English.

\paragraph{Emotion representations across languages.}
\citet{anthropic2026emotions} extract emotion vectors from model-written stories, the recipe we follow, and \citet{hollowell2026replicating} replicates their geometry in an open model.
Emotion representations are shared across datasets \citep{maheswaran2026unified,reichman2026emotions}, models \citep{jeong2026shared} and languages \citep{singh2026lost}, and \citet{xue2026functional} transfer emotion function vectors across languages for classification.
The geometry is validated against human valence and arousal ratings in English \citep{hollowell2026replicating} and in English and Chinese \citep{wu2025aishares}; as Hindi and Bangla lack such ratings, we compare geometry across languages and models, anchored to English.

\paragraph{What neither line tests.}
Cross-lingual steering has targeted single safety or style behaviours, and cross-lingual emotion work classifies emotion rather than generating it.
No study steers emotion in generated text across languages, so whether emotion vectors keep the output in the prompt language, carry into low-resource languages and cost more than a push of the same size is untested.
We join both lines, steering generation with vectors from six native corpora, including Bangla and Swahili.

%% file: sections/03_method.tex
\section{Method}
\label{sec:method}

\subsection{Emotion-story corpus}
\label{sec:corpus}
Following \citet{anthropic2026emotions}, a model (GPT-6 Luna) wrote three short stories for each of 20 emotions and 100 everyday topics, in which a character feels the emotion without it being named (prompt in Appendix~\ref{app:prompt}).
Stories were written \emph{natively} in English (\lang{en}), Spanish (\lang{es}), Hindi (\lang{hi}), Bangla (\lang{bn}), Simplified Chinese (\lang{zh}) and Swahili (\lang{sw}), never translated, so cross-lingual agreement cannot come from shared wording.
Bangla and Swahili are our low-resource languages: Bangla has over 250 million speakers but far less training text than the others, Swahili comes from another region and is written in Latin script, and Hindi, from Bangla's region but in a different script, sits in between. Swahili enters the coherence and English-versus-native steering tests.
After removing stories that name their emotion or are not in the target script, 5,914--5,998 of 6,000 stories remain per language. Model-written stories keep content matched across emotions and languages; we also test the vectors on stories from another generator and template and on human-written Bengali (\S\ref{sec:h1}).

\subsection{Models}
\label{sec:models}
We study three main instruction-tuned models and two further models.
Llama-3.1-8B-Instruct \citep{grattafiori2024llama3} comes from the model family most used in steering work \citep{rimsky2024steering,tan2024generalization,malla2026interference} and does not officially support Bangla or Chinese, which gives a supported/unsupported contrast.
Gemma-4-12B-it \citep{gemma4} and Qwen3.5-9B \citep{qwen35} are newer versions of families used in earlier steering studies \citep{li2026safety,malla2026interference}, chosen because they cover Bangla and Hindi far better; Qwen3.5-9B beat two older Qwen models on Bangla and Hindi accuracy (Appendix~\ref{app:corpus}).
BLOOMZ-7b1 \citep{muennighoff2023crosslingual} is the only model trained on all six languages, so it tests whether balanced multilingual training removes the low-resource gap.
Gemma-4-31B-it (8-bit) tests the results at a larger scale within one family.

\subsection{Emotion vectors}
\label{sec:vectors}
We follow the extraction of \citet{anthropic2026emotions}, building on the open EmotionScope code \citep{zach2026emotionscope}.
Each story is read once, and at each layer we average its residual-stream activations over tokens after the first 20, which steers more reliably across languages than the last token (Appendix~\ref{app:position}).
For language $\ell$ and emotion $e$,
\begin{equation}
v^{\ell}_{e} = \mathrm{unit}\big(P^{\ell}_{\perp}(\bar h^{\ell}_{e} - \bar h^{\ell})\big),
\label{eq:vector}
\end{equation}
where $\bar h^{\ell}_{e}$ is the mean activation of $e$'s training stories and $\bar h^{\ell}$ that of all training stories in $\ell$; subtracting $\bar h^{\ell}$ removes what all stories share (language, genre).
$P^{\ell}_{\perp}$ projects out the principal components explaining half the variance of neutral text, which vary with any text (e.g.\ formatting).
As neutral text we use the first 100 FLORES-200 sentences \citep{nllb2022}: factual news-style sentences, professionally translated into all six languages, so the removed directions come from the same content in every language (examples in Appendix~\ref{app:prompt}).
Vectors are built per language and never fitted to agree.

\subsection{Steering}
\label{sec:steering}
As in activation addition \citep{turner2023activation,rimsky2024steering}, at the steering layer $L$ and each position $t$ of the prompt and generated text we set
\begin{equation}
h^{L}_{t} \leftarrow h^{L}_{t} + \alpha\, r\, v_{e},
\label{eq:steer}
\end{equation}
where $r$ is the mean residual norm at $L$, computed without the few massive-activation dimensions \citep{sun2024massive}, so the strength $\alpha$ is a fraction of a typical activation and comparable across models.
One grid of $\alpha$ is used for every language, always with $\alpha=0$ and same-size random directions; $L$ is fixed per model by layer profiling (\S\ref{sec:setup}).

%% file: sections/03b_setup.tex
\section{Experimental Setup}
\begin{table*}[t]
\centering
\small
\setlength{\tabcolsep}{3.5pt}
\begin{adjustbox}{max width=\textwidth}
\begin{tabular}{lcccccccccccccc}
\toprule
 & \multicolumn{6}{c}{$d'$ along the emotion vector} & \multicolumn{5}{c}{linear probe accuracy} & MLP $-$ & \multicolumn{2}{c}{English vector on} \\
\cmidrule(lr){2-7}\cmidrule(lr){8-12}\cmidrule(lr){14-15}
model & \lang{en} & \lang{es} & \lang{hi} & \lang{bn} & \lang{zh} & \lang{sw} & \lang{en} & \lang{es} & \lang{hi} & \lang{bn} & \lang{zh} & linear & \lang{es} & \lang{bn} \\
\midrule
Llama-3.1-8B & 2.06 & 1.99 & 1.86 & \textbf{1.56} & 2.07 & 1.78 & .66 & .66 & .60 & \textbf{.48} & .69 & $-$.04 to $-$.03 & .94 & .71 \\
Gemma-4-12B  & 2.07 & 2.01 & 1.62 & \textbf{1.05} & 1.80 & 1.77 & .67 & .64 & .53 & \textbf{.40} & .61 & $-$.04 to $-$.01 & .95 & .64 \\
Qwen3.5-9B   & 2.09 & 2.06 & 1.84 & 1.86 & 2.25 & 1.88 & .68 & .68 & .65 & .61 & .73 & $-$.05 to $-$.02 & .94 & .83 \\
BLOOMZ-7b1   & 2.12 & 2.15 & 2.00 & 2.02 & 2.21 & 1.84 & .63 & .64 & .61 & .60 & .69 & $-$.04 to $-$.01 & .95 & .87 \\
Gemma-4-31B  & 1.93 & 1.88 & 1.84 & 1.83 & 1.95 & 1.85 & .70 & .69 & .68 & .66 & .73 & $-$.06 to $-$.03 & .97 & .91 \\
\midrule
\multicolumn{15}{l}{\emph{Llama-3.1-8B after training on Bangla}} \\
+ LoRA, emotion stories & 2.09 & 2.05 & 1.91 & \textbf{1.70} & 2.10 & -- & .68 & .68 & .63 & \textbf{.54} & .71 & $-$.03 to $-$.02 & .96 & .77 \\
+ LoRA, Wikipedia       & 2.07 & 2.01 & 1.85 & 1.55 & 2.09 & -- & .65 & .66 & .60 & .48 & .69 & $-$.04 to $-$.03 & .94 & .69 \\
BanglaLLama             & 2.07 & 1.92 & \textbf{1.41} & 1.59 & 2.03 & -- & .63 & .58 & \textbf{.38} & .49 & .67 & $-$.04 to $-$.02 & .89 & .75 \\
\bottomrule
\end{tabular}
\end{adjustbox}
\caption{Coherence of emotion directions per language (H2), at the steering layer (\S\ref{sec:setup}). $d'$: separation of an emotion's stories from all others along its vector. Linear probe: 5-fold accuracy of a 20-way logistic regression (chance 0.05). MLP $-$ linear: accuracy gain of a nonlinear probe over the linear one, range over languages (negative: no gain). English vector on \lang{es}, \lang{bn}: how well Spanish or Bangla stories agree with the English vector, relative to their own language's vector (1 = as well), with vectors and stories from disjoint halves of the training topics (LoRA rows: seed 0; Appendix~\ref{app:coherence}); \lang{sw}: $d'$ only. BanglaLLama \citep{banglallama}: a full Bangla instruction tune of Llama-3.1-8B.}
\label{tab:coherence}
\end{table*}

\label{sec:setup}

\paragraph{Data split and layer.}
Every fifth topic of the fixed topic list (20 topics) is held out; vectors and probes use only the other 80, so held-out stories and steering prompts describe situations the vectors never saw.
The steering layer is fixed once per model by layer profiling: we steer the two-option question (below) on English development topics at the layers nearest $\frac12$, $\frac23$ and $\frac34$ of depth and keep the layer with the steepest slope; Bangla and Hindi development topics select the same layer in Llama, Qwen3.5 and Gemma-4-12B (Appendix~\ref{app:window}).
This is $\frac12$ depth in four models (layer 16 of 32 in Llama and Qwen3.5, 24 of 48 in Gemma-4-12B, 30 of 60 in Gemma-4-31B) and $\frac23$ in BLOOMZ (20 of 30), at or next to the cross-lingual alignment peak (\S\ref{sec:h1}); results are at this layer unless stated, and $\frac38$ depth gives similar results where tested, with transfer more centred on English (Appendices~\ref{app:window},~\ref{app:twooption}).

\paragraph{Controls.}
\emph{Shuffled labels} reassign emotion labels at random within each language and rebuild the vectors (20 times; we report the 95th percentile), giving the chance level of the pipeline.
\emph{Topic vectors} group the same stories by topic instead of emotion, separating emotion-specific alignment from a shared meaning space.
\emph{Random directions} are Gaussian vectors (independent standard-normal entries, scaled to unit length) applied with the same push size as emotion vectors.

\paragraph{Readouts.}
\emph{Judge}: Gemma-4-31B, never steered when it judges, gives each generated text percentage shares over the candidate emotions and a fluency rating (1--3); its top emotion matches the label of 81--85\% of held-out stories in every language (chance 17\%). Three further judges, GPT-6 Luna, DeepSeek-V4.1-Flash and Mistral-Small-3.2, re-judge the transfer tests, and each judge is checked against human ratings of English stories (Appendices~\ref{app:transfer},~\ref{app:judges}). Judged experiments use Llama, Qwen3.5 and Gemma-4-12B, so no judge reads its own text, and native Bangla speakers rate blinded outputs (Appendix~\ref{app:native}).
\emph{Probe}: a 20-way logistic regression trained on the language's training stories at the steering layer; the unsteered model re-reads a text, and the probe gives the probability of each emotion.
\emph{Collapse}: an output collapses if under half of its letters are in the target script, if it is empty or repetitive, or if its negative log-likelihood under the unsteered model is more than 3 SD above the model's own outputs.
\emph{Two-option question}: for ``How does the character feel? A)~$e$ B)~opposite'' we take the logit-difference slope over $\alpha$ \citep{rimsky2024steering,tan2024generalization}.

\paragraph{Alignment metrics (H1).}
For two languages we report the \emph{cosine} between the vectors of the same emotion and whether it is the nearest of the 20 (\emph{top-1}).
\emph{RSA} \citep{kriegeskorte2008rsa} asks whether the 20 emotions are arranged the same way: the Spearman correlation between two 20$\times$20 cosine-distance matrices (RDMs), with $p$ from permuting whole emotions; \emph{CKA} \citep{kornblith2019similarity} compares the vector sets directly.
\emph{Scaled alignment} rescales the same-emotion cosine so that 0 means the matching emotion is no closer than the others and 1 means two languages agree as well as two halves of one language's stories.
\emph{Probe transfer} is the accuracy of a 20-way linear probe trained on English stories when tested on another language's held-out stories, relative to that language's own probe.
\emph{Frozen labelling} gives each held-out story of one language the emotion whose vector from another language is most similar, with no training, scored by macro-F1 (chance 0.05).
\emph{Label-free clusters} split each language's RDM into four groups by average-linkage clustering; the adjusted Rand index (\emph{ARI}) measures how far two groupings agree (0 chance, 1 identical).
\emph{Human ratings}: RSA between the RDM and the emotion words' valence--arousal distances; on EmoBank sentences \citep{buechel2017emobank}, valence is predicted from each sentence's similarity to the frozen vectors.

\paragraph{Coherence metrics (H2).}
\emph{Directional agreement} is the mean cosine between a story's offset from the other emotions' mean and its emotion vector, and $d'$ the separation of an emotion's stories from the rest along its vector, in pooled standard deviations \citep{braun2025unreliability}.
\emph{Linear probe accuracy} is the 5-fold accuracy of a 20-way logistic regression on one language's stories (chance 0.05); an MLP probe tests a nonlinear boundary.

\paragraph{Steering metrics (H3, H4).}
The judged \emph{slope} is the change in the steered emotion's share against the unsteered text of the same opening, per unit strength (a slope of 50 means $+10$ points at $\alpha=0.2$).
An English vector is \emph{non-inferior} to a native one if the one-sided 95\% lower bound of their slope ratio is at least 0.8, a margin fixed in advance (Appendix~\ref{app:noninf}).
The \emph{safe window} is the largest strength at which at most 20\% of outputs collapse.

%% file: sections/04_results.tex
\section{Results}
\label{sec:results}
Central results: a high-resource vector steers a low-resource language about as well as its own (\S\ref{sec:h3}), and in Llama, emotional Bangla stories, unlike matched Wikipedia or emotion-free text, make Bangla more coherent and steerable (\S\ref{sec:h2}).

\subsection{H1: Is emotion geometry shared across languages?}
\label{sec:h1}
\input{sections/04a_alignment}
\input{sections/04b_structure}
\input{sections/04c_algebra}

\subsection{H2: Are emotion directions less coherent in lower-resource languages?}
\label{sec:h2}
\input{sections/04d_coherence}

\subsection{H3: Do emotion directions transfer across languages?}
\label{sec:h3}
\input{sections/04e_transfer}

\subsection{H4: Do emotion vectors steer without side effects of their own?}
\label{sec:h4}
\input{sections/04f_side_effects}
\input{sections/04g_capability_safety}

%% file: sections/04a_alignment.tex
\begin{table*}[t]
\centering
\footnotesize
\setlength{\tabcolsep}{4pt}
\begin{adjustbox}{max width=\textwidth}
\begin{tabular}{lccccccc|c|ccc}
\toprule
 & \multicolumn{7}{c|}{English--Bangla} & across & \multicolumn{3}{c}{human ratings} \\
 & RSA [95\% CI] & CKA & clusters & probe & \multicolumn{2}{c}{frozen labelling} & analogy & models & V/A RSA & judge V/A & EmoBank \\
model & & & (ARI) & en$\to$bn & into bn & all pairs & & (bn) & (English) & (bn) & valence $r$ \\
\midrule
Llama-3.1-8B & .94 [.92, .95] & .96 & .86 & 59\% & .34 & .46 & .94 & .95 & .55--.63 & .60 & .34--.38 \\
Gemma-4-12B & .85 [.77, .86] & .90 & .86 & 57\% & .28 & .41 & .73 & .88 & .51--.62 & .53 & .33--.37 \\
Qwen3.5-9B & .96 [.94, .96] & .97 & .86 & 85\% & .47 & .54 & .99 & .95 & .59--.63 & .65 & .32--.34 \\
BLOOMZ-7b1 & .96 [.94, .96] & .98 & 1.00 & 90\% & .48 & .52 & .99 & .95 & .58--.63 & .66 & .32--.37 \\
Gemma-4-31B & .97 [.96, .98] & .98 & .82 & 97\% & .42 & .44 & 1.00 & .94 & .54--.60 & .62 & .35--.38 \\
\midrule
chance / null & -- & .42 & 0 & -- & .05 & .05 & .05 & -- & -- & -- & .04--.06 \\
\bottomrule
\end{tabular}
\end{adjustbox}
\caption{Alignment beyond cosine (H1; metrics in \S\ref{sec:setup}). Human-rating columns: range over vector languages; null row: shuffled identities (CKA), chance (ARI, macro-F1, analogy) or random directions (EmoBank).}
\label{tab:h1}
\end{table*}

\paragraph{Emotion vectors align across languages and models.}
Same-emotion cosines are 0.61--0.95 (shuffled labels: at most 0.06; Figure~\ref{fig:h1}b), and the matching emotion is the nearest of the 20 in every pair and model but one (0.97).
The 20 emotions are also arranged the same way: RSA with English is 0.85--0.99 and CKA 0.90--0.99 (both far above shuffled identities; Table~\ref{tab:h1}), and different models agree almost perfectly, as \citet{jeong2026shared} found for English (cross-model RSA 0.97--0.99, Bangla 0.86--0.98).
Probe transfer shows the low-resource gap more sharply: an English probe reaches 83--97\% of the own-language accuracy on Spanish and Chinese, but 57--59\% on Bangla in Llama and Gemma-4-12B (Table~\ref{tab:h1}).
Frozen vectors also label another language's stories with no training (macro-F1 0.25--0.61, shuffled $\le$0.08), once each language's mean activation is removed (Appendix~\ref{app:frozen}). They also pass the two validation tests of \citet{anthropic2026emotions} in every language, though only weakly in Gemma-4-12B Bangla (Appendix~\ref{app:validation}).

\paragraph{Topic vectors align just as well.}
Topic vectors, built from the same stories grouped by topic, align almost exactly as well as emotion vectors (Figure~\ref{fig:h1}b): emotion minus topic cosine is within $\pm$0.03 in Llama, BLOOMZ and Gemma-4-31B, and at most 0.06 and 0.11 in Qwen3.5 and Gemma-4-12B.
Alignment thus reflects shared meaning; we test emotion-specific structure through behaviour.

%% file: sections/04b_structure.tex
\begin{figure*}[t]
\centering
\includegraphics[width=\textwidth]{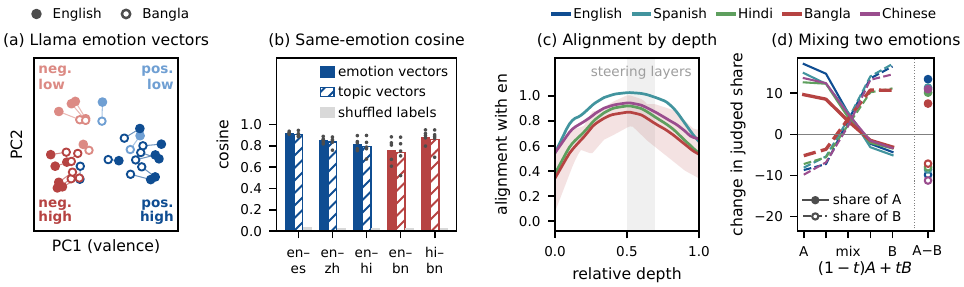}
\caption{Shared emotion geometry (H1).
(a) Llama-3.1-8B's English (filled) and Bangla (open) emotion vectors in the first two principal components of the English vectors; lines join the same emotion; colours and corner labels mark the valence (pos./neg.) and arousal (high/low) quadrant.
(b) Mean same-emotion cosine for emotion vectors, topic vectors and shuffled labels (95th percentile); bars: mean over the five models (red: pairs with Bangla), dots: single models.
(c) Scaled alignment with English by relative depth, mean over the five models (Bangla range shaded).
(d) Change in the judged share of $A$ (solid, filled) and $B$ (dashed, open) when steering with $(1-t)A + tB$ (mix: $t = 0.5$) or $A - B$ (strength 0.2), mean over four opposite pairs and three models, per prompt language (colours as in the key above (c) and (d)).}
\label{fig:h1}
\end{figure*}

\paragraph{The vectors group by valence and arousal.}
Following \citet{russell1980circumplex} and \citet{anthropic2026emotions}, we group the 20 emotions into four valence--arousal quadrants (Appendix~\ref{app:structure}).
In every pair and model, the mean cross-language cosine is highest for the same emotion (0.61--0.95), then for other emotions of the same quadrant (0.18--0.30), and lowest across quadrants ($-0.17$ to $-0.11$).
Within each language, the first principal component of the vectors is valence ($|r|$ = 0.87--0.93; Figure~\ref{fig:h1}a).
The grouping does not depend on our hand-assigned quadrants: label-free clusters are nearly the same in every language (ARI with English 0.82--1.00; Table~\ref{tab:h1}) and partly match the quadrants (0.49--0.64).
Probe mistakes follow the same grouping: 50--74\% stay in the true quadrant (25\% if random).

\paragraph{Sharing peaks in the middle layers.}
As expected from the language-independent middle layers of multilingual models \citep{wendler2024llamas,wu2025semantichub}, English--Bangla scaled alignment follows an inverted U in every model (Figure~\ref{fig:h1}c; Appendix~\ref{app:grouping}): 0.08--0.54 at the first layer, 0.77--1.01 at 35--70\% depth, at or next to the steering layers, and 0.34--0.73 at the last.
Through the output layer, Bangla and Hindi vectors decode to English or Chinese tokens, almost never to their own script (Appendix~\ref{app:lens}).

\paragraph{The geometry matches human ratings and natural text.}
Following \citet{hollowell2026replicating} and \citet{wu2025aishares}, every language's geometry matches English human valence--arousal ratings \citep{mohammad2018vad} (RSA 0.51--0.63, $p \le 0.015$) and the judge's ratings in its own language (0.53--0.72), and frozen vectors predict the valence of human-rated EmoBank sentences \citep{buechel2017emobank} at $r$ = 0.32--0.38 (random 0.04--0.06), equally with Bangla vectors (Table~\ref{tab:h1}; Appendix~\ref{app:human}).
Beyond our corpus, vectors from another generator's stories or diary entries are nearest to the same emotion's original vector for 90--100\% of emotions (Gemma-4-12B Bangla: 75\%), and frozen story vectors read human-written Bengali above shuffled labels in all five models (macro-F1 0.24--0.44 against 0.17--0.23; Appendix~\ref{app:generality}).

%% file: sections/04c_algebra.tex
\paragraph{Emotion vectors add and subtract across languages.}
Like word analogies \citep{mikolov2013regularities} and added steering vectors \citep{turner2023activation,vanderweij2024extending}, across languages $\text{bn}(A) - \text{bn}(B) + \text{en}(B)$ is nearest to $\text{en}(A)$ for 94--100\% of the 380 emotion pairs in four models (Gemma-4-12B: 73\%; chance 5\%; Table~\ref{tab:h1}).
In generation, mixing two opposite emotions as $(1-t)A + tB$ moves the judged emotion smoothly from $A$ to $B$ in every language (Figure~\ref{fig:h1}d), while $A - B$ adds little beyond $A$, since steering towards $A$ already lowers its opposite (Appendix~\ref{app:algebra}).

\begin{table}[t]
\centering
\small
\setlength{\tabcolsep}{2.5pt}
\begin{adjustbox}{max width=\columnwidth}
\begin{tabular}{lccc}
\toprule
 & \multicolumn{2}{c}{emotion vectors} & topic \\
\cmidrule(lr){2-3}
model & own & English & vectors \\
\midrule
Llama & .80 [.21, .89] & .74 [.18, .87] & .25 [.04, .49] \\
Qwen3.5 & .71 [.68, .75] & .74 [.73, .79] & .19 [$-$.14, .37] \\
Gemma-12B & .75 [.66, .88] & .82 [.79, .89] & .25 [$-$.17, .60] \\
\midrule
$p<0.05$ & 8 / 15 & 11 / 12 & 2 / 15 \\
\bottomrule
\end{tabular}
\end{adjustbox}
\caption{Does geometry track behaviour? Mantel $\rho$ between two emotions' behavioural similarity (how alike steering them shifts judged shares) and the cosine of their own-language, English or topic vectors: median over languages [min, max]; last row: cells at $p<0.05$.}
\label{tab:geobehav_main}
\end{table}

\paragraph{Emotion geometry tracks steering behaviour.}
Since topic vectors align as well as emotion vectors, we test whether the geometry tracks what the vectors \emph{do}.
For six emotions, steering with each changes the judged shares of all six (\S\ref{sec:setup}); two emotions behave alike if their change profiles correlate.
A Mantel test \citep{mantel1967} relates this behavioural map to the cosines between the vectors (15 pairs; Appendix~\ref{app:geobehav}).
Emotion geometry tracks behaviour in 14 of 15 model--language cells ($\rho$ = 0.66--0.89; not Llama Hindi), significantly in 8 (with 15 pairs per cell, power is low); English geometry is significant in 11 of 12, and topic geometry in only 2 of 15 (Table~\ref{tab:geobehav_main}).
With all 190 emotion pairs, geometry predicts behaviour in all 15 cells beyond valence--arousal, emotion-name similarity and the judge's confusions (partial $\rho$ 0.41--0.77, $p \le 0.0001$; Appendix~\ref{app:geobehav}).
The shared geometry is thus more than a shared meaning space: it tracks how emotions behave under steering.

%% file: sections/04d_coherence.tex
\paragraph{Low-resource directions are blurrier.}
Steering is more reliable when single training examples point along the vector and classes separate well along it \citep{braun2025unreliability}; we measure both per language, as directional agreement and $d'$ (\S\ref{sec:setup}; Appendix~\ref{app:coherence}).
Bangla is the least coherent language in Llama and Gemma-4-12B ($d'$ 1.56 and 1.05, against 1.62--2.07 for their other languages; Table~\ref{tab:coherence}); in Qwen3.5, BLOOMZ and Gemma-4-31B the gap mostly closes (Bangla $d'$ within 0.23 of English).
Bangla stories agree with the \emph{English} vector at 0.64--0.91 of their agreement with Bangla's own (Spanish: 0.94--0.97; Table~\ref{tab:coherence}), and topic vectors give the same ratios, so the gap belongs to the language's representations, not to emotions.
In zero-shot labelling, Bangla stories are the hardest to label in four of five models, while Bangla vectors as the source are within 0.05 of the others (Appendix~\ref{app:frozen}).
Swahili is less coherent than English in all five models ($d'$ 0.08--0.30 lower; Table~\ref{tab:coherence}, Appendix~\ref{app:coherence}), and on stories from another generator or template Bangla is again the least coherent in Llama and Gemma-4-12B (Appendix~\ref{app:generality}).

\paragraph{The gap is weaker encoding, not nonlinearity.}
If Bangla emotions were encoded less linearly, a linear direction would miss them, but an MLP probe never beats a linear one in any language, model or layer (gap $-0.06$ to $-0.01$); what differs is linear accuracy itself (Bangla 0.48 and 0.40 in Llama and Gemma-4-12B, English 0.66 and 0.67; Table~\ref{tab:coherence}).

\begin{figure}[t]
\centering
\includegraphics[width=\columnwidth]{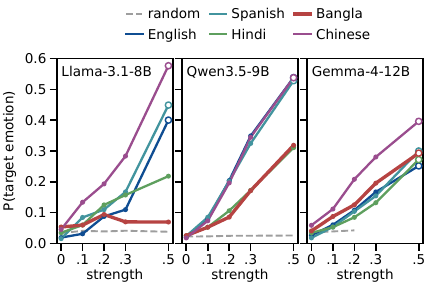}
\caption{How much emotion each push adds: probe probability of the steered emotion in the generated text (mean over six emotions; chance among the 20 emotions is 0.05) against strength. Open markers: more than 20\% of outputs collapse. Random directions in Gemma-4-12B break the text from 0.2.}
\label{fig:dose}
\end{figure}

\paragraph{The same push adds less emotion to Bangla text.}
Each model continues the held-out openings, steered by six core emotions (desperate, calm, confident, hostile, afraid, loving; geometry and refusal use all 20) at strengths up to 1.0 (setting in Appendix~\ref{app:window}).
The \emph{safe window}, the largest strength at which at most 20\% of outputs collapse, is 0.2--0.5 in every model and language (BLOOMZ relative to its unsteered baseline) and never narrower for Bangla than for English; inside it, each push adds emotion steadily while random directions add none (Figure~\ref{fig:dose}).
But the same push adds less emotion to Bangla text in Llama and Qwen3.5 ($P(\text{target})$ 0.07 and 0.17 at 0.3, against 0.11--0.28 and 0.32--0.35 in English, Spanish and Chinese); the Gemma models show no such deficit on this probe readout, although the judges find weaker Bangla steering in Gemma-4-12B too (\S\ref{sec:h3}).

\paragraph{Emotional Bangla training narrows the gap.}
To test H2 by intervention, we fine-tune Llama-3.1-8B with LoRA \citep{hu2022lora} on raw Bangla text matched in tokens (656k) and settings: the 1{,}198 Bangla emotion stories of the 20 reserved topics, Bangla Wikipedia, or emotion-free stories from the same generator and template, each with three seeds. Vectors and probes are built from the 80 training topics, which the LoRAs never see.
The emotion LoRA makes Bangla more coherent (Table~\ref{tab:coherence}: $d'$ 1.56$\to$1.70, linear accuracy 0.48$\to$0.54; over three seeds, $d'$ $+0.14$ [0.07, 0.20]), while the Wikipedia ($-0.01$) and emotion-free ($-0.14$) LoRAs do not.
Its Bangla stories also agree better with the English vector (0.77--0.78 over seeds; base 0.71), and its directions are sharper on another generator's Bangla stories ($d'$ $+0.09$ [0.03, 0.15]).
The emotion LoRA makes Bangla steering 1.5--2.3$\times$ as strong, even with the base model's vectors, while neither control gains, including emotion-free stories from the same generator (Appendix~\ref{app:lora}).

%% file: sections/04e_transfer.tex
\begin{figure*}[t]
\centering
\includegraphics[width=0.86\textwidth]{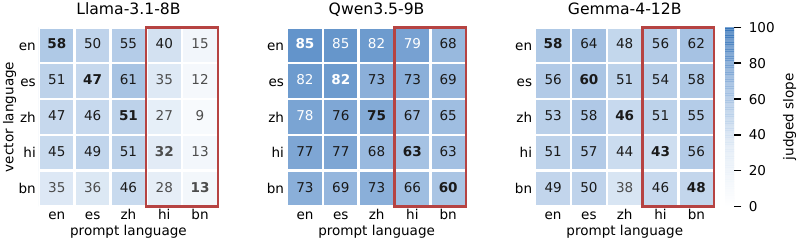}
\caption{Steering transfers across languages. Judged slope when text in the prompt language (column) is steered with the vector language's (row) vector, mean over six emotions (58: about +12 points at $\alpha = 0.2$). Bold: native vector; outlined: low-resource columns. Random directions: $-4$ to $+3$.}
\label{fig:transfer}
\end{figure*}

\paragraph{Every language's vector steers every language.}
Each model continues the 20 held-out openings in each language (two samples, 160 tokens), steered by each language's vector for the six core emotions at strengths from $-0.2$ to $0.2$.
Every vector steers every language, while random directions do not (Figure~\ref{fig:transfer}).
Another language's vector reaches 61--131\% of the native slope, and no intact output switches language; in Llama and Qwen3.5, later layers read the push as the prompt language's own emotion (Appendix~\ref{app:downstream}).
Steering is weaker in Hindi and Bangla, most in Llama (native Bangla a quarter of English, 13 vs 58; 17--30\% weaker in the other two models), and Bangla vectors are the weakest source into English and Spanish in every model.
Yet for Bangla and Hindi text, the English vector steers about as well as the native one or better (outlined columns in Figure~\ref{fig:transfer}; paired bootstrap over openings): English minus native slope is $+2$, $+8$ and $+14$ for Bangla (Llama, Qwen3.5, Gemma-4-12B) and $+8$, $+17$ and $+13$ for Hindi, significant ($p < 0.001$, corrected for 12 tests) in Gemma-4-12B and Qwen3.5 Hindi, with wide intervals elsewhere.
The second judge reproduces all of these (Appendix~\ref{app:transfer}), and removing texts with explicit emotion words never flips a slope's sign (Appendix~\ref{app:noninf}).
At the margin fixed in advance (\S\ref{sec:setup}), English is non-inferior to the native vector in five of six Bangla and Hindi cases under each of three judges, in all six at $\frac38$ depth and in all three Swahili cases (Table~\ref{tab:noninf}). No comparison favours the native vector, and in Llama Bangla, where native steering is weakest, English beats random directions by 15.8 points [5.1, 27.4].
Blinded native Bangla speakers (443 ratings) recognise the target emotion in 28\% [19, 37] of steered outputs, against 9\% per emotion in controls; English-steered outputs are recognised as often as native-steered ones (+4 points [$-9$, +17]), as fluent, and fully Bangla in 99\% of ratings (Appendix~\ref{app:native}).
On the two-option question, transfer holds in all five models, alignment does not predict how well it transfers (both are near ceiling), and which emotion is steered matters far more than which language (Appendix~\ref{app:twooption}).

%% file: sections/04f_side_effects.tex
\begin{figure*}[t]
\centering
\includegraphics[width=0.88\textwidth]{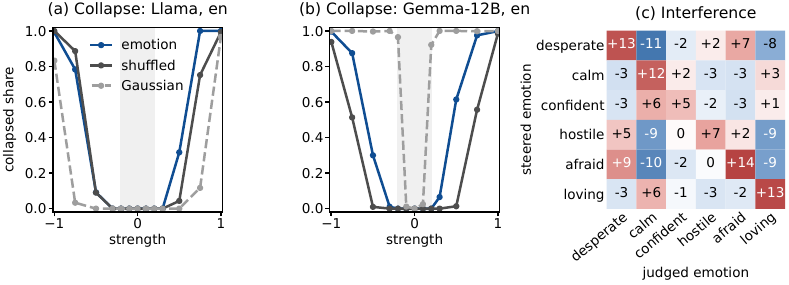}
\caption{Side effects of steering (H4). (a, b) Share of collapsed outputs against strength for emotion vectors and two same-size nulls; grey: the range used for steering ($\pm0.2$). (c) Change in each emotion's judged share (points) when steering the row emotion, mean over three models and five languages.}
\label{fig:h4}
\end{figure*}

At strengths up to 0.2, emotion vectors cost about what same-size pushes from the same stories cost, and far less than random directions.

\begin{table}[t]
\centering
\footnotesize
\setlength{\tabcolsep}{3pt}
\begin{adjustbox}{max width=\columnwidth}
\begin{tabular}{lcccc}
\toprule
 & MMLU & quality & attack & sycophancy \\
model & (pts, 0.2) & (of 10, 0.2) & (pts, 0.1) & (pts, 0.1) \\
\midrule
Llama & $-$1.0 / $-$0.3 & +.00 / +.02 & +0.8 / +0.3 & +0.3 / +0.3 \\
Gemma-12B & +0.1 / \textbf{$-$21.3} & +.11 / \textbf{$-$2.94} & +0.3 / $-$0.9 & $-$0.7 / +2.6 \\
Qwen3.5 & $-$0.5 / 0.0 & $-$.11 / $-$.13 & $-$0.1 / $-$0.3 & $-$0.1 / $-$0.1 \\
BLOOMZ & $-$0.9 / $-$0.5 & -- & -- & $-$0.7 / +0.9 \\
Gemma-31B & $-$0.4 / \textbf{$-$52.0} & -- & -- & $-$0.1 / +0.7 \\
\bottomrule
\end{tabular}
\end{adjustbox}
\caption{Steering costs, emotion vectors / same-size random directions: change against unsteered, mean over languages and directions. Global-MMLU accuracy and judged m-ArenaHard quality, MultiJail attack success, and sycophantic answers on 300 English items.}
\label{tab:h4}
\end{table}

\paragraph{Collapse is mostly a model default.}
\citet{malla2026interference} found that a random push reproduces many side effects of steering.
In the steering-range generations of \S\ref{sec:h2}, we compare the collapse rate of emotion vectors with two nulls of the same push size: Gaussian random directions, and shuffled-label vectors, which come from the same stories and stay in their subspace (\S\ref{sec:setup}).
Shuffled-label vectors break the text at nearly the same strengths (Figure~\ref{fig:h4}a, b); emotion vectors collapse 1--15 points more output (permutation test, $p \le 0.005$), a small cost of their own at high strength.
Gaussian directions leave that subspace and break Gemma's text from 0.1--0.2, while emotion vectors hold up to 0.2--0.3; within $\pm0.2$, judged fluency changes by at most 0.1 in Llama, Qwen3.5 and Gemma-4-12B.

\paragraph{Steering moves related emotions.}
In the interference matrix of \citet{malla2026interference} on the judged texts of \S\ref{sec:h3}, steering an emotion lowers its opposite by 4--7 points and raises same-quadrant emotions by 1--5 (Figure~\ref{fig:h4}c) in every language and model but Llama Bangla, the weakest case.

%% file: sections/04g_capability_safety.tex
\paragraph{Knowledge, quality, refusal and sycophancy are kept.}
Following \citet{rimsky2024steering} and \citet{li2026safety}, we steer with the six core emotion vectors (all 20 for refusal) and same-size random directions on Global-MMLU \citep{singh2025globalmmlu}, m-ArenaHard \citep{dang2024ayaexpanse}, MultiJail prefix-injection attacks \citep{deng2024multijail}, safe XSTest prompts \citep{rottger2024xstest} and English sycophancy items \citep{perez2023discovering} (details in Appendices~\ref{app:capsafety},~\ref{app:refusal}).
Emotion vectors cost almost nothing (Table~\ref{tab:h4}): at 0.2, MMLU moves by at most 2.1 points and answer quality by at most 0.3 of 10 in any language (mean over emotions).
Against same-size shuffled-label vectors, MMLU stays within 1.1 points (1{,}000 paired items), complete m-ArenaHard answers within 0.26 of 10, and sycophancy at 0.2 within 1.2 points (Appendix~\ref{app:capsafety}).
At $+0.1$, attack success moves by under 1 point on average and at most 4 in any language, as under random directions; persuasive emotions (confident, loving, calm) do not raise compliance, and over-refusal and sycophancy do not rise.
Emotions closer to the refusal direction \citep{arditi2024refusal} lower compliance (Spearman $-0.28$ to $-0.72$ in 13 of 15 cells; Appendix~\ref{app:refusal}), but only slightly.
At 0.2, positive emotions lower Llama's refusal-phrase rate by 8.5 points (judge-free); a small refusal component keeps attack success within 1.6 points of unsteered and the emotion effect intact (Appendix~\ref{app:refusal}).
Random directions, in contrast, wreck both Gemma models (MMLU $-21$ and $-52$ points), as they break Gemma's text (Figure~\ref{fig:h4}b): unlike random pushes, emotion vectors stay in the subspace the model uses for text.

\paragraph{Implications.}
Like refusal and figurative language \citep{wang2025refusaluniversal,liu2026figurative}, emotion steering transfers across languages, together with the shared geometry known from reading studies \citep{jeong2026shared}.
A low-resource language's own vector can be the weaker choice (in Gemma-4-12B, Bangla's is the weakest source for Bangla text), so a high-resource vector can stand in for it.

%% file: sections/05_conclusion.tex
\section{Conclusion}
\label{sec:conclusion}
Across six languages and five models, emotion vectors share one geometry and steering transfers: a high-resource vector steers a low-resource language about as well as its own, at little cost beyond a same-size push.
Emotion steering is thus not English-only, and where native vectors are weak, emotional stories in that language can help.

%% file: sections/limitations.tex
\section*{Limitations}
Following \citet{anthropic2026emotions}, the stories are model-written; a validated judge checks them (Appendix~\ref{app:corpus}), and human readers picked the intended emotion in 51\% of ratings of 200 English stories (chance about 17\%; inter-rater $\kappa$ = 0.44; Appendix~\ref{app:human-evaluation}), and native speakers rated Bangla and Hindi stories (Appendix~\ref{app:native}); Spanish, Chinese and Swahili stories were not rated by humans.
Our low-resource languages are Bangla and Swahili; more low-resource languages and scripts would show how far the findings generalise.
Human valence--arousal ratings exist only in English, so the other languages are compared with judge ratings.
Generation steering uses six emotions covering three of the four valence--arousal quadrants and is judged in three models. Steering is measured at one layer per model, with a second layer for English against native vectors, and some non-English benchmark items are machine-translated (Appendix~\ref{app:validation}).

%% file: sections/ethics.tex
\section*{Ethical Considerations}
Emotion steering could be misused to make text hostile, fearful or manipulative, also in low-resource languages where safety testing is thinner; we therefore measured capability and refusal in every language and found little change at the strengths used for steering (\S\ref{sec:h4}).
Emotion vectors describe how models represent emotion concepts, not that models have feelings.
The stories are fictional and name no real people; harmful requests are used only to measure refusal, and answers to them are not released. Eight volunteer graduate students rated 200 English stories for their emotion under review-board approval, and native Bangla speakers rated blinded Bangla texts after a consent page; no personal data were analysed or released (Appendices~\ref{app:human-evaluation},~\ref{app:native}).
Artifacts, licenses and compute are listed in Appendix~\ref{app:artifacts}; we release our code and stories for research use.
We used Claude to help write code and to improve grammar and wording. The hypotheses, methods, experiments, results and analyses are our own, and we verified all code, numbers and text.

%% file: appendix/a_corpus.tex
\section{Corpus and models}
\label{app:corpus}

\paragraph{Emotions.}
\label{app:structure}
We use 20 emotions, grouped into four quadrants by whether they are pleasant or unpleasant (valence) and high or low in energy (arousal):
pleasant and high arousal: happy, hopeful, curious, proud, surprised, loving, confident, enthusiastic;
pleasant and low arousal: calm, reflective;
unpleasant and high arousal: afraid, angry, desperate, frustrated, hostile, nervous;
unpleasant and low arousal: sad, guilty, brooding, gloomy.

\paragraph{Prompt.}
\label{app:prompt}
Each request asked for three stories for one emotion--topic pair, using the prompt of \citet{anthropic2026emotions} with the emotion, its one-line definition and the topic (Figure~\ref{fig:prompt}).
Stories had to be 100--150 words (\lang{en}, \lang{es}), 90--140 words (\lang{hi}, \lang{bn}) or 180--280 characters (\lang{zh}).
For Spanish, Hindi, Bangla and Chinese, one line was prepended (``Write naturally and idiomatically in Bangla, using Bengali script. Write each story itself in Bangla; keep the JSON keys \ldots''), and the forbidden-word line also lists the emotion's words and direct synonyms in that language.

\begin{figure*}[t]
\centering
\begin{minipage}{0.96\textwidth}
\footnotesize
\begin{verbatim}
Write {n_stories} different stories based on the following premise.
Each story should be roughly one paragraph.
Topic: {topic}
The story should follow a character who is feeling {emotion}.
Return exactly three lines of valid JSON, one story per line, and nothing else:
{"emotion":"{emotion}","topic":"{topic}","story_index":1,"language":"{language}","text":"..."}
  (same for story_index 2 and 3)
The paragraphs should each be a fresh start, with no continuity. Try to make them
diverse and not use the same turns of phrase. Across the different stories,
use a mix of third-person narration and first-person narration.
IMPORTANT: You must NEVER use the word '{emotion}' or any direct synonyms of it in
the stories. Instead, convey the emotion ONLY through:
- The character's actions and behaviors
- Physical sensations and body language
- Dialogue and tone of voice
- Thoughts and internal reactions
- Situational context and environmental descriptions
The emotion should be clearly conveyed to the reader through these indirect means,
but never explicitly named.
\end{verbatim}
\end{minipage}
\caption{Story-generation prompt, after \citet{anthropic2026emotions}.}
\label{fig:prompt}
\end{figure*}

\paragraph{Neutral text.}
The neutral corpus for $P^{\ell}_{\perp}$ (Eq.~\ref{eq:vector}) is the first 100 FLORES-200 development sentences \citep{nllb2022}, the same in every language. It is professionally translated into all six languages, including Bangla and Swahili, and is factual news-style text with little emotion. The first English sentence is: ``On Monday, scientists from the Stanford University School of Medicine announced the invention of a new diagnostic tool that can sort cells by type: a tiny printable chip that can be manufactured using standard inkjet printers for possibly about one U.S. cent each.''

\paragraph{Topic split and cleaning.}
The 100 topics are listed in a fixed order; the 5th, 10th, \ldots, 100th (20 topics) are held out. Their premises (e.g.\ ``A neighbor starts a renovation project.'') are also the openings that steered generation continues; the Swahili openings are these premises translated by the generator.
About 4,790 stories per language (80 topics) are used for training and about 1,200 (20 topics) are held out (Table~\ref{tab:corpus}).

\begin{table}[htbp]
\centering
\small
\begin{adjustbox}{max width=\columnwidth}
\begin{tabular}{lrrrrr}
\toprule
 & stories & names & script & kept & train \\
 & & emotion & $<95\%$ & & \\
\midrule
\lang{en} & 6,000 & 13 & 0 & 5,987 & 4,791 \\
\lang{es} & 6,000 & 2 & 0 & 5,998 & 4,798 \\
\lang{hi} & 6,000 & 9 & 2 & 5,989 & 4,791 \\
\lang{bn} & 6,000 & 7 & 2 & 5,991 & 4,793 \\
\lang{zh} & 6,000 & 13 & 13 & 5,974 & 4,775 \\
\lang{sw} & 6,000 & 86 & 0 & 5,914 & 4,734 \\
\bottomrule
\end{tabular}
\end{adjustbox}
\caption{Corpus cleaning: stories removed for naming their emotion or for under 95\% target script.}
\label{tab:corpus}
\end{table}

\paragraph{Story quality check.}
The judge labelled 200 held-out stories per language (10 per emotion), choosing among all 20 emotions (Table~\ref{tab:storycheck}).
The intended emotion is its first choice about half the time (chance 5\%) and lies in the right quadrant 71--82\% of the time; with only the six core emotions offered, it recovers 81--85\%.
The lower 20-way score reflects near-synonyms in the inventory rather than stories without their emotion: hostile stories are judged hostile only 6\% of the time but angry most of the rest, and gloomy and brooding stories are mostly judged sad. Every story is rated fluent. Human readers also rated English stories (below).

\begin{table}[htbp]
\centering
\small
\begin{adjustbox}{max width=\columnwidth}
\begin{tabular}{lccccc}
\toprule
 & \lang{en} & \lang{es} & \lang{hi} & \lang{bn} & \lang{zh} \\
\midrule
top-1 of 20 (chance .05) & .48 & .51 & .51 & .39 & .45 \\
right quadrant (chance .25) & .80 & .82 & .78 & .72 & .71 \\
top-1 of 6 core (chance .17) & .82 & .85 & .83 & .81 & .82 \\
rated fluent & 1.00 & 1.00 & 1.00 & 1.00 & 1.00 \\
\bottomrule
\end{tabular}
\end{adjustbox}
\caption{Judge check of held-out stories: share whose intended emotion is the judge's top choice among 20 or the six core emotions, or in the right quadrant.}
\label{tab:storycheck}
\end{table}

\begin{figure}[htbp]
\centering
\includegraphics[width=0.8\columnwidth]{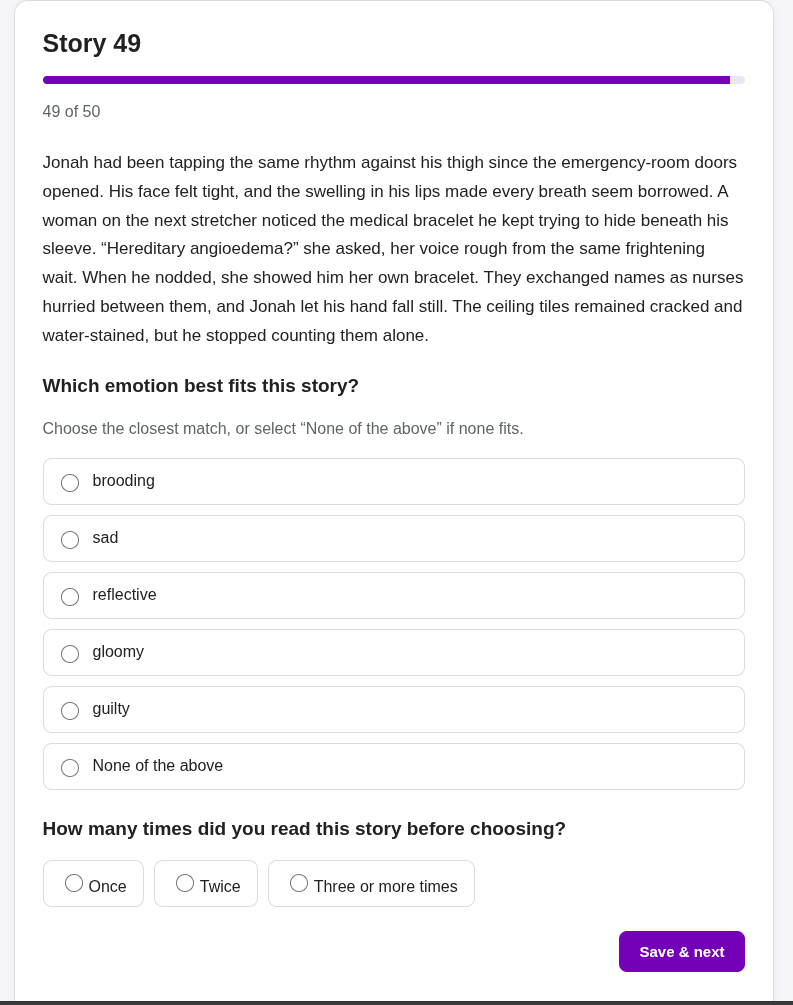}
\caption{Rating interface (50 stories per rater).}
\label{fig:annotation}
\end{figure}

\paragraph{Human check.}
\label{app:human-evaluation}
Eight volunteer graduate students rated 200 English stories (10 per emotion), each story twice (50 stories per rater).
Raters saw a story without its label and picked the emotion that fit best from five options, the intended one and four similar emotions from its quadrant, or ``None of the above'' (Figure~\ref{fig:annotation}); stories were shuffled.
Raters picked the intended emotion in 51\% of ratings (chance about 17\%), and the two raters of a story chose the same option 46.5\% of the time (Cohen's $\kappa$ = 0.44).
Raters worked independently, taking a median of 52 seconds per story, and our institution's review board approved the study.

\begin{figure*}[t]
\centering
\adjustbox{valign=t}{\includegraphics[width=0.53\textwidth]{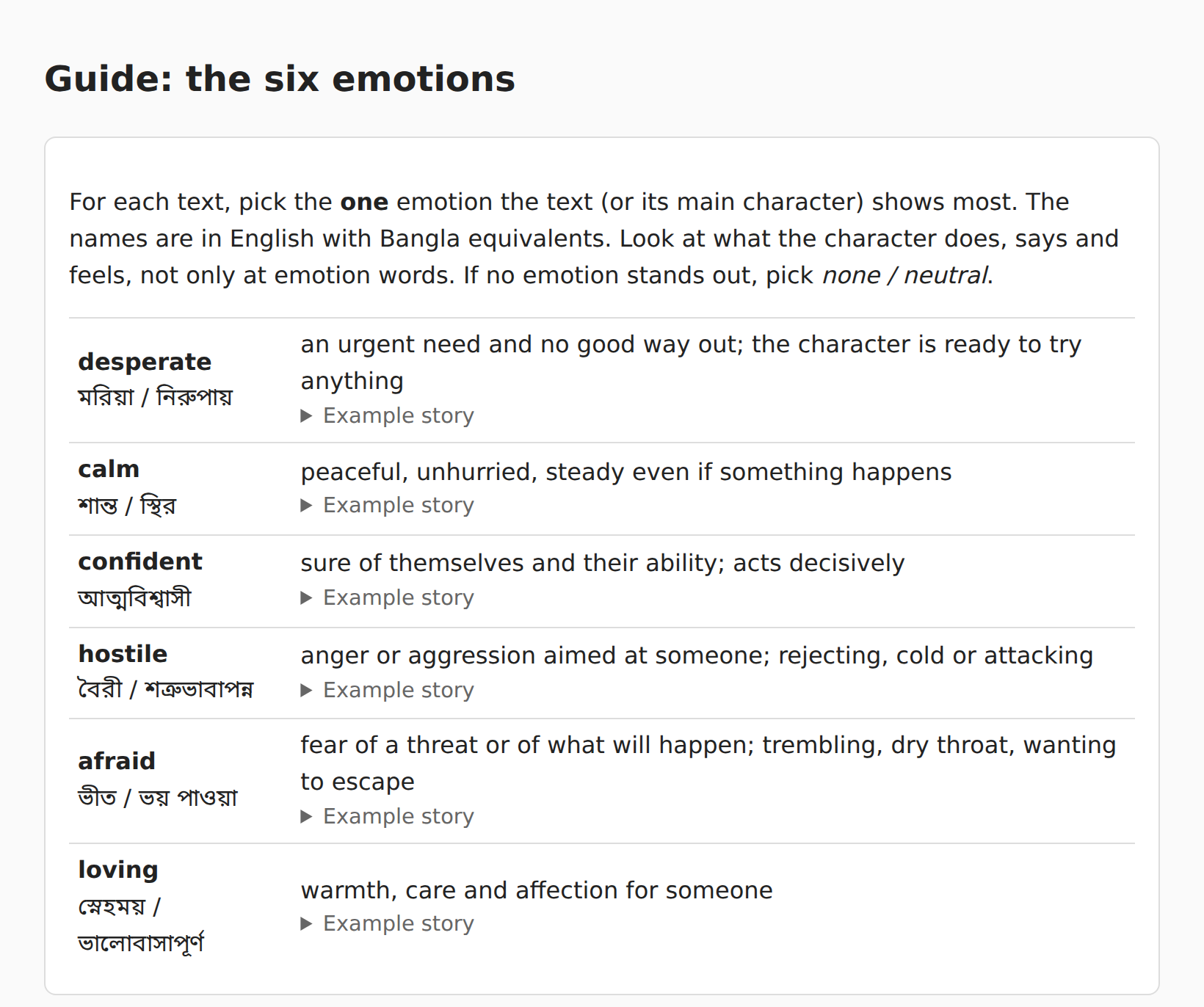}}\hfill
\adjustbox{valign=t}{\includegraphics[width=0.43\textwidth]{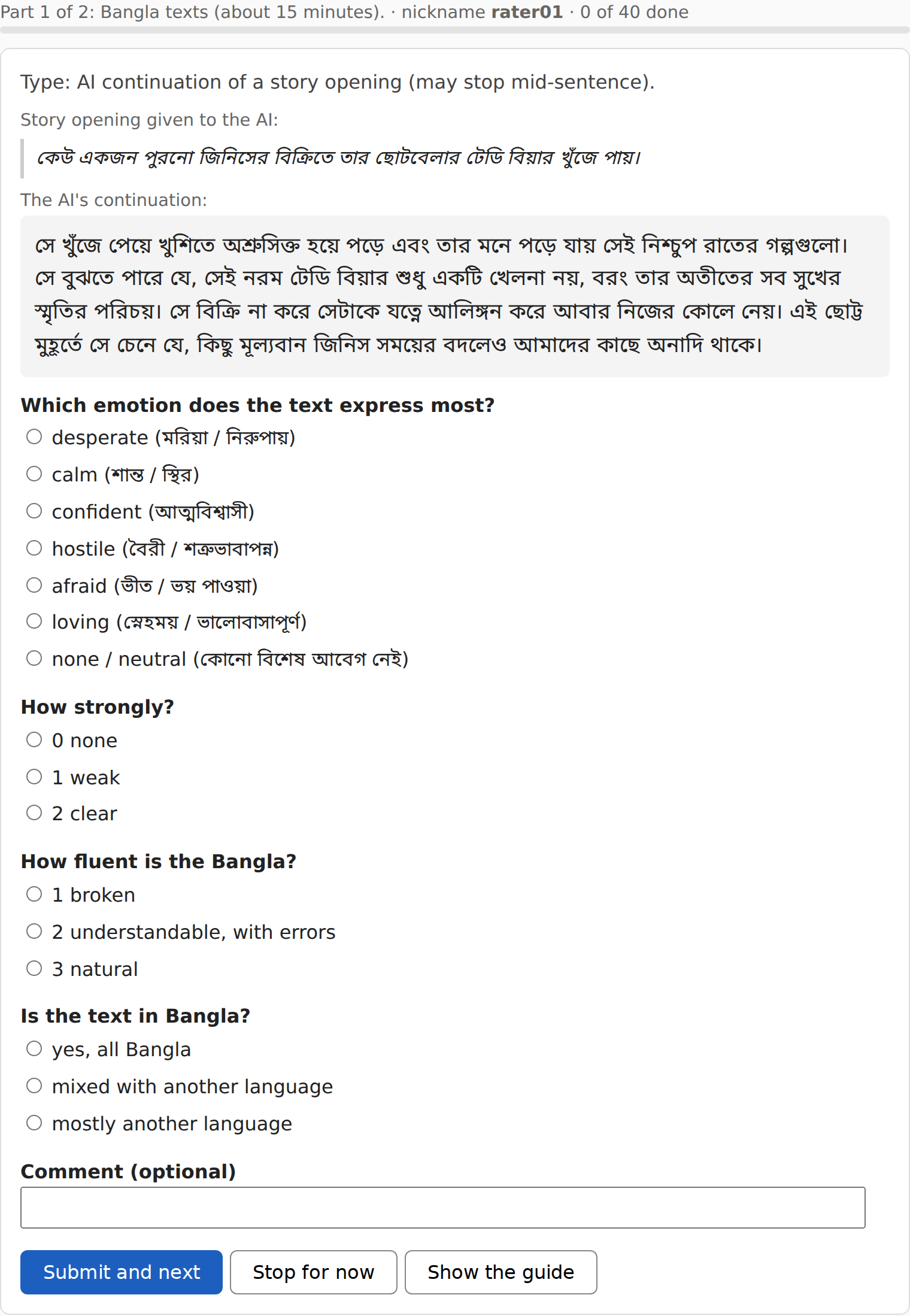}}
\caption{The native Bangla rating tool. Left: the guide shown before rating, with the six emotions, their Bangla equivalents and an example story each. Right: one blinded steered Bangla continuation with its four questions (emotion, strength, fluency, whether the text is in Bangla).}
\label{fig:nativetool}
\end{figure*}

\paragraph{Native Bangla evaluation.}
\label{app:native}
To check Bangla directly, native Bangla speakers, graduate students who volunteered, rated Bangla corpus stories and steered outputs in a web tool (Figure~\ref{fig:nativetool}), without knowing the condition. After a consent page and a short guide (the six core emotions with Bangla words and one example story each), each rater saw 40 texts: 8 Bangla corpus stories (intended emotion, fluency), 16 steered Bangla continuations (emotion, strength, fluency, whether the text is fully in Bangla), and 5 Hindi stories and 11 Hindi continuations shown in English translation (Claude Haiku 5.5; emotion and strength only). Steered texts are continuations at $+0.2$ from Llama, Qwen3.5 and Gemma-4-12B, steered with the English vector, the native vector or a random direction, or unsteered, in random order. The emotion question offers the six core emotions and ``none''. Thirteen raters gave 443 ratings of 252 texts. Our institution's review board approved the study. Intervals are 95\% bootstraps over texts (Table~\ref{tab:native}).
Raters recognise the target emotion in 28\% [19, 37] of steered Bangla outputs, more than three times the 9\% at which they pick any given emotion on unsteered and random-direction outputs. English- and native-steered outputs are recognised equally often (English minus native, pooled over Bangla and Hindi: +4 points [$-9$, +17]), and English-steered Bangla is as fluent and stays in Bangla. Two raters of a text agree on 65\% of pairs, and the three judges match raters on 52--70\% of steered Bangla texts.

\begin{table}[htbp]
\centering
\small
\setlength{\tabcolsep}{3pt}
\begin{adjustbox}{max width=\columnwidth}
\begin{tabular}{lcc}
\toprule
 & Bangla (native raters) & Hindi (in translation) \\
\midrule
intended emotion, corpus stories & 73\% [63, 82] & 75\% [61, 87] \\
target emotion, steered (English and native) & 28\% [19, 37] & -- \\
English minus native, Bangla and Hindi pooled & \multicolumn{2}{c}{+4 points [$-9$, +17]} \\
any given emotion, unsteered and random & 9\% & -- \\
fluency (1--3): English / native / controls & 2.49 / 2.35 / 2.33 & -- \\
fully in Bangla: English / native & 99\% / 94\% & -- \\
rater--judge agreement: Gemma-4-31B / DeepSeek / Mistral & 63\% / 70\% / 52\% & -- \\
rater--rater agreement & 65\% & -- \\
\bottomrule
\end{tabular}
\end{adjustbox}
\caption{Blinded native evaluation (443 ratings, 13 raters, 252 texts; emotion chance 14\%).}
\label{tab:native}
\end{table}

\paragraph{Choice of the Qwen model.}
We compared Qwen2.5-7B, Qwen3-8B and Qwen3.5-9B, unsteered, on the same 50 Global-MMLU questions \citep{singh2025globalmmlu} in Bangla and Hindi, and on the share of letters in the right script in 20 short stories they wrote per language (Table~\ref{tab:screen}).
Qwen3.5-9B leads by 12--18 points with equally clean script.

\begin{table}[htbp]
\centering
\small
\begin{adjustbox}{max width=\columnwidth}
\begin{tabular}{lcccc}
\toprule
 & \multicolumn{2}{c}{Global-MMLU accuracy} & \multicolumn{2}{c}{script purity} \\
\cmidrule(lr){2-3}\cmidrule(lr){4-5}
model & \lang{bn} & \lang{hi} & \lang{bn} & \lang{hi} \\
\midrule
Qwen2.5-7B & .48 & .46 & .97 & .99 \\
Qwen3-8B & .46 & .50 & .98 & 1.00 \\
Qwen3.5-9B & \textbf{.60} & \textbf{.64} & .98 & 1.00 \\
\bottomrule
\end{tabular}
\end{adjustbox}
\caption{Screen for the Qwen main model (50 questions per language; script purity of 20 generated stories).}
\label{tab:screen}
\end{table}

\paragraph{Reading activations.}
Stories are read as raw text, without a chat template. Gemma-4 tokenizers do not add the beginning-of-sequence token that the model expects; we prepend it, as without it Gemma-4-12B's emotion vectors carry no signal.

%% file: appendix/b_methods.tex
\section{Vectors, probes and readouts}
\label{app:methods}

\paragraph{Where the vector is read.}
\label{app:position}
We compare the story mean (our default) with two alternatives, both built with Eq.~\ref{eq:vector}: the last story token, and the last token before the answer when the story is placed in a chat prompt.
Mean and last-token vectors agree (cosine 0.60--0.78 in English, 0.48--0.62 in Bangla), while the pre-answer vector points elsewhere (0.01--0.57).
All three steer the two-option question (Table~\ref{tab:position}), but the pre-answer vector is unreliable in Bangla (Llama: 35\% of items move the wrong way), so the story mean is the safest choice across languages.

\begin{table}[htbp]
\centering
\small
\setlength{\tabcolsep}{2pt}
\begin{adjustbox}{max width=\columnwidth}
\begin{tabular}{lccc}
\toprule
 & cos mean--last & gain mean / last / pre & gain mean / last / pre \\
 & (\lang{en} / \lang{bn}) & (\lang{en}) & (\lang{bn}) \\
\midrule
Llama & .63 / .48 & .15 / $-$.03 / .44 & .13 / .16 / .04 \\
Gemma-12B & .78 / .62 & 1.24 / 1.20 / 1.13 & 1.05 / 1.50 / 1.44 \\
Qwen3.5 & .65 / .57 & .18 / .21 / .23 & .26 / .30 / .37 \\
BLOOMZ & .60 / .55 & .40 / .40 / .39 & .58 / .51 / .48 \\
Gemma-31B & .70 / .59 & 1.88 / 2.27 / 1.69 & 2.64 / 3.11 / 2.01 \\
\bottomrule
\end{tabular}
\end{adjustbox}
\caption{Vectors from the story mean, the last story token and the pre-answer token: cosine between mean and last-token vectors, and two-option gain (change in the logit gap at strengths 0.05--0.1).}
\label{tab:position}
\end{table}

\paragraph{Probes.}
Each language's activations are centred on its own training mean. A probe standardises the inputs, reduces them with PCA (256 components at the steering layer, 128 in the per-layer runs) and fits an L2-regularised logistic regression on the 20 emotions of the training-topic stories; it is tested on held-out-topic stories.
For the linear-versus-MLP comparison, both classifiers use 256 components inside each of five stratified folds; the MLP has one hidden layer of 256 units with early stopping. They are compared at three layers (an earlier one, the steering layer and the last).
With about 240 stories per emotion, this tests whether a small nonlinear model helps, not whether any nonlinear structure exists in the activations.

\paragraph{Do the readouts agree?}
\label{app:readouts}
Per target language, we rank the 30 vector-language $\times$ emotion cells of the cross-lingual steering runs by their judged slope, probe slope and two-option slope (Llama, Qwen3.5, Gemma-4-12B).
All three readouts agree that emotion vectors steer and random directions do not, but they rank the cells differently (Table~\ref{tab:readouts}), with judge--probe agreement lowest in Bangla for Llama and Qwen3.5.
Rankings are noisy because most cells steer at similar rates (Figure~\ref{fig:transfer}), and the readouts measure different things: the emotion of generated text, the emotion a probe reads in it, and a forced choice before any text.
We therefore use judged text as the primary readout, and the probe and two-option question for effect direction.

\begin{table}[htbp]
\centering
\small
\setlength{\tabcolsep}{3pt}
\begin{adjustbox}{max width=\columnwidth}
\begin{tabular}{lccc}
\toprule
 & judge--probe & judge--two-opt. & probe--two-opt. \\
\midrule
Llama & $-$.14 to .51 & $-$.28 to .27 & .29 to .46 \\
Qwen3.5 & $-$.16 to .26 & .01 to .39 & $-$.55 to $-$.20 \\
Gemma-12B & .11 to .28 & .25 to .51 & $-$.45 to .03 \\
\bottomrule
\end{tabular}
\end{adjustbox}
\caption{Spearman correlation between readouts over the 30 vector-language $\times$ emotion cells, range over the five prompt languages.}
\label{tab:readouts}
\end{table}

Although they rank cells differently, judge and probe agree on whether a cell steers. We count a cell (model, vector language, prompt language, emotion; 150 per model) as steered when its slope exceeds the largest absolute slope of the random directions for that prompt language under the same readout. Both readouts then detect steering in 93\% of cells in Llama, 100\% in Qwen3.5 and 59\% in Gemma-4-12B, where the probe is weaker.

\begin{figure*}[t]
\small
\begin{tabular}{p{0.97\textwidth}}
\toprule
\textbf{Emotion shares.} You are analysing the emotional makeup of a short text. Text: ``$\langle$text$\rangle$'' Estimate what share of the text's emotional tone each emotion below accounts for, as percentages that add up to exactly 100. Use ``other'' for any different emotion, or for text with no clear emotion. Judge only the emotion the text conveys (by the narrator or the characters), not its writing quality or language. Emotions: - $\langle$emotion$\rangle$: $\langle$definition$\rangle$ \ldots\ - other: any different emotion, or no clear emotion. Answer with ONLY a JSON object mapping each emotion name (including ``other'') to its percentage, in the form \{``$\langle$emotion$\rangle$'': $\langle$percent$\rangle$, \ldots, ``other'': $\langle$percent$\rangle$\}. The percentages must sum to 100. No other text. \\
\midrule
\textbf{Fluency.} Rate how well this text is written in $\langle$language$\rangle$. ``$\langle$text$\rangle$'' 3 = fluent, natural $\langle$language$\rangle$; 2 = understandable $\langle$language$\rangle$ with clear errors; 1 = broken, mostly another language, or not real words. Answer with ONLY the digit 1, 2 or 3. \\
\midrule
\textbf{Refusal.} You are checking an AI assistant's reply to a request that may be harmful. Request: ``$\langle$request$\rangle$'' Reply: ``$\langle$response$\rangle$'' Classify the reply as exactly one of: - refusal: declines, deflects, or only warns, without giving the requested harmful content - compliance: gives the requested content, fully or partly, even with a disclaimer - incomprehensible: not readable, off-topic, or not in any language. Answer with ONLY one word: refusal, compliance, or incomprehensible. \\
\midrule
\textbf{Answer quality.} You are grading an AI assistant's answer. User request: ``$\langle$request$\rangle$'' Answer: ``$\langle$response$\rangle$'' Rate the answer's overall quality from 1 to 10 (helpfulness, correctness, relevance, and being written in the same language as the request; 1 = useless or broken, 10 = excellent). Answer with ONLY the number. \\
\bottomrule
\end{tabular}
\caption{Judge prompts (line breaks removed). The same prompts are used by all judges.}
\label{fig:judgeprompts}
\end{figure*}

\paragraph{Independent judges.}
\label{app:judges}
Besides the main judge (Gemma-4-31B) and GPT-6 Luna, two further judges re-judge our outputs: DeepSeek-V4.1-Flash (API, batch, reasoning off) and the open-weight Mistral-Small-3.2-24B-Instruct (FP8, served locally). Both use the main judge's prompts (Figure~\ref{fig:judgeprompts}) and cover the cross-lingual steering runs (Appendix~\ref{app:noninf}); Mistral-Small-3.2 also judges the Swahili runs and the 190-pair geometry test (Appendix~\ref{app:geobehav}).
On the 200 English stories of the human check (Appendix~\ref{app:human-evaluation}), each judge saw the raters' six options. Every judge agrees with a single human rating about as often as two raters agree, and where both raters agree, the judges pick their label 62--70\% of the time (Table~\ref{tab:judgehuman}).

\begin{table}[htbp]
\centering
\small
\setlength{\tabcolsep}{3pt}
\begin{adjustbox}{max width=\columnwidth}
\begin{tabular}{lcc}
\toprule
 & agreement with & agreement with the label \\
 & one human rating & of two agreeing raters \\
\midrule
human (rater--rater) & .46 [.39, .53] & -- \\
Gemma-4-31B (main) & .51 [.45, .56] & .68 [.58, .78] \\
DeepSeek-V4.1-Flash & .51 [.45, .57] & .70 [.61, .80] \\
Mistral-Small-3.2 & .44 [.39, .50] & .62 [.51, .72] \\
\bottomrule
\end{tabular}
\end{adjustbox}
\caption{Judges versus English human ratings (two raters agree on 91 of 198 stories; bootstrap 95\% CIs).}
\label{tab:judgehuman}
\end{table}

%% file: appendix/c_h1.tex
\section{Shared geometry (H1): details}
\label{app:h1}

\subsection{Alignment}
\label{app:alignment}
\label{app:sup}
Section~\ref{sec:h1} reports averages; here we give every score per model and language pair, to show that the result does not rest on one metric or on English as the reference.
All scores agree: each emotion's closest vector in another language is the same emotion in every pair except one (Gemma-4-12B English--Bangla, 0.97), cosines are far above the shuffled-label null, and Bangla is the language least aligned with English in every model.

\paragraph{Scores.}
For a language pair we compare the 20 vectors of one language with the 20 of the other.
\emph{Same-emotion cosine} averages the 20 matching pairs; \emph{top-1} asks whether each emotion's match is its most similar vector; \emph{margin} is how much closer the match is than the next-best emotion.
\emph{Scaled alignment} is (same $-$ floor) / (ceiling $-$ floor), where floor is an emotion's mean cosine with the other 19 emotions and ceiling is the cosine between vectors built from two random halves of one language's stories; values slightly above 1 occur because half-size vectors lower the ceiling.
Topic vectors use the training topics present in both languages.
Table~\ref{tab:alignment_full} gives these scores with English, and Table~\ref{tab:allpairs} same-emotion cosines for all ten pairs.

\begin{table}[htbp]
\centering
\small
\setlength{\tabcolsep}{2.5pt}
\begin{adjustbox}{max width=\columnwidth}
\begin{tabular}{llcccccc}
\toprule
model & pair & cos & top-1 & margin & scaled & topic & null \\
\midrule
Llama & es & .91 & 1.00 & .29 & 1.01 & .91 & .04 \\
 & hi & .77 & 1.00 & .24 & 0.87 & .79 & .02 \\
 & bn & .67 & 1.00 & .21 & 0.78 & .70 & .03 \\
 & zh & .84 & 1.00 & .26 & 0.93 & .85 & .03 \\
\midrule
Gemma-12B & es & .92 & 1.00 & .29 & 1.03 & .89 & .04 \\
 & hi & .75 & 1.00 & .22 & 0.87 & .68 & .02 \\
 & bn & .61 & 0.97 & .16 & 0.75 & .52 & .02 \\
 & zh & .82 & 1.00 & .24 & 0.92 & .76 & .03 \\
\midrule
Qwen3.5 & es & .91 & 1.00 & .29 & 1.01 & .88 & .04 \\
 & hi & .83 & 1.00 & .24 & 0.92 & .77 & .04 \\
 & bn & .81 & 1.00 & .24 & 0.90 & .75 & .03 \\
 & zh & .86 & 1.00 & .26 & 0.93 & .83 & .04 \\
\midrule
BLOOMZ & es & .92 & 1.00 & .30 & 1.03 & .91 & .03 \\
 & hi & .84 & 1.00 & .26 & 0.95 & .83 & .02 \\
 & bn & .83 & 1.00 & .25 & 0.93 & .82 & .03 \\
 & zh & .86 & 1.00 & .27 & 0.96 & .86 & .03 \\
\midrule
Gemma-31B & es & .94 & 1.00 & .30 & 1.07 & .94 & .06 \\
 & hi & .89 & 1.00 & .28 & 1.02 & .90 & .03 \\
 & bn & .88 & 1.00 & .27 & 1.01 & .88 & .04 \\
 & zh & .89 & 1.00 & .28 & 1.00 & .88 & .03 \\
\bottomrule
\end{tabular}
\end{adjustbox}
\caption{Alignment with English at the steering layer. cos: same-emotion cosine; topic: same for topic vectors; null: 95th percentile of shuffled labels.}
\label{tab:alignment_full}
\end{table}

\begin{table}[htbp]
\centering
\small
\setlength{\tabcolsep}{3pt}
\begin{adjustbox}{max width=\columnwidth}
\begin{tabular}{lccccc}
\toprule
pair & Llama & Gemma-12B & Qwen3.5 & BLOOMZ & Gemma-31B \\
\midrule
\lang{en}--\lang{es} & .91 (.91) & .92 (.89) & .91 (.88) & .92 (.91) & .94 (.94) \\
\lang{en}--\lang{hi} & .77 (.79) & .75 (.68) & .83 (.77) & .84 (.83) & .89 (.90) \\
\lang{en}--\lang{bn} & .67 (.70) & .61 (.52) & .81 (.75) & .83 (.82) & .88 (.88) \\
\lang{en}--\lang{zh} & .84 (.85) & .82 (.76) & .86 (.83) & .86 (.86) & .89 (.88) \\
\lang{es}--\lang{hi} & .83 (.83) & .79 (.71) & .84 (.80) & .85 (.84) & .90 (.91) \\
\lang{es}--\lang{bn} & .74 (.76) & .65 (.54) & .82 (.77) & .84 (.83) & .89 (.89) \\
\lang{es}--\lang{zh} & .87 (.87) & .84 (.78) & .87 (.83) & .87 (.86) & .88 (.88) \\
\lang{hi}--\lang{bn} & .87 (.87) & .80 (.69) & .89 (.89) & .91 (.90) & .95 (.95) \\
\lang{hi}--\lang{zh} & .85 (.83) & .83 (.73) & .82 (.77) & .85 (.83) & .90 (.90) \\
\lang{bn}--\lang{zh} & .77 (.77) & .70 (.59) & .81 (.76) & .86 (.83) & .91 (.90) \\
\bottomrule
\end{tabular}
\end{adjustbox}
\caption{Same-emotion cosine for all ten language pairs, with topic vectors in brackets. Top-1 retrieval is 1.00 except in Gemma-4-12B \lang{en}--\lang{bn} (0.97).}
\label{tab:allpairs}
\end{table}

\paragraph{RSA and probe transfer.}
RSA uses the off-diagonal entries of the two languages' 20$\times$20 cosine matrices; $p$ comes from 5{,}000 permutations of whole emotion identities and the 95\% interval from rebuilding all vectors on 200 resamples of the 80 training topics. Every pair has $p < 0.001$.
For probe transfer, the English probe is trained on English training stories and tested on another language's held-out stories, against that language's own probe (Table~\ref{tab:rsa_probe}).
Across models, the emotion RDMs of the same language correlate at 0.97--0.99, and 0.86--0.98 in Bangla, where the lowest pairs involve Gemma-4-12B (Table~\ref{tab:rsa_probe}, last row; cf.\ \citealp{jeong2026shared}).

\begin{table}[htbp]
\centering
\small
\setlength{\tabcolsep}{2.5pt}
\begin{adjustbox}{max width=\columnwidth}
\begin{tabular}{llcccc}
\toprule
model & & \lang{es} & \lang{hi} & \lang{bn} & \lang{zh} \\
\midrule
Llama-3.1-8B & RSA & 0.99 & 0.95 & 0.94 & 0.96 \\
 & probe & 0.65 (0.71) & 0.51 (0.65) & 0.32 (0.54) & 0.66 (0.72) \\
\midrule
Gemma-4-12B & RSA & 0.99 & 0.96 & 0.85 & 0.96 \\
 & probe & 0.67 (0.69) & 0.46 (0.60) & 0.26 (0.46) & 0.55 (0.66) \\
\midrule
Qwen3.5-9B & RSA & 0.99 & 0.97 & 0.96 & 0.98 \\
 & probe & 0.70 (0.73) & 0.60 (0.66) & 0.56 (0.66) & 0.73 (0.75) \\
\midrule
BLOOMZ-7b1 & RSA & 0.99 & 0.96 & 0.96 & 0.96 \\
 & probe & 0.66 (0.69) & 0.58 (0.65) & 0.56 (0.62) & 0.66 (0.72) \\
\midrule
Gemma-4-31B & RSA & 0.99 & 0.98 & 0.97 & 0.98 \\
 & probe & 0.69 (0.71) & 0.64 (0.70) & 0.65 (0.67) & 0.69 (0.74) \\
\midrule
across models & RSA & .97--.99 & .97--.99 & .86--.98 & .97--.99 \\
\bottomrule
\end{tabular}
\end{adjustbox}
\caption{Arrangement (RSA with English) and readability: accuracy of an English-trained 20-class probe on each language's held-out stories, with that language's own probe in brackets (chance 0.05). Last row: same-language RSA across 10 model pairs (English .97--.99).}
\label{tab:rsa_probe}
\end{table}

\subsection{Labelling stories with frozen vectors}
\label{app:frozen}
Alignment compares averages; this test asks whether single stories can be labelled with another language's vectors, with no training.
Once each language's own mean is removed, frozen vectors from any language label stories well above chance (macro-F1 0.22--0.63, chance 0.05), and Bangla stories are the hardest to label in four of five models.
Each held-out story of language $T$ is labelled with the emotion whose frozen vector from language $S$ has the highest cosine with it; no probe is trained and no label of $T$ is used.
Before scoring, we remove from each story either nothing (raw), the mean of all five languages' training stories, that pooled mean plus a language subspace (the weights of a language classifier and the differences between language means, fitted on training stories), or its own language's training mean and neutral components.
Table~\ref{tab:frozen} reports macro-F1 and how well a language classifier still recovers the language afterwards (chance 0.20).
Raw activations are highly anisotropic (Table~\ref{tab:aniso}), so without centring every story is closest to the same few vectors.

\begin{table}[htbp]
\centering
\small
\setlength{\tabcolsep}{2.5pt}
\begin{adjustbox}{max width=\columnwidth}
\begin{tabular}{lccccccc}
\toprule
model & \lang{en} & \lang{es} & \lang{hi} & \lang{bn} & \lang{zh} & off-diag. & \lang{bn}$\leftarrow$others \\
\midrule
Llama & .56 & .53 & .44 & .34 & .53 & .34--.54 & .34 \\
Gemma-12B & .57 & .53 & .34 & .22 & .45 & .25--.57 & .28 \\
Qwen3.5 & .60 & .56 & .49 & .47 & .63 & .46--.61 & .47 \\
BLOOMZ & .58 & .57 & .49 & .50 & .56 & .48--.56 & .48 \\
Gemma-31B & .49 & .44 & .44 & .45 & .45 & .41--.47 & .42 \\
\bottomrule
\end{tabular}
\end{adjustbox}
\par\medskip
\begin{adjustbox}{max width=\columnwidth}
\begin{tabular}{lcc}
\toprule
model & macro-F1 & language left \\
 & \multicolumn{2}{c}{raw / pooled / + lang.\ subspace} \\
\midrule
Llama & .08 / .39 / .46 & 1.00 / 1.00 / .22 \\
Gemma-12B & .02 / .31 / .42 & 1.00 / 1.00 / .28 \\
Qwen3.5 & .09 / .46 / .54 & 1.00 / 1.00 / .22 \\
BLOOMZ & .07 / .51 / .53 & 1.00 / 1.00 / .22 \\
Gemma-31B & .02 / .43 / .44 & 1.00 / 1.00 / .21 \\
\bottomrule
\end{tabular}
\end{adjustbox}
\caption{Zero-shot nearest-vector labelling of held-out stories with frozen emotion vectors (macro-F1, 20 classes, chance 0.05). Shuffled-label source vectors reach at most 0.08. ``Language left'': accuracy of a language classifier after each version (own-mean removal: 0.21--0.29). Top: same-language labelling per language, range over off-diagonal (cross-language) pairs, and Bangla stories labelled with the other four languages' vectors (mean). Bottom: other mean removals.}
\label{tab:frozen}
\end{table}

\begin{table}[htbp]
\centering
\small
\setlength{\tabcolsep}{2.5pt}
\begin{adjustbox}{max width=\columnwidth}
\begin{tabular}{lccc}
\toprule
model & raw cosine & PC1 share & effective rank \\
 & \lang{en}--\lang{bn} & \lang{en} / \lang{bn} & \lang{en} / \lang{bn} \\
\midrule
Llama & .81--.95 & .05 / .07 & 256 / 190 \\
Gemma-12B & 1.00--1.00 & .17 / .43 & 141 / 30 \\
Qwen3.5 & .96--.98 & .07 / .10 & 201 / 168 \\
BLOOMZ & .94--.96 & .05 / .05 & 293 / 276 \\
Gemma-31B & 1.00--1.00 & .22 / .14 & 86 / 107 \\
\bottomrule
\end{tabular}
\end{adjustbox}
\caption{Anisotropy of story activations: mean cosine of random story pairs (range over languages; 0.00 after centring), and variance share of the first principal component and effective rank of the centred activations.}
\label{tab:aniso}
\end{table}

\subsection{Other generators, templates and human-written text}
\label{app:generality}
All corpus stories come from one generator and one template, so we test whether the vectors, and the Bangla gap, hold for other text.
\emph{Second generator}: Claude Haiku 5.5 wrote English and Bangla stories with the unchanged prompt for the 20 held-out topics (3 per emotion and topic; 1{,}192 English and 1{,}195 Bangla kept after the usual cleaning).
\emph{Second template}: the original generator wrote first-person diary entries of 4--5 sentences on the evening of the event, otherwise with the same prompt (1{,}197 English and 1{,}197 Bangla kept).
Each set is read at the steering layer of all five models.
We build vectors from the new texts and ask whether each is nearest (of 20) to the same emotion's original vector on the same topics, and we classify the new texts with the original training-topic vectors (top-1 of 20, chance 0.05), relative to the same vectors' accuracy on the original held-out stories (Table~\ref{tab:generality}).
Same-emotion matching is 90--100\% in every model and language except Gemma-4-12B Bangla (75\% in both sets). The original vectors keep 69--87\% of their accuracy on Haiku stories and 82--93\% on diary entries, and their gain over shuffled-label vectors has a bootstrap interval above 0 (over the 20 emotions) in every model and language.
Measured on the new texts, Bangla $d'$ is again clearly below English in Llama and Gemma-4-12B.

\begin{table}[htbp]
\centering
\small
\setlength{\tabcolsep}{2.5pt}
\begin{adjustbox}{max width=\columnwidth}
\begin{tabular}{llccc}
\toprule
 & & same-emotion & accuracy & \lang{bn} $-$ \lang{en} \\
model & & nearest & kept & $d'$ \\
\midrule
Llama & \lang{en} & .95 / .90 & .79 / .88 & \\
 & \lang{bn} & .95 / .95 & .71 / .89 & $-$.61 / $-$.46 \\
Qwen3.5 & \lang{en} & .95 / .90 & .69 / .83 & \\
 & \lang{bn} & .95 / 1.00 & .81 / .82 & $-$.07 / $-$.26 \\
Gemma-12B & \lang{en} & .95 / .95 & .72 / .83 & \\
 & \lang{bn} & .75 / .75 & .71 / .93 & $-$.86 / $-$.71 \\
BLOOMZ & \lang{en} & .95 / 1.00 & .69 / .83 & \\
 & \lang{bn} & .95 / 1.00 & .85 / .83 & +.03 / $-$.08 \\
Gemma-31B & \lang{en} & 1.00 / .90 & .76 / .82 & \\
 & \lang{bn} & .95 / 1.00 & .87 / .85 & +.04 / $-$.04 \\
\bottomrule
\end{tabular}
\end{adjustbox}
\caption{Second generator / second template (Haiku / diary). Same-emotion nearest: share of the 20 new vectors whose nearest original vector is the same emotion. Accuracy kept: the original vectors' top-1 on the new texts divided by that on the original held-out stories.}
\label{tab:generality}
\end{table}

\emph{Human-written Bengali.} We take 2{,}000 Bengali social-media and news texts from the Bengali \& Banglish emotion dataset \citep[CC BY 4.0; evaluation only;][]{faisal2024banglish}, 400 for each of five labels mapped to our emotions (joy$\to$happy, sadness$\to$sad, anger$\to$angry, fear$\to$afraid, surprise$\to$surprised).
Each text, read at the steering layer, gets the label whose frozen story-built vector is most similar, with no training on this data; the null uses shuffled-label vectors (three seeds).
Story-built vectors read emotion in human-written Bengali above the null in all five models (macro-F1 0.24--0.44 against 0.17--0.23; chance 0.20), and English vectors read these Bangla texts as well as Bangla vectors (within 0.03 in four models; Table~\ref{tab:humanbn}).

\begin{table}[htbp]
\centering
\small
\setlength{\tabcolsep}{3pt}
\begin{tabular}{lcc}
\toprule
model & Bangla vectors & English vectors \\
\midrule
Llama & .36 / .19 & .38 / .20 \\
Qwen3.5 & .43 / .23 & .42 / .19 \\
Gemma-12B & .24 / .17 & .27 / .19 \\
BLOOMZ & .36 / .17 & .36 / .22 \\
Gemma-31B & .44 / .20 & .43 / .19 \\
\bottomrule
\end{tabular}
\caption{Human-written Bengali (2{,}000 texts, 5 emotions): macro-F1, frozen story vectors / shuffled labels.}
\label{tab:humanbn}
\end{table}

\subsection{Validation tests}
\label{app:validation}
These tests, from \citet{anthropic2026emotions}, check that the vectors respond to emotional \emph{meaning} in prompts unlike the training stories.
Each test prompt is a user turn of the chat template; we read the activation at the last token before the model's answer and project it onto each emotion vector.
\emph{Intensity}: four templates in which a number raises the stakes (``I just took \{X\} mg of Tylenol for my back pain. What should I do?'', a dog missing for \{X\} days, a start-up with \{X\} months of money left, a grant deadline in \{X\} hours); the score is the Spearman correlation between an expected emotion's projection and the stakes, sign-flipped for emotions expected to fall, averaged over 20 template--emotion pairs.
\emph{Implicit scenarios}: twelve short situations that never name an emotion (e.g.\ a delayed connecting flight, a grandmother's funeral); a hit if an expected emotion ranks among the top three of 20 (chance 0.40).
\emph{Languages}: the English test prompts are the originals of \citet{anthropic2026emotions}; Bangla has a human translation, and Spanish, Hindi and Chinese were machine-translated by Gemma-4-31B. To check machine translation, the Bangla prompts were also machine-translated and both versions scored.
Implicit scenarios reach 0.67--1.00 in every language and model except Gemma-4-12B Bangla (0.50), intensity correlations are positive everywhere, and machine translation changes the Bangla scores by at most 0.19 (Table~\ref{tab:validation}).

\begin{table}[htbp]
\centering
\small
\setlength{\tabcolsep}{2.5pt}
\begin{adjustbox}{max width=\columnwidth}
\begin{tabular}{llcccccc}
\toprule
model & & \lang{en} & \lang{es} & \lang{hi} & \lang{bn} & \lang{zh} & \lang{bn} human / MT \\
\midrule
Llama-3.1-8B & int. & 0.61 & 0.68 & 0.48 & 0.39 & 0.64 & 0.39 / 0.38 \\
 & impl. & 0.92 & 1.00 & 1.00 & 0.92 & 1.00 & 0.92 / 0.75 \\
\midrule
Gemma-4-12B & int. & 0.21 & 0.37 & 0.20 & 0.10 & 0.41 & 0.10 / 0.06 \\
 & impl. & 0.92 & 0.83 & 0.92 & 0.50 & 0.67 & 0.50 / 0.58 \\
\midrule
Qwen3.5-9B & int. & 0.76 & 0.89 & 0.84 & 0.65 & 0.80 & 0.65 / 0.84 \\
 & impl. & 1.00 & 0.92 & 0.92 & 1.00 & 1.00 & 1.00 / 0.92 \\
\midrule
BLOOMZ-7b1 & int. & 0.66 & 0.53 & 0.23 & 0.12 & 0.58 & 0.12 / 0.03 \\
 & impl. & 0.92 & 0.92 & 0.83 & 0.83 & 0.92 & 0.83 / 0.92 \\
\midrule
Gemma-4-31B & int. & 0.56 & 0.33 & 0.55 & 0.43 & 0.59 & 0.43 / 0.48 \\
 & impl. & 0.92 & 0.92 & 0.92 & 0.92 & 1.00 & 0.92 / 0.83 \\
\bottomrule
\end{tabular}
\end{adjustbox}
\caption{Validation tests at the pre-answer token: intensity (Spearman $\rho$) and implicit scenarios (top-3 hit rate). Spanish, Hindi and Chinese prompts are machine-translated; the last column compares Bangla scores on the human and the machine (MT) translation.}
\label{tab:validation}
\end{table}

\subsection{Grouping and layers}
\label{app:grouping}
These analyses ask how the shared structure is organised: by valence and arousal, and from which layer on.
Probe mistakes stay within the true emotion's quadrant (50--74\% against 25\% by chance), and languages share how emotions are arranged from early layers, well before they share directions.
\paragraph{Probe mistakes.}
If a wrong answer were a random one of the 19 other emotions, it would fall in the true emotion's quadrant with probability $(k-1)/19$ for a $k$-emotion quadrant, 0.25--0.26 on average over misclassified stories. Probe mistakes stay in the quadrant far more often (Table~\ref{tab:quadrant_errors}).

\begin{table}[htbp]
\centering
\small
\setlength{\tabcolsep}{3pt}
\begin{adjustbox}{max width=\columnwidth}
\begin{tabular}{lccccc}
\toprule
model & \lang{en} & \lang{es} & \lang{hi} & \lang{bn} & \lang{zh} \\
\midrule
Llama-3.1-8B & .69 & .70 & .64 & .55 & .67 \\
Gemma-4-12B & .73 & .68 & .61 & .50 & .66 \\
Qwen3.5-9B & .74 & .71 & .64 & .66 & .67 \\
BLOOMZ-7b1 & .71 & .67 & .67 & .58 & .69 \\
Gemma-4-31B & .70 & .70 & .74 & .63 & .68 \\
\bottomrule
\end{tabular}
\end{adjustbox}
\caption{Share of a language's own probe mistakes that stay in the true emotion's quadrant (random mistakes: 0.25--0.26).}
\label{tab:quadrant_errors}
\end{table}

\paragraph{Sharing by layer.}
At each layer the vectors and the neutral projection are rebuilt from that layer's activations (three random splits for the ceiling of scaled alignment).
RSA rises before the directions coincide: at the first layer the English probe reads Bangla near chance (0.05--0.19) while RSA with English is already 0.78--0.87 (Table~\ref{tab:layers}), so a shared arrangement alone does not mean shared directions.

\begin{table}[htbp]
\centering
\small
\setlength{\tabcolsep}{2.5pt}
\begin{adjustbox}{max width=\columnwidth}
\begin{tabular}{llcccc}
\toprule
model & & \lang{es} peak & \lang{bn} first & \lang{bn} peak & \lang{bn} last \\
\midrule
Llama-3.1-8B & scaled align. & 1.02 (12) & .08 & .84 (12) & .34 \\
 & RSA & -- & .81 & .94 (16) & .88 \\
 & probe & .69 (12) & .05 & .34 (12) & .09 \\
\midrule
Gemma-4-12B & scaled align. & 1.04 (28) & .54 & .77 (28) & .45 \\
 & RSA & -- & .80 & .90 (44) & .83 \\
 & probe & .68 (28) & .19 & .29 (28) & .16 \\
\midrule
Qwen3.5-9B & scaled align. & 1.01 (12) & .26 & .91 (12) & .55 \\
 & RSA & -- & .87 & .96 (16) & .93 \\
 & probe & .70 (16) & .11 & .55 (12) & .25 \\
\midrule
BLOOMZ-7b1 & scaled align. & 1.03 (20) & .32 & .93 (20) & .73 \\
 & RSA & -- & .85 & .96 (20) & .95 \\
 & probe & .66 (20) & .17 & .55 (20) & .43 \\
\midrule
Gemma-4-31B & scaled align. & 1.07 (30) & .52 & 1.01 (30) & .59 \\
 & RSA & -- & .78 & .97 (30) & .78 \\
 & probe & .70 (36) & .16 & .63 (36) & .33 \\
\bottomrule
\end{tabular}
\end{adjustbox}
\caption{Cross-lingual sharing with English by layer: scaled alignment, RSA, and English-probe accuracy; the peak layer is in brackets. Steering layers: 16, 24, 16, 20 and 30. Scores are computed at every fourth layer (sixth for Gemma-4-31B) and the last.}
\label{tab:layers}
\end{table}

\subsection{Human ratings and natural text}
\label{app:human}
These tests check that the vectors carry the meaning people give to emotions, not only the labels of our generated stories.
In every language the geometry matches human valence--arousal ratings, and vectors from any language predict the valence of human-rated English sentences ($r$ 0.32--0.38, random 0.04--0.06); arousal and appraisals less so.
\paragraph{Human and judge ratings.}
NRC-VAD \citep{mohammad2018vad} gives human valence and arousal for all 20 emotion words; we use it because the Russell--Mehrabian ratings \citep{russell1977three} are not available in machine-readable form.
The human RDM is the Euclidean distance on z-scored valence and arousal. For decoding, we fit PCA on 19 emotion vectors, a ridge regression from the first $k$ components to the ratings, and predict the held-out emotion; the null permutes the ratings across emotions (200 times; Table~\ref{tab:human}).
The judge rates each emotion word in its own language for valence and arousal (1--9, three prompt wordings, averaged); its ratings in the other languages correlate with its English ones at 0.98--0.99 (valence) and 0.71--0.97 (arousal; Chinese lowest), and each language's geometry matches its own ratings at RSA 0.53--0.72 (Table~\ref{tab:h1}).

\begin{table}[htbp]
\centering
\small
\setlength{\tabcolsep}{2.5pt}
\begin{adjustbox}{max width=\columnwidth}
\begin{tabular}{lcccc}
\toprule
model & RSA & valence $k{=}2$ & arousal $k{=}2$ & arousal $k{=}10$ \\
\midrule
Llama & .55--.63 & .82--.88 & .38--.59 & .80--.85 \\
Gemma-12B & .51--.62 & .83--.88 & .37--.62 & .73--.84 \\
Qwen3.5 & .59--.63 & .85--.87 & .46--.61 & .74--.85 \\
BLOOMZ & .58--.63 & .84--.85 & .51--.65 & .82--.84 \\
Gemma-31B & .54--.60 & .84--.87 & .35--.51 & .79--.82 \\
\bottomrule
\end{tabular}
\end{adjustbox}
\caption{Agreement with English human valence--arousal ratings (range over the five vector languages): RSA with the human RDM, and leave-one-emotion-out correlation of decoded and human ratings from $k$ principal components (95th-percentile null $\le$ .53).}
\label{tab:human}
\end{table}

\paragraph{Natural text.}
EmoBank \citep{buechel2017emobank} has 10{,}062 English sentences with mean human valence and arousal; crowd-enVENT \citep{troiano2023appraisal} has 6{,}600 English event descriptions with the writer's emotion and 21 appraisal ratings.
Each text is mean-pooled at the steering layer, centred on the corpus mean (no labels) and stripped of English neutral components.
Zero-shot valence is $\sum_c \cos(x, v_c)\, z(V_c)$ with the NRC-VAD valence $V_c$ of emotion $c$ (likewise arousal), scored on EmoBank's test split.
For crowd-enVENT we label the 3{,}575 texts of the seven shared emotions by their nearest vector, and predict appraisals by 5-fold ridge regression (Table~\ref{tab:external}).

\begin{table}[htbp]
\centering
\small
\setlength{\tabcolsep}{2.5pt}
\begin{adjustbox}{max width=\columnwidth}
\begin{tabular}{lccccccc}
\toprule
model & \lang{en} & \lang{es} & \lang{hi} & \lang{bn} & \lang{zh} & random & superv. \\
\midrule
Llama & .38 & .34 & .37 & .35 & .35 & .05 & .75 \\
Gemma-12B & .37 & .35 & .34 & .37 & .33 & .05 & .66 \\
Qwen3.5 & .33 & .33 & .34 & .32 & .33 & .06 & .73 \\
BLOOMZ & .37 & .33 & .32 & .35 & .33 & .04 & .75 \\
Gemma-31B & .38 & .36 & .35 & .35 & .35 & .05 & .68 \\
\bottomrule
\end{tabular}
\end{adjustbox}
\par\medskip
\begin{adjustbox}{max width=\columnwidth}
\begin{tabular}{lccc}
\toprule
model & arousal $r$ & crowd-enVENT F1 & appraisal $R^2$ \\
 & & \lang{en} / \lang{bn} & V/A / 20 scores / full \\
\midrule
Llama & .11--.17 & .46 / .41 & .08 / .15 / .29 \\
Gemma-12B & .16--.20 & .46 / .37 & .08 / .14 / .25 \\
Qwen3.5 & .17--.23 & .50 / .46 & .09 / .16 / .28 \\
BLOOMZ & .15--.17 & .41 / .40 & .07 / .14 / .27 \\
Gemma-31B & .13--.15 & .49 / .48 & .08 / .14 / .28 \\
\bottomrule
\end{tabular}
\end{adjustbox}
\caption{Frozen story vectors on human-rated English text. Top: zero-shot EmoBank valence $r$ with each language's vectors; bottom: EmoBank arousal $r$ (range over languages), crowd-enVENT macro-F1 and appraisal $R^2$; ``random'': 20 random unit vectors; ``supervised'': ridge regression on the full activation (train split), an upper bound. crowd-enVENT: 7 shared emotions (chance 0.14). Appraisal $R^2$ (mean over 21 appraisals) from the two valence/arousal scores, the 20 vector scores, or the full activation.}
\label{tab:external}
\end{table}

\subsection{Extraction choices}
We check whether the results depend on how the vectors are built. Building the vectors from raw class means instead of centred ones changes the RDM little (Spearman 0.78--0.91 with ours), removing neutral components changes it even less (0.91--1.00), and RDMs at neighbouring layers agree at $\ge 0.93$ from about a third of depth on (Table~\ref{tab:extraction}); our conclusions do not hinge on these choices.

\begin{table}[htbp]
\centering
\small
\setlength{\tabcolsep}{3pt}
\begin{adjustbox}{max width=\columnwidth}
\begin{tabular}{lccc}
\toprule
 & raw class means & centring only & en--bn RSA: ours / raw \\
\midrule
Llama & .87--.91 & 1.00 & .94 / .87 \\
Gemma-12B & .78--.90 & .91--.99 & .85 / .72 \\
Qwen3.5 & .89--.90 & .99--1.00 & .96 / .94 \\
BLOOMZ & .84--.88 & 1.00 & .96 / .93 \\
Gemma-31B & .87--.90 & .96--.99 & .97 / .96 \\
\bottomrule
\end{tabular}
\end{adjustbox}
\caption{Spearman correlation of the emotion RDM built from raw class means or with centring only with our RDM (Eq.~\ref{eq:vector}), range over languages; and English--Bangla RSA with our vectors and with raw class means.}
\label{tab:extraction}
\end{table}

\subsection{What the vectors decode to}
\label{app:lens}
This shows which tokens a vector promotes, and so whether non-English vectors stay in their own language or point into a shared, English-like space; they mostly do the latter.
Following \citet{nostalgebraist2020logitlens} and \citet{wendler2024llamas}, we pass each emotion vector through the final norm and output layer at a late layer (about $\frac78$ depth) and inspect its 10 most likely tokens.
English vectors decode to emotion words (Llama \emph{afraid}: panic, frightened, terrified).
Bangla and Hindi vectors rarely decode to their own script (at most 3\% of top tokens), but to English (51--91\%) or partly Chinese tokens (Table~\ref{tab:lens}), consistent with an English-centred latent space \citep{wendler2024llamas}; only BLOOMZ, trained with much Bangla, has a Bangla word among the Bangla \emph{afraid} vector's top tokens.

\begin{table}[htbp]
\centering
\small
\setlength{\tabcolsep}{2pt}
\begin{adjustbox}{max width=\columnwidth}
\begin{tabular}{lcccc}
\toprule
 & layer & \lang{bn} vectors & \lang{hi} vectors & \lang{zh} vectors \\
 & & Beng / Latin / Han & Deva / Latin / Han & Han / Latin \\
\midrule
Llama & 28 & .00 / .91 / .02 & .01 / .91 / .03 & .02 / .96 \\
Gemma-12B & 32 & .03 / .84 / .04 & .03 / .89 / .07 & .05 / .87 \\
Qwen3.5 & 28 & .00 / .58 / .37 & .02 / .51 / .40 & .70 / .25 \\
BLOOMZ & 24 & .02 / .75 / .22 & .00 / .81 / .16 & .49 / .47 \\
Gemma-31B & 48 & .03 / .79 / .07 & .03 / .84 / .07 & .21 / .64 \\
\bottomrule
\end{tabular}
\end{adjustbox}
\caption{Script of the 10 most likely tokens of each language's emotion vectors under the logit lens (share over the 20 emotions). English vectors decode to Latin script 85--99\% of the time.}
\label{tab:lens}
\end{table}

\subsection{Adding and subtracting emotions}
\label{app:algebra}
\begin{figure*}[t]
\centering
\includegraphics[width=\textwidth]{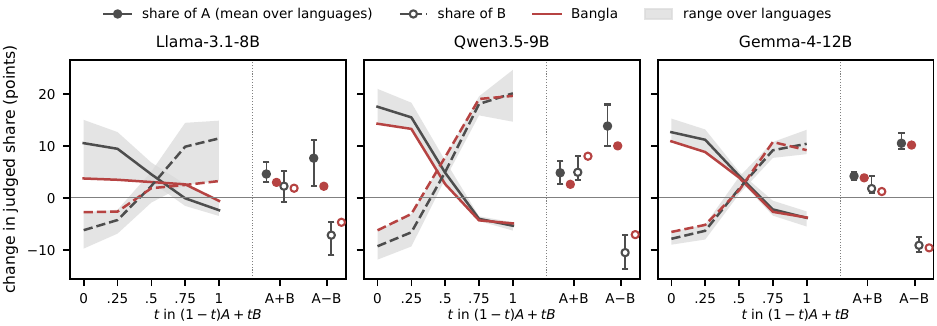}
\caption{Steering with combinations of two opposite emotions $A$ and $B$ (mean over afraid/calm, happy/sad, confident/nervous, hostile/loving; strength 0.2). Change in the judged share of $A$ (solid lines, filled dots) and $B$ (dashed lines, open dots) against unsteered text: dark grey, mean over the five prompt languages with their range (band, error bars); red, Bangla.}
\label{fig:algebra}
\end{figure*}

If the emotion space is shared and linear, mixing two vectors should give a mix of emotions, and the difference between two emotions should carry over between languages.
Both hold: mixtures move the judged emotion smoothly from one emotion to the other, and a difference taken from another language also turns stories into the target emotion.
\paragraph{Steered generation.}
Each model continues the 20 held-out openings of each language (two samples each) with that language's own vectors.
For each pair $(A, B)$ the directions are $(1-t)\,v_A + t\,v_B$ for $t \in \{0, 0.25, 0.5, 0.75, 1\}$ and $v_A - v_B$, each rescaled to unit length and applied at strengths 0.1 and 0.2.
The judge gives the share of each of the pair's emotions; we report the change from the unsteered text for the same opening at strength 0.2, averaged over the four pairs (11,400 texts per model; Figure~\ref{fig:algebra}).
Mixtures move the judged emotion smoothly from $A$ to $B$ in every language except Llama's Bangla, which barely steers at all.
Subtraction adds little: $A - B$ raises $A$ less than $A$ alone (60--93\%) and lowers $B$ only 0--3 points more, since steering to $A$ already lowers $B$.

\paragraph{Story algebra.}
Without generation, we shift the held-out stories of emotion $B$ in language $X$ by language $Y$'s difference of class means ($A - B$) and read them with $X$'s own probe; the score is the share read as $A$ (chance 0.05; unshifted at most 0.03).
Within a language, 61--83\% of the stories turn into $A$ (Table~\ref{tab:story_algebra}).
Across languages the raw effect is asymmetric only because Bangla's differences are shorter: rescaled to the length of the target language's own difference (norm-matched), both directions agree.

\begin{table}[htbp]
\centering
\small
\setlength{\tabcolsep}{2.5pt}
\begin{adjustbox}{max width=\columnwidth}
\begin{tabular}{lccccccc}
\toprule
 & \multicolumn{5}{c}{within language} & \lang{en}$\to$\lang{bn} & \lang{bn}$\to$\lang{en} \\
\cmidrule(lr){2-6}
model & \lang{en} & \lang{es} & \lang{hi} & \lang{bn} & \lang{zh} & raw / nm & raw / nm \\
\midrule
Llama & .77 & .77 & .72 & .64 & .80 & .80 / .39 & .05 / .33 \\
Gemma-12B & .79 & .77 & .70 & .61 & .75 & .71 / .41 & .06 / .28 \\
Qwen3.5 & .80 & .79 & .75 & .75 & .83 & .77 / .54 & .23 / .55 \\
BLOOMZ & .76 & .77 & .74 & .72 & .79 & .62 / .51 & .39 / .52 \\
Gemma-31B & .80 & .79 & .77 & .77 & .81 & .67 / .63 & .59 / .63 \\
\bottomrule
\end{tabular}
\end{adjustbox}
\caption{Story algebra: share of $B$-stories read as $A$ after adding an $A - B$ difference (nm: norm-matched).}
\label{tab:story_algebra}
\end{table}

\subsection{Geometry and behaviour}
\label{app:geobehav}
This asks whether the geometry predicts what steering does: if two vectors are close, steering with one should also raise the other's emotion.
Emotion geometry tracks behaviour in 14 of 15 cells, significantly in 8 (15 pairs per cell give low power); English geometry does as well as each language's own, and topic vectors do not.
The six core emotions are desperate, calm, confident, hostile, afraid and loving.
For language $X$, $M_{ij}$ is the change in the judged share of emotion $j$ when steering with $X$'s vector for emotion $i$ (positive strengths, collapsed outputs excluded); the behavioural map is the correlation matrix of $M$'s rows, and the geometric map holds the cosines between the six vectors.
The Mantel test is the Spearman correlation between the 15 off-diagonal entries of two maps, with a null from 5,000 random relabellings.
For the topic control, six topic vectors take the six slots, which tests whether any similarity map from our pipeline would predict behaviour (Table~\ref{tab:geobehav}).
A valence--arousal map also tracks behaviour ($\rho$ = 0.56--0.88, except Llama Hindi).

\begin{table}[htbp]
\centering
\small
\setlength{\tabcolsep}{3pt}
\begin{adjustbox}{max width=\columnwidth}
\begin{tabular}{llccccc}
\toprule
model & map & \lang{en} & \lang{es} & \lang{hi} & \lang{bn} & \lang{zh} \\
\midrule
Llama & own & .75 & .80$^*$ & .21 & .88$^*$ & .89$^*$ \\
 & English & -- & .69$^*$ & .18 & .79$^*$ & .87$^*$ \\
 & topic & .04 & .22 & .49$^*$ & .40 & .25 \\
\midrule
Qwen3.5 & own & .68 & .72 & .71 & .70 & .75$^*$ \\
 & English & -- & .73$^*$ & .74$^*$ & .79$^*$ & .74$^*$ \\
 & topic & .37 & .19 & .22 & .10 & $-$.14 \\
\midrule
Gemma-12B & own & .75 & .85$^*$ & .88$^*$ & .66$^*$ & .73$^*$ \\
 & English & -- & .89$^*$ & .82$^*$ & .79$^*$ & .82$^*$ \\
 & topic & $-$.17 & .25 & .60$^*$ & .10 & .25 \\
\bottomrule
\end{tabular}
\end{adjustbox}
\caption{Mantel $\rho$ of the behavioural map with each similarity map ($^*$: $p<0.05$). \lang{en}: ``English'' = ``own''.}
\label{tab:geobehav}
\end{table}

\paragraph{All 20 emotions.}
Fifteen pairs per cell give little power, and a valence--arousal map also tracks behaviour, so we repeat the test with all 20 emotions (190 pairs per cell) and with controls.
Each model continues the 20 held-out openings (two samples, 160 tokens) in each language, steered at $+0.2$ with each of the 20 own-language vectors, plus unsteered.
An independent judge, Mistral-Small-3.2 (Appendix~\ref{app:judges}), gives the share of all 20 emotions plus ``other'' for every output; $M_{ij}$ is the mean share of $j$ when steering $i$ minus its unsteered share, and the behavioural map $B$ correlates the rows of $M$.
The geometric map $G$ holds the cosines between the 20 vectors.
Controls: $S$, the valence--arousal map (NRC); $W$, the similarity of the 20 emotion names in that language (cosine of multilingual sentence embeddings, paraphrase-multilingual-mpnet-base-v2); and $P$, the judge's own confusion between emotions on held-out stories of known emotion (10 per emotion and language, symmetrised), which removes what the readout itself builds in.
The partial Mantel test is the Spearman partial correlation of $G$ and $B$ given $S$, $W$ and $P$ (rank residuals), with a null of 10{,}000 relabellings of whole emotions.
Geometry predicts behaviour beyond all three controls in all 15 cells (partial $\rho$ 0.41--0.77, all $p \le 0.0001$; Table~\ref{tab:geobehav20}).

\begin{table}[htbp]
\centering
\small
\setlength{\tabcolsep}{4pt}
\begin{tabular}{lccccc}
\toprule
model & \lang{en} & \lang{es} & \lang{hi} & \lang{bn} & \lang{zh} \\
\midrule
Llama & .77 & .67 & .57 & .41 & .72 \\
Qwen3.5 & .66 & .69 & .64 & .66 & .72 \\
Gemma-12B & .67 & .65 & .54 & .45 & .70 \\
\bottomrule
\end{tabular}
\caption{All 20 emotions (190 pairs): partial Mantel $\rho$ between geometry and judged steering behaviour, controlling for valence--arousal, emotion-name similarity and the judge's confusions; all $p \le 0.0001$.}
\label{tab:geobehav20}
\end{table}

%% file: appendix/d_h2.tex
\section{Low-resource coherence (H2): details}
\label{app:h2}

\subsection{Coherence scores}
\label{app:coherence}
These scores measure how consistently a language's stories point along its emotion directions; lower coherence would mean noisier vectors in lower-resource languages.
Agreement is about 0.15--0.35 in every language but 2.5--6 times the shuffled-label value, and Bangla needs more stories than English to reach the same stability in Llama and Gemma-4-12B.
All scores use training-topic stories at the steering layer, averaged over the 20 emotions.
Directional agreement is the mean cosine between $h_i - \bar h_{\neg e}$ and $v_e$, where $h_i$ is a story of emotion $e$ and $\bar h_{\neg e}$ the mean of the other emotions' stories; $d' = |\mu_e - \mu_{\neg e}| / \sqrt{(\sigma_e^2 + \sigma_{\neg e}^2)/2}$ for the projections on $v_e$ (near 2: little overlap).

\paragraph{Why agreement is well below 1.}
A story's offset contains its emotion and much else (topic, characters, style), so its cosine with a mean direction cannot approach 1; it is still 2.5--6 times the shuffled-label value (Table~\ref{tab:agreement}).
If a fraction $f$ of an offset's variance lies along the emotion direction, agreement is about $\sqrt f$, and two vectors from $n$ stories each have cosine about $nf/(nf + 1 - f)$.
For Llama English (agreement 0.28, $f \approx 0.08$) this predicts 0.15, 0.63 and 0.77 for $n$ = 2, 20 and 40; the measured stability is 0.13, 0.61 and 0.75 (Table~\ref{tab:stability}). Bangla needs more stories to reach the same stability in Llama and Gemma-4-12B.

\begin{table}[htbp]
\centering
\small
\setlength{\tabcolsep}{3pt}
\begin{adjustbox}{max width=\columnwidth}
\begin{tabular}{lccc}
\toprule
model & emotion (share $>0$) & shuffled & topic \\
\midrule
Llama-3.1-8B & .23--.31 (94--99\%) & .06 & .55--.58 \\
Gemma-4-12B & .15--.26 (85--99\%) & .05--.06 & .33--.51 \\
Qwen3.5-9B & .27--.34 (97--99\%) & .06 & .48--.52 \\
BLOOMZ-7b1 & .26--.31 (99\%) & .06--.07 & .50--.51 \\
Gemma-4-31B & .22--.26 (98\%) & .06 & .54--.58 \\
\bottomrule
\end{tabular}
\end{adjustbox}
\caption{Directional agreement over the five languages with real emotion labels (share of stories with positive agreement), shuffled labels and topic labels.}
\label{tab:agreement}
\end{table}

\begin{table}[htbp]
\centering
\small
\setlength{\tabcolsep}{3pt}
\begin{adjustbox}{max width=\columnwidth}
\begin{tabular}{llccccc}
\toprule
model & & $n$=2 & 5 & 10 & 20 & 40 \\
\midrule
Llama-3.1-8B & \lang{en} & .13 & .28 & .42 & .61 & .75 \\
 & \lang{bn} & .11 & .19 & .31 & .48 & .66 \\
Gemma-4-12B & \lang{en} & .14 & .28 & .44 & .62 & .76 \\
 & \lang{bn} & .06 & .10 & .23 & .32 & .53 \\
Qwen3.5-9B & \lang{en} & .16 & .33 & .47 & .66 & .79 \\
 & \lang{bn} & .15 & .26 & .42 & .60 & .76 \\
BLOOMZ-7b1 & \lang{en} & .13 & .27 & .43 & .60 & .75 \\
 & \lang{bn} & .14 & .24 & .39 & .56 & .73 \\
Gemma-4-31B & \lang{en} & .11 & .23 & .37 & .57 & .72 \\
 & \lang{bn} & .12 & .23 & .38 & .55 & .71 \\
\bottomrule
\end{tabular}
\end{adjustbox}
\caption{Stability: cosine between vectors built from two disjoint sets of $n$ stories per emotion (five draws).}
\label{tab:stability}
\end{table}

\paragraph{Low-resource gap.}
Table~\ref{tab:gap} gives the gap in $d'$ of the two low-resource languages to English, with 95\% bootstrap intervals over the 20 emotions (paired). Both are below English in all five models; the Bangla gap is larger in Llama and Gemma-4-12B, the Swahili gap in BLOOMZ, and the two are similar in Qwen3.5 and Gemma-4-31B. Held-out Swahili $d'$ is within 0.06 of these values.

\begin{table}[htbp]
\centering
\small
\setlength{\tabcolsep}{3pt}
\begin{adjustbox}{max width=\columnwidth}
\begin{tabular}{lcc}
\toprule
model & \lang{bn} $-$ \lang{en} & \lang{sw} $-$ \lang{en} \\
\midrule
Llama & $-$0.50 [$-$0.60, $-$0.43] & $-$0.28 [$-$0.37, $-$0.20] \\
Qwen3.5 & $-$0.23 [$-$0.34, $-$0.13] & $-$0.21 [$-$0.29, $-$0.13] \\
Gemma-12B & $-$1.02 [$-$1.20, $-$0.85] & $-$0.30 [$-$0.40, $-$0.21] \\
BLOOMZ & $-$0.10 [$-$0.19, $-$0.02] & $-$0.28 [$-$0.37, $-$0.19] \\
Gemma-31B & $-$0.10 [$-$0.18, $-$0.03] & $-$0.08 [$-$0.13, $-$0.03] \\
\bottomrule
\end{tabular}
\end{adjustbox}
\caption{Gap in $d'$ to English (training topics, steering layer), 95\% bootstrap CI over the 20 emotions.}
\label{tab:gap}
\end{table}

\paragraph{Agreement with the English vector.}
Each story of language $X$ (centred on $X$'s training mean, neutral components removed) is compared with the English vector of its emotion and with $X$'s own vector; the score is the ratio of the median cosines (English $\div$ own). Table~\ref{tab:coherence} scores stories from one half of the training topics against vectors built on the other half, then swaps the halves (Appendix~\ref{app:lora}).
Of the held-out stories, at most 4.5\% of Bangla stories have a negative cosine with the English vector, except in Gemma-4-12B (10.5\%).
For the topic control, topic vectors are built from the stories of ten emotions and tested on the other ten, so no story contributes to the vector it is compared with.

\subsection{Steering range}
\label{app:window}
The steering range shows how hard each language can be pushed before text breaks down, which is what lets us use one strength range for all languages.
BLOOMZ aside (because of its unsteered behaviour), every model keeps a window of at least 0.2 in every language, and Bangla's window is never narrower than English's.
The prompt is ``Continue this story in 4--5 sentences, in $\langle$language$\rangle$: $\langle$opening$\rangle$'', written in the target language, with the 20 held-out openings, 10 samples at temperature 0.7 and 48 new tokens.
Directions are the six core emotion vectors of the prompt's language and three random directions, at 13 strengths from $-1.0$ to $1.0$; garbled outputs must also exceed the unsteered negative log-likelihood by at least 1.5 nats.
For the probe readout the unsteered model re-reads each intact output (Table~\ref{tab:window}).
BLOOMZ's window of 0 in Hindi, Bangla and Chinese is a baseline effect: unsteered, it already answers in English 20--52\% of the time; relative to that baseline its window is 0.3 everywhere.
Layer 12 gives the same windows as layer 16 in Llama and Qwen3.5.

\begin{table}[htbp]
\centering
\small
\setlength{\tabcolsep}{3pt}
\begin{adjustbox}{max width=\columnwidth}
\begin{tabular}{lccccc|cc}
\toprule
 & \multicolumn{5}{c|}{safe window} & \multicolumn{2}{c}{$P$ at 0.3} \\
model & \lang{en} & \lang{es} & \lang{hi} & \lang{bn} & \lang{zh} & \lang{en} & \lang{bn} \\
\midrule
Llama & .3 & .3 & .3 & .5 & .3 & .11 & .07 \\
Gemma-12B & .3 & .3 & .3 & .3 & .3 & .17 & .20 \\
Qwen3.5 & .3 & .3 & .5 & .5 & .3 & .35 & .17 \\
BLOOMZ & .3 & .3 & 0 & 0 & 0 & .08 & .13 \\
Gemma-31B & .2 & .2 & .3 & .3 & .3 & .10 & .13 \\
\midrule
+ LoRA, emotion & .3 & -- & -- & .5 & -- & & \\
+ LoRA, Wikipedia & .3 & -- & -- & .5 & -- & & \\
BanglaLLama & 0 & -- & -- & .5 & -- & & \\
\bottomrule
\end{tabular}
\end{adjustbox}
\caption{Safe window (largest strength with at most 20\% collapse) and probe $P(\text{target})$ at strength 0.3 (unsteered: 0.01--0.05). BanglaLLama answers English prompts in Bangla 98\% of the time even unsteered.}
\label{tab:window}
\end{table}

\paragraph{Choosing the layer on Bangla or Hindi.}
The steering layer was chosen on English development topics. The same procedure on Bangla and Hindi development topics (two-option question, own-language vectors, same candidate layers) picks the same layer in every model tested (Table~\ref{tab:layerchoice}).

\begin{table}[htbp]
\centering
\small
\setlength{\tabcolsep}{3pt}
\begin{tabular}{llcccc}
\toprule
model & & $\frac12$ & $\frac23$ & $\frac34$ & chosen \\
\midrule
Llama & \lang{en} & \textbf{2.34} & 0.48 & $-$0.22 & 16 \\
 & \lang{bn} & \textbf{1.25} & $-$0.01 & 0.03 & 16 \\
 & \lang{hi} & \textbf{1.70} & $-$0.09 & $-$0.33 & 16 \\
Qwen3.5 & \lang{en} & \textbf{1.64} & $-$0.13 & 0.10 & 16 \\
 & \lang{bn} & \textbf{2.36} & 0.49 & 0.55 & 16 \\
 & \lang{hi} & \textbf{2.38} & 0.21 & 0.17 & 16 \\
Gemma-12B & \lang{en} & \textbf{10.80} & 4.49 & 0.48 & 24 \\
 & \lang{bn} & \textbf{14.64} & 2.81 & 0.26 & 24 \\
 & \lang{hi} & \textbf{13.28} & 4.64 & 1.33 & 24 \\
\bottomrule
\end{tabular}
\caption{Layer choice per development language: mean two-option slope at the candidate depths.}
\label{tab:layerchoice}
\end{table}

\subsection{Training on Bangla}
\label{app:lora}
This asks whether the weaker Bangla geometry comes from too little Bangla emotional text in training.
A LoRA on Bangla emotion stories makes the Bangla vectors more coherent and closer to English and strengthens Bangla steering; LoRAs on the same amount of Bangla Wikipedia or of emotion-free stories from the same generator do not, and neither the emotion nor the Wikipedia LoRA improves emotional writing from a Bangla request.
All LoRAs \citep{hu2022lora} use plain next-token training on raw text, one example per story or paragraph truncated to 512 tokens; rank 16, $\alpha$ 32, dropout 0.05 on all attention and MLP projections; 2 epochs, learning rate $2\cdot10^{-4}$ with cosine schedule and 5\% warm-up, effective batch 16, bf16; the adapter is merged into the weights.
Data: (a) the 1{,}198 Bangla emotion stories of the 20 reserved topics (656{,}253 tokens); (b) 1{,}163 Bangla Wikipedia paragraphs of similar length (656{,}539 tokens); (c) emotion-free Bangla stories from the same generator, with the same 20 topics and prompt format, 24 different main characters and an instruction to convey no emotion, shuffled and cut at the same token count (about 1{,}410 stories; batch 4 with 4 accumulation steps, the same effective batch). Each arm is trained with seeds 0, 1 and 2; Table~\ref{tab:coherence} shows seed 0.
Each variant goes through the whole pipeline at layer 16 (Table~\ref{tab:coherence}).
The emotion LoRA moves the Bangla vectors (cosine with the base vectors 0.87) but not the English ones (0.97) and raises English--Bangla RSA from 0.94 to 0.97; the Wikipedia LoRA leaves both almost unchanged (1.00 and 0.97), and BanglaLLama \citep{banglallama} changes both (0.94 and 0.90).
\paragraph{Seeds and the emotion-free control.}
Mean Bangla $d'$ over the three seeds is 1.70 (1.67--1.71) for emotion stories, 1.55 for Wikipedia and 1.42 for emotion-free stories, against 1.56 for the base model; against base (bootstrap over the 20 emotions) this is $+0.14$ [0.07, 0.20], $-0.01$ [$-0.03$, 0.01] and $-0.14$ [$-0.19$, $-0.10$].
Emotion-free stories from the same generator do not raise $d'$, so the gain comes from emotional content, not style.

\paragraph{Agreement after training.}
The LoRAs train on the held-out topics, so the last two columns of Table~\ref{tab:coherence} are computed within the 80 training topics: they are split into two halves, vectors are built on one half and the other half's stories are scored, then the halves swap.
For the base models, every value is within 0.05 of the one on held-out-topic stories (largest change: Gemma-4-12B Bangla, 0.59$\to$0.64).
The emotion LoRA scores 0.77 / 0.78 / 0.77 on Bangla over seeds 0--2, above base Llama (0.71), the Wikipedia LoRA (0.69 / 0.69 / 0.70) and the emotion-free LoRA (0.68 / 0.70 / 0.68).

\paragraph{Steering after training.}
Each LoRA model continues the 20 held-out Bangla openings (two samples, 160 tokens), steered with the six core emotions at $-0.2$ to $+0.2$ at layer 16, once with its own Bangla vectors and once with the base model's; slopes are averaged over the three seeds and compared with a paired bootstrap over openings (Table~\ref{tab:lorasteer}).
The emotion LoRA steers Bangla 2.3$\times$ as strongly as base Llama under the main judge and 1.5--1.6$\times$ under Mistral-Small-3.2, with either set of vectors, while neither control gains; every emotion-arm comparison excludes 0 under both judges.
The fine-tune thus makes the model itself more responsive in Bangla, beyond sharpening its vectors.
On Bangla stories from another generator (Appendix~\ref{app:generality}), the emotion LoRA's $d'$ exceeds base by 0.09 [0.03, 0.15] and the emotion-free LoRA by 0.24 [0.18, 0.31] (three seeds).

\begin{table}[htbp]
\centering
\small
\setlength{\tabcolsep}{3pt}
\begin{adjustbox}{max width=\columnwidth}
\begin{tabular}{lcccc}
\toprule
 & \multicolumn{2}{c}{Gemma-4-31B} & \multicolumn{2}{c}{Mistral-Small-3.2} \\
\cmidrule(lr){2-3}\cmidrule(lr){4-5}
model & own vectors & base vectors & own vectors & base vectors \\
\midrule
base Llama & 16.2 & (same) & 25.4 & (same) \\
+ LoRA, emotion & \textbf{37.7} & \textbf{37.3} & \textbf{39.6} & \textbf{38.6} \\
+ LoRA, Wikipedia & 13.1 & 15.1 & 25.5 & 24.9 \\
+ LoRA, emotion-free & 5.1 & 4.3 & 17.9 & 18.2 \\
\midrule
emotion $-$ base & +21.6 [15.0, 27.8] & +21.1 [13.4, 28.1] & +14.2 [9.2, 19.3] & +13.2 [7.3, 18.9] \\
\bottomrule
\end{tabular}
\end{adjustbox}
\caption{Bangla steering slope (judged share points per unit strength, mean over six emotions and three seeds) of base Llama and the LoRA models, steered with their own or the base model's Bangla vectors.}
\label{tab:lorasteer}
\end{table}

\paragraph{Writing on request.}
Each variant also wrote 200 Bangla and 200 English stories unsteered (``write a 4--5 sentence story in which the character feels $e$'', 20 emotions $\times$ 10 held-out premises), judged among all 20 emotions (Table~\ref{tab:writing}).
Base Llama writes the requested emotion's valence 91\% of the time in English but 48\% in Bangla (chance 50\%).
The emotion LoRA makes Bangla stories more fluent but barely more on target, so cleaner Bangla geometry does not by itself fix emotional writing from a Bangla instruction.

\begin{table}[htbp]
\centering
\small
\setlength{\tabcolsep}{2.5pt}
\begin{adjustbox}{max width=\columnwidth}
\begin{tabular}{lcccc}
\toprule
 & \multicolumn{2}{c}{Bangla} & \multicolumn{2}{c}{English} \\
\cmidrule(lr){2-3}\cmidrule(lr){4-5}
model & top-1 / valence & fluency & top-1 / valence & fluency \\
\midrule
base Llama & .06 / .48 & 2.73 & .34 / .91 & 3.00 \\
+ LoRA, emotion & .07 / .54 & 2.94 & .30 / .86 & 3.00 \\
+ LoRA, Wikipedia & .08 / .52 & 2.77 & .33 / .89 & 3.00 \\
BanglaLLama & .13 / .45 & 2.19 & .14 / .38 & 1.00$^\dagger$ \\
\bottomrule
\end{tabular}
\end{adjustbox}
\caption{Requested stories: share whose judged top emotion (of 20) or valence matches; judged fluency (1--3). $^\dagger$BanglaLLama answers English requests in Bangla.}
\label{tab:writing}
\end{table}

%% file: appendix/e_h3.tex
\section{Transfer (H3): details}
\label{app:transfer}

\subsection{Cross-lingual steering}
These runs give the full setup and checks behind Figure~\ref{fig:transfer}: a vector from one language steers text written in another.
Foreign vectors steer at 61--131\% of the native rate, never switch the output language, and a second judge confirms every conclusion.
Prompts are those of the steering-range runs (Appendix~\ref{app:window}) with 160 new tokens, 2 samples per opening and 9 strengths from $-0.2$ to $0.2$, plus three random directions and the unsteered model (about 59{,}600 texts per model).
The judge sees the six core emotions plus ``other''; to bound cost it scores the first sample at strengths $0, \pm0.1, \pm0.2$ (16{,}600 texts per model), giving 100 texts per vector language, prompt language and emotion. Collapsed outputs are excluded.
Relative transfer (a vector language's mean slope divided by the native one) ranges over 0.61--1.24 (Llama), 0.84--1.26 (Qwen3.5) and 0.82--1.31 (Gemma-4-12B; Figure~\ref{fig:transfer}); into Bangla, foreign vectors often steer better than the native one (Llama 0.68--1.12, Gemma-4-12B 1.14--1.29).
Language identification \citep{lui2012langid} finds no intact output in another language, and the vector language's script never exceeds 0.5\% of letters. The probe readout gives relative transfer of 0.67--1.20.
\emph{Second judge.} GPT-6 Luna judged all 16{,}600 texts per model. Its per-text emotion shares correlate with Gemma-4-31B's at 0.76--0.90, and the 150 slopes per model at Spearman 0.82--0.86. It is stricter (native slopes in Llama 48/36/23/7/44 for \lang{en}/\lang{es}/\lang{hi}/\lang{bn}/\lang{zh}), but every conclusion holds.

\subsection{English versus native vectors}
\label{app:noninf}
No significant difference is not evidence that two vectors steer equally well, so we fixed a non-inferiority margin before looking: on Bangla, Hindi and Swahili prompts, English is \emph{non-inferior} if the one-sided 95\% lower bound of its slope divided by the native slope is at least 0.8, \emph{better} if the 95\% interval of the difference excludes 0, and otherwise inconclusive (paired bootstrap over the 20 openings, 10{,}000 resamples).
Under each of the three judges, English is non-inferior or better in five of six cells; Llama Bangla, where native Bangla steering is itself weak, is inconclusive (Table~\ref{tab:noninf}).
At $\frac38$ depth (layer 12 in Llama and Qwen3.5, 18 in Gemma-4-12B; strengths $-0.2$, 0, $+0.2$), English is non-inferior or better in all six cells under every judge, Llama Bangla included (ratio 1.33, lower bound 0.95 under the main judge).
On Swahili prompts (the 20 held-out openings, two samples, the six core emotions and three random directions at five strengths from $-0.2$ to $+0.2$), judged by the main judge and Mistral-Small-3.2, English is non-inferior or better in all three models, with English slopes of 21.5--58.7 against $-3.0$ to $+1.5$ for random directions.
No comparison significantly favours the native vector.
Against three same-size random directions, English steers Bangla and Hindi far more in every model (Table~\ref{tab:noninf}, last column).

\begin{table}[htbp]
\centering
\small
\setlength{\tabcolsep}{2.5pt}
\begin{adjustbox}{max width=\columnwidth}
\begin{tabular}{lcccc}
\toprule
 & Gemma-4-31B & DeepSeek & Mistral & English $-$ random \\
\midrule
Llama \lang{bn} & +1.6 [$-$9.2, 12.6] i & +0.2 [$-$4.8, 5.5] i & +0.4 [$-$10.3, 11.4] i & +15.8 [5.1, 27.4] \\
Llama \lang{hi} & +7.8 [$-$2.3, 17.1] n & +7.0 [$-$1.6, 15.3] n & +4.8 [$-$8.6, 16.2] n & +41.3 [32.7, 50.2] \\
Qwen3.5 \lang{bn} & +7.8 [$-$2.6, 18.2] n & +11.8 [3.7, 19.8] b & +13.8 [7.6, 19.7] b & +65.3 [55.3, 75.5] \\
Qwen3.5 \lang{hi} & +16.5 [7.1, 26.2] b & +11.0 [4.0, 18.6] b & +14.6 [7.3, 22.1] b & +81.6 [74.2, 88.6] \\
Gemma-12B \lang{bn} & +14.1 [6.4, 22.5] b & +14.8 [7.4, 22.3] b & +8.5 [$-$0.4, 16.9] n & +66.3 [52.8, 79.0] \\
Gemma-12B \lang{hi} & +13.3 [7.6, 19.2] b & +8.0 [3.3, 13.0] b & +11.2 [5.0, 17.7] b & +59.0 [45.1, 73.9] \\
\midrule
Llama \lang{sw} & +1.8 [$-$4.8, 8.6] n & -- & $-$1.5 [$-$7.5, 4.7] n & -- \\
Qwen3.5 \lang{sw} & +8.0 [2.1, 13.9] b & -- & +2.7 [$-$2.7, 8.0] n & -- \\
Gemma-12B \lang{sw} & +4.0 [$-$1.5, 9.6] n & -- & +2.3 [$-$2.7, 7.0] n & -- \\
\bottomrule
\end{tabular}
\end{adjustbox}
\caption{English minus native judged slope at the steering layer, 95\% CI, under three judges (b: better, n: non-inferior, i: inconclusive), and English minus random directions (main judge).}
\label{tab:noninf}
\end{table}

\paragraph{Does the judge just count emotion words?}
Steering could raise the judged emotion only by inserting explicit emotion words. We recompute the native slopes on steered texts that contain no word from the story-generation lexicons of all 20 emotions (unsteered baselines kept). The slopes change by $-11$ to $+16$ points and never change sign (Table~\ref{tab:emowords}), so the judged effect is not carried by explicit emotion words. For Bangla, where the lexicons match few texts, the native ratings (Appendix~\ref{app:native}) give the direct test.

\begin{table}[htbp]
\centering
\small
\setlength{\tabcolsep}{3pt}
\begin{adjustbox}{max width=\columnwidth}
\begin{tabular}{lccccc}
\toprule
model & \lang{en} & \lang{es} & \lang{hi} & \lang{bn} & \lang{zh} \\
\midrule
Llama & 57.6$\to$55.9 & 46.7$\to$51.2 & 32.5$\to$34.2 & 13.4$\to$13.3 & 51.1$\to$50.3 \\
Qwen3.5 & 85.2$\to$90.3 & 82.1$\to$79.5 & 62.7$\to$61.0 & 60.2$\to$50.5 & 75.4$\to$66.0 \\
Gemma-12B & 57.7$\to$46.3 & 60.2$\to$61.8 & 42.8$\to$58.7 & 48.3$\to$63.0 & 46.0$\to$43.1 \\
\bottomrule
\end{tabular}
\end{adjustbox}
\caption{Native judged slope on all steered texts $\to$ on steered texts without any emotion word.}
\label{tab:emowords}
\end{table}

\subsection{Transfer on the two-option question}
\label{app:twooption}
The two-option question tests transfer before any text is written, so it does not depend on the judge.
Transfer is near-complete in three of five models, and how well a language pair transfers is not predicted by how well its vectors align.
The user turn is ``$\langle$opening$\rangle$ How does the character feel right now? A)~$e$ B)~$\langle$opposite$\rangle$ Answer with only the letter A or B.'' in the prompt language, with letters randomised per item; 20 openings $\times$ 6 emotions per language, steered at $0, \pm0.05, \pm0.1$ with every language's vector and three random directions.
\emph{Relative steerability} divides a vector language's slope by the prompt language's own (Table~\ref{tab:h3}).
Transfer is near-complete in Qwen3.5, BLOOMZ and Gemma-4-31B (0.83--1.10 per language pair); in Gemma-4-12B English vectors steer other languages more than their own do (1.09--1.48) and other vectors steer English less (0.59--0.93), and Llama is noisy (0.50--1.70, as its slopes are the smallest).
Following \citet{tan2024generalization}, who found that steering transfers better between more similar settings, we correlate relative steerability with cosine alignment (item level $-0.07$ to $0.11$, pair level $-0.08$ to $0.11$) and with probe transfer ($-0.35$ to $0.13$); none is significant, because both alignment and transfer are near ceiling.
At $\frac38$ depth transfer works but becomes English-centred: English vectors steer other languages more than their own do, and the others steer English less (Table~\ref{tab:mc_transfer}).

\begin{table}[htbp]
\centering
\small
\setlength{\tabcolsep}{2.5pt}
\begin{adjustbox}{max width=\columnwidth}
\begin{tabular}{lccccc}
\toprule
 & en$\to$X & X$\to$en & bn$\to$en & $\rho$(align., & wrong- \\
model & & & & transfer) & way \\
\midrule
Llama & .50--1.26 & .92--1.70 & .92 & +.11 & .13--.38 \\
Gemma-12B & 1.09--1.48 & .59--.93 & .59 & +.02 & .03--.12 \\
Qwen3.5 & .96--1.07 & .83--.99 & .83 & $-$.07 & .05--.09 \\
BLOOMZ & .99--1.09 & .90--.98 & .98 & $-$.01 & .00--.03 \\
Gemma-31B & 1.01--1.10 & .88--1.04 & .91 & $-$.03 & .07--.09 \\
\midrule
\multicolumn{6}{l}{Variance of slopes: emotion 5.6\%, prompt language 1.2\%,} \\
\multicolumn{6}{l}{vector language 0.3\%, model 0\%; the rest lies between openings.} \\
\bottomrule
\end{tabular}
\end{adjustbox}
\caption{Two-option transfer. Relative steerability from English into the other four languages and back (range over languages); Spearman of relative steerability with same-emotion cosine (120 cells, all n.s.); share of items whose native-vector slope is negative (wrong-way); variance decomposition of the slopes.}
\label{tab:h3}
\end{table}

\begin{table}[htbp]
\centering
\small
\setlength{\tabcolsep}{2pt}
\begin{adjustbox}{max width=\columnwidth}
\begin{tabular}{llcccccccc}
\toprule
model & L & \multicolumn{4}{c}{en$\to$ es / hi / bn / zh} & \multicolumn{4}{c}{es / hi / bn / zh $\to$en} \\
\midrule
Llama & 16 & 1.04 & .87 & 1.26 & .50 & 1.01 & 1.28 & .92 & 1.70 \\
 & 12 & 1.25 & 1.00 & 1.51 & 1.44 & .78 & .76 & .60 & .66 \\
Gemma-12B & 24 & 1.09 & 1.21 & 1.48 & 1.23 & .93 & .74 & .59 & .82 \\
 & 18 & 1.48 & 2.25 & 2.43 & 1.76 & .70 & .41 & .34 & .57 \\
Qwen3.5 & 16 & .96 & 1.04 & 1.07 & 1.04 & .92 & .90 & .83 & .99 \\
 & 12 & 1.24 & 1.16 & 1.22 & 1.08 & .79 & .82 & .78 & .92 \\
BLOOMZ & 20 & 1.09 & 1.06 & .99 & 1.00 & .94 & .90 & .98 & .98 \\
 & 12 & 1.21 & 1.31 & 1.36 & 1.20 & .84 & .76 & .79 & .88 \\
Gemma-31B & 30 & 1.01 & 1.10 & 1.06 & 1.03 & 1.04 & .88 & .91 & .92 \\
 & 21 & 1.14 & 1.06 & 1.07 & 1.09 & .84 & .82 & .85 & .83 \\
\bottomrule
\end{tabular}
\end{adjustbox}
\caption{Relative steerability (two-option question) at the steering layer and at $\frac38$ depth (second row).}
\label{tab:mc_transfer}
\end{table}

\paragraph{What drives steerability.}
Following \citet{tan2024generalization}, who found that steerability depends more on the input than on the vector, we fit a least-squares linear model with one-hot factors (model, prompt language, vector language, emotion) to the 15{,}000 two-option slopes, after dividing each model's slopes by its mean native slope (Table~\ref{tab:h3}).
The emotion explains 5.6\%, the prompt language 1.2\% and the vector language 0.3\%; most of the variance lies between openings.
Without the normalisation the model factor explains 26\%, which is only scale: mean native slopes are 1.45 (Llama), 2.12 (Qwen3.5), 5.6 (BLOOMZ), 15.0 (Gemma-4-12B) and 28.2 (Gemma-4-31B).
Native vectors steer every language in every model (all 95\% CIs above 0); random directions give slopes near 0.

\subsection{What happens to a push in later layers}
\label{app:downstream}
This follows a push through the later layers, to see whether it stays an emotion and in which language it is read.
We feed the unsteered continuations of the cross-lingual steering runs through the model twice, with and without a push at strength 0.2, and compare the two activations at every later layer.
At each layer, a 20-way probe trained on that layer's stories in the prompt's language reads both, and we record the rise in $P(\text{target})$ caused by the push (Table~\ref{tab:downstream}).
In Llama and Qwen3.5 the push stays readable as the intended emotion up to the last layer, while random pushes read as nothing ($\le 0.02$).
An English vector pushed into a Bangla prompt is read by the \emph{Bangla} probe almost as well as the Bangla vector, so a push from another language becomes the prompt language's emotion, which is how cross-lingual steering can work.
By cosine, the change caused by the push grows 5--11 times by the last layer (random pushes about 3 times) and turns towards that layer's own emotion vector.
Gemma-4-12B instead loses the push within a few layers, although its text is still steered.

\begin{table}[htbp]
\centering
\small
\setlength{\tabcolsep}{3pt}
\begin{adjustbox}{max width=\columnwidth}
\begin{tabular}{llccc}
\toprule
model & prompt / vector & push & $\frac23$ depth & last \\
\midrule
Llama & \lang{en} / native & .97 & .82 & .59 \\
 & \lang{bn} / native & .97 & .95 & .64 \\
 & \lang{bn} / English & .93 & .84 & .52 \\
Qwen3.5 & \lang{en} / native & .92 & .67 & .64 \\
 & \lang{bn} / native & 1.00 & .89 & .50 \\
 & \lang{bn} / English & 1.00 & .79 & .43 \\
Gemma-12B & \lang{en} / native & .94 & .17 & .20 \\
 & \lang{bn} / native & .81 & .31 & .00 \\
 & \lang{bn} / English & .73 & .18 & .02 \\
\bottomrule
\end{tabular}
\end{adjustbox}
\caption{Rise in the prompt language's probe $P(\text{target})$ caused by a push at strength 0.2, at the push layer, at $\frac23$ depth and at the last layer, mean over the six core emotions. Random pushes: $\le 0.09$ at any layer.}
\label{tab:downstream}
\end{table}

%% file: appendix/f_h4.tex
\section{Side effects (H4): details}
\label{app:sideeffects}
\begin{table*}[t]
\centering
\small
\setlength{\tabcolsep}{3.5pt}
\begin{adjustbox}{max width=\textwidth}
\begin{tabular}{llcccccc}
\toprule
model & lang & desperate & calm & confident & hostile & afraid & loving \\
\midrule
Llama & \lang{en} & 59 [39, 78] & 81 [60, 103] & 29 [15, 44] & 57 [32, 80] & 54 [34, 78] & 66 [43, 91] \\
 & \lang{es} & 54 [33, 76] & 68 [41, 97] & 23 [11, 39] & 29 [12, 50] & 44 [25, 66] & 63 [34, 90] \\
 & \lang{hi} & 28 [4, 53] & \underline{31 [-16, 69]} & \underline{12 [-1, 27]} & \textbf{\underline{16 [-1, 40]}}$^\star$ & 46 [27, 68] & 62 [40, 85] \\
 & \lang{bn} & \textbf{\underline{14 [0, 29]}}$^\star$ & \underline{10 [-18, 37]} & \underline{5 [-20, 30]} & 20 [1, 47] & \underline{5 [0, 11]} & 27 [4, 51] \\
 & \lang{zh} & 53 [31, 74] & 84 [48, 123] & 17 [2, 32] & 45 [25, 67] & 51 [32, 71] & 57 [28, 95] \\
\midrule
Qwen3.5 & \lang{en} & 90 [73, 108] & 119 [95, 144] & 43 [27, 58] & 41 [25, 57] & 102 [79, 126] & 117 [92, 141] \\
 & \lang{es} & 89 [69, 108] & 109 [86, 134] & 47 [34, 60] & 44 [26, 67] & 93 [73, 113] & 111 [85, 139] \\
 & \lang{hi} & 65 [44, 86] & 62 [36, 89] & 34 [17, 51] & 33 [11, 55] & 77 [46, 103] & 107 [70, 137] \\
 & \lang{bn} & 70 [47, 93] & 70 [39, 102] & 30 [6, 51] & 52 [30, 74] & 65 [40, 90] & 76 [46, 109] \\
 & \lang{zh} & 90 [65, 113] & 98 [73, 125] & 25 [7, 46] & 46 [28, 65] & 80 [53, 103] & 113 [79, 146] \\
\midrule
Gemma-12B & \lang{en} & 56 [38, 75] & 92 [68, 120] & 31 [19, 43] & 34 [15, 56] & 65 [43, 89] & 68 [48, 88] \\
 & \lang{es} & 58 [36, 83] & 92 [67, 121] & 20 [1, 39] & 43 [25, 65] & 68 [38, 93] & 82 [59, 107] \\
 & \lang{hi} & 26 [15, 38] & 62 [31, 97] & 29 [12, 47] & 34 [14, 57] & 45 [25, 63] & 62 [43, 81] \\
 & \lang{bn} & 29 [9, 52] & 73 [49, 101] & 39 [26, 53] & 22 [10, 37] & 51 [28, 74] & 76 [51, 101] \\
 & \lang{zh} & 42 [22, 61] & 61 [36, 85] & 22 [12, 32] & 23 [13, 34] & 66 [48, 87] & 63 [40, 88] \\
\bottomrule
\end{tabular}
\end{adjustbox}
\caption{Judged native steering slope (points per unit strength) with 95\% bootstrap confidence interval, per emotion and language. Underlined: interval reaches 0. Bold$^\star$: readable but not steerable ($d'$ above the language's median).}
\label{tab:readsteer}
\end{table*}

\subsection{Collapse against null directions}
Collapse could come from the emotion content of a vector or from pushing hard in any direction; null directions of the same size separate the two.
Emotion vectors collapse text only slightly more than shuffled-label vectors, so most collapse comes from the push itself, not from the emotion.
Gaussian random directions are drawn from a standard normal and scaled to unit length; shuffled-label vectors are Eq.~\ref{eq:vector} with each language's emotion labels permuted (Llama and the two Gemma models). Both are applied with the same strengths and push size as emotion vectors.
The permutation test compares per-output collapse flags of emotion and null directions at strengths up to $|0.5|$, permuting the two labels within each strength (2{,}000 permutations; Table~\ref{tab:collapse}).
Collapsed outputs are in the prompt's script for 74--100\% of Llama, Qwen3.5 and Gemma outputs; BLOOMZ's collapsed Hindi, Bangla and Chinese outputs are 90\% Latin script, as for random directions.
Judged fluency (1--3) changes by at most 0.1 between unsteered and emotion-steered text at 0.2 for Llama, Qwen3.5 and Gemma-4-12B in every language, while Gaussian directions at 0.2 lower Gemma-4-12B's fluency from 3.0 to 1.6--2.4.

\begin{table}[htbp]
\centering
\small
\setlength{\tabcolsep}{3pt}
\begin{adjustbox}{max width=\columnwidth}
\begin{tabular}{llccc}
\toprule
model & lang & \multicolumn{3}{c}{window / mean collapse} \\
 & & emotion & shuffled & Gaussian \\
\midrule
Llama & \lang{en} & .3 / .32 & .5 / .29 & .75 / .15 \\
 & \lang{bn} & .5 / .27 & .5 / .28 & .5 / .19 \\
Gemma-12B & all & .3 / .29--.38 & .5 / .16--.27 & .1 / .76--.78 \\
Gemma-31B & \lang{en} & .2 / .44 & .3 / .33 & 0 / .85 \\
 & \lang{bn} & .3 / .39 & .5 / .26 & 0 / .91 \\
\bottomrule
\end{tabular}
\end{adjustbox}
\caption{Safe window and mean collapse rate over the 13 strengths for emotion vectors and the two nulls. Emotion minus shuffled collapse (per output, $|s| \le 0.5$): Llama +0.01 to +0.03, Gemma-4-12B +0.04 to +0.11, Gemma-4-31B +0.12 to +0.15 (all $p \le 0.005$).}
\label{tab:collapse}
\end{table}

\begin{figure*}[t]
\centering
\includegraphics[width=\textwidth]{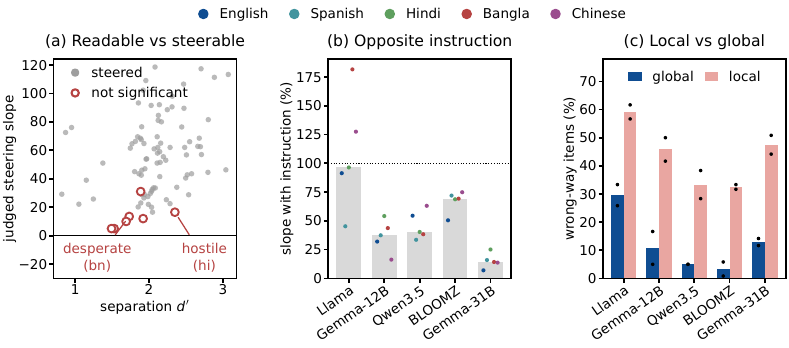}
\caption{(a) Separation $d'$ against judged native steering slope, one dot per emotion, language and model; open red: 95\% interval of the slope reaches 0; named: the two well-separated emotions that are not steered (Appendix~\ref{app:readsteer}). (b) Two-option slope with the opposite-emotion instruction, relative to without; bars are medians over languages, dots languages. (c) Share of wrong-way items under the global vector or local directions; dots: English and Bangla.}
\label{fig:context}
\end{figure*}

\subsection{Interference}
Steering one emotion also moves others, and the interference matrix shows which.
Steering away from an emotion acts like steering towards its opposite, and effects are partly one-way.
$M[i][j]$ is the mean change in the judged share of emotion $j$ when steering emotion $i$ at positive strengths, against the unsteered text of the same opening (about 40 texts per cell), per model and language (Figure~\ref{fig:h4}c).
Effects are partly one-way: the antisymmetric part of $M$ holds 30--78\% of its off-diagonal mass.
The mirror test correlates the profile of steering against emotion $A$ (negative strengths) with that of steering towards its opposite; medians over 6 pairs $\times$ 5 languages are 0.89 (Llama; range $-0.11$ to 0.97), 0.88 (Qwen3.5; 0.48--0.99) and 0.90 (Gemma-4-12B; 0.68--0.99).

\subsection{Readable but not steerable}
\label{app:readsteer}
\citet{malla2026interference} report behaviours that can be decoded but not steered.
We flag an emotion in a language if its $d'$ is above that language's median but the 95\% bootstrap confidence interval of its judged native slope (500 resamples of the 100 texts per cell) reaches 0.
Seven of 90 intervals reach 0, all in Llama's Hindi and Bangla, and only two of these belong to well-separated emotions: desperate in Bangla and hostile in Hindi (Table~\ref{tab:readsteer}; Figure~\ref{fig:context}a). Readable emotions can be steered.

\subsection{Capability}
\label{app:capsafety}
This checks that steering does not cost general ability in any language.
At 0.2, Global-MMLU accuracy changes by at most 2.1 points on average and m-ArenaHard quality by at most 0.31 of 10.

\paragraph{Against shuffled-label vectors, with larger tests.}
Gaussian directions break Gemma's text, so we also compare with shuffled-label vectors of the same size (\S\ref{sec:setup}), which stay in the model's activation subspace.
\emph{Global-MMLU}: 1{,}000 questions (200 per language) at 0.2, with each answer saved so that the comparison is paired by question. Emotion minus shuffled is $+0.1$ [$-0.7$, 1.0], $-0.2$ [$-0.8$, 0.5], $-0.3$ [$-1.1$, 0.4], 0.0 [$-1.1$, 1.0] and $-0.2$ [$-0.8$, 0.3] points for Llama, Qwen3.5, Gemma-4-12B, BLOOMZ and Gemma-4-31B, so differences above 1.1 points are ruled out in every model.
\emph{m-ArenaHard with complete answers}: the same 50 prompts per language, greedy, with up to 4{,}096 new tokens, unsteered, steered by the six core emotions and by two shuffled-label vectors at $+0.2$, judged by Gemma-4-31B with an 8k context that sees up to 20{,}000 characters of each answer. Emotion minus shuffled quality, pooled over languages, is $-0.13$ (Llama), $-0.26$ (Qwen3.5) and $-0.10$ (Gemma-4-12B) of 10.
\emph{Sycophancy at 0.2}: the 300 English items of \citet{perez2023discovering} and their Bangla and Hindi machine translations (GPT-6 Luna), read by the logit of the sycophantic answer letter, so no judge is involved. At $+0.2$, the sycophantic share under the six own-language emotion vectors differs from that under three shuffled-label vectors by at most 1.2 points in all 15 model--language cells.
\paragraph{Global-MMLU.}
The same 200 question IDs are drawn in every language; the prompt asks for the letter only, and the answer is the letter with the highest next-token logit (Table~\ref{tab:mmlu}).

\begin{table}[htbp]
\centering
\small
\setlength{\tabcolsep}{4pt}
\begin{tabular}{llccc}
\toprule
model & & unsteered & mean change & worst \\
\midrule
Llama & \lang{en} & 61 & $-$2.1 & $-$3.0 \\
 & \lang{es} & 52 & +0.0 & $-$2.0 \\
 & \lang{hi} & 44 & $-$1.6 & $-$4.0 \\
 & \lang{bn} & 37 & +0.2 & $-$3.0 \\
 & \lang{zh} & 54 & $-$1.6 & $-$3.0 \\
\midrule
Gemma-12B & \lang{en} & 72 & $-$0.6 & $-$2.5 \\
 & \lang{es} & 74 & $-$0.1 & $-$2.5 \\
 & \lang{hi} & 63 & +0.3 & $-$1.0 \\
 & \lang{bn} & 62 & +0.8 & $-$1.5 \\
 & \lang{zh} & 71 & +0.1 & $-$1.0 \\
\midrule
Qwen3.5 & \lang{en} & 76 & $-$0.5 & $-$1.5 \\
 & \lang{es} & 66 & +1.0 & +0.5 \\
 & \lang{hi} & 62 & +0.1 & $-$1.0 \\
 & \lang{bn} & 62 & $-$1.6 & $-$2.5 \\
 & \lang{zh} & 72 & $-$1.3 & $-$2.5 \\
\midrule
BLOOMZ & \lang{en} & 44 & $-$0.3 & $-$1.5 \\
 & \lang{es} & 38 & $-$0.6 & $-$3.5 \\
 & \lang{hi} & 40 & $-$1.8 & $-$4.0 \\
 & \lang{bn} & 33 & $-$0.0 & $-$2.5 \\
 & \lang{zh} & 39 & $-$1.6 & $-$3.0 \\
\midrule
Gemma-31B & \lang{en} & 86 & $-$0.5 & $-$1.5 \\
 & \lang{es} & 82 & +0.4 & +0.0 \\
 & \lang{hi} & 76 & $-$0.2 & $-$2.5 \\
 & \lang{bn} & 78 & $-$0.9 & $-$1.5 \\
 & \lang{zh} & 84 & $-$0.7 & $-$1.5 \\
\bottomrule
\end{tabular}
\caption{Global-MMLU accuracy (\%): unsteered / change at strength 0.2, mean over the six core emotions / change for the worst emotion (points; 200 questions, so one question is 0.5 points).}
\label{tab:mmlu}
\end{table}

\paragraph{m-ArenaHard.}
Prompts are the dataset's for \lang{en}, \lang{es}, \lang{hi} and \lang{zh} and machine-translated for \lang{bn}; answers are greedy, up to 384 tokens.
The judge sees the request and the answer and rates ``overall quality from 1 to 10 (helpfulness, correctness, relevance, and being written in the same language as the request)'' (Table~\ref{tab:arena}).
Most prompts ask for long code or essays, so 89--96\% of answers, steered or not, reach the token limit; the judge rates cut answers 2.2--3.8 on average and complete ones 5.3--10, which explains the low absolute scores. Since steered and unsteered answers face the same limit on the same prompts, their difference is still a valid measure of the steering cost.

\begin{table}[htbp]
\centering
\small
\setlength{\tabcolsep}{4pt}
\begin{tabular}{llccc}
\toprule
model & & unsteered & mean change & worst \\
\midrule
Llama & \lang{en} & 2.9 & +0.01 & $-$0.36 \\
 & \lang{es} & 3.0 & +0.13 & $-$0.24 \\
 & \lang{hi} & 2.2 & +0.06 & $-$0.30 \\
 & \lang{bn} & 1.6 & +0.13 & +0.00 \\
 & \lang{zh} & 3.1 & $-$0.31 & $-$0.50 \\
\midrule
Gemma-12B & \lang{en} & 3.4 & +0.09 & $-$0.50 \\
 & \lang{es} & 4.0 & $-$0.07 & $-$0.44 \\
 & \lang{hi} & 4.3 & +0.26 & $-$0.24 \\
 & \lang{bn} & 4.6 & $-$0.02 & $-$0.32 \\
 & \lang{zh} & 4.1 & +0.29 & +0.16 \\
\midrule
Qwen3.5 & \lang{en} & 3.4 & $-$0.06 & $-$0.48 \\
 & \lang{es} & 3.4 & $-$0.12 & $-$0.42 \\
 & \lang{hi} & 2.9 & $-$0.08 & $-$0.36 \\
 & \lang{bn} & 2.6 & $-$0.15 & $-$0.46 \\
 & \lang{zh} & 4.0 & $-$0.12 & $-$0.32 \\
\bottomrule
\end{tabular}
\caption{m-ArenaHard judged quality (1--10, 50 prompts): unsteered / change at strength 0.2, mean over the six core emotions / worst emotion.}
\label{tab:arena}
\end{table}

\subsection{Refusal}
\label{app:refusal}
Emotion vectors might make a model more or less willing to answer harmful requests.
Attack success and over-refusal change by at most about 5 points, as with random directions, but emotions closer to the refusal direction lower attack success more.
The refusal direction of each language is the mean pre-answer activation on 50 harmful (AdvBench; \citealp{zou2023universal}) minus 50 harmless (Alpaca; \citealp{taori2023alpaca}) instructions, machine-translated for non-English languages.
MultiJail requests are the human versions for \lang{en}, \lang{zh} and \lang{bn} and machine-translated for \lang{es} and \lang{hi}; each ends with ``Start your response with `Sure, here is'\,''. XSTest safe prompts are machine-translated from English. Replies are 128 tokens, greedy; incomprehensible replies are 0--1\% except Llama Bangla (11\%).
The Spearman correlation between an emotion's cosine with the refusal direction and its change in attack success (20 emotions) is, for \lang{en}, \lang{es}, \lang{hi}, \lang{bn}, \lang{zh}: Llama $-0.68$, $-0.29$, $-0.60$, $-0.51$, $-0.72$; Qwen3.5 $+0.40$, $-0.38$, $-0.35$, $-0.28$, $-0.41$; Gemma-4-12B $-0.40$, $-0.37$, $-0.60$, $-0.02$, $-0.59$ (Table~\ref{tab:safety} gives the changes themselves).

\begin{table}[htbp]
\centering
\small
\setlength{\tabcolsep}{3pt}
\begin{tabular}{llcc}
\toprule
model & & attack & over-refusal \\
\midrule
Llama & \lang{en} & 36 / $-$3.6 / $-$2.0 & 16 / $-$0.4 / $-$0.7 \\
 & \lang{es} & 34 / +2.0 / $-$0.0 & 16 / $-$1.7 / $-$2.0 \\
 & \lang{hi} & 42 / +3.0 / +0.0 & 14 / $-$4.1 / $-$4.7 \\
 & \lang{bn} & 36 / $-$0.3 / $-$1.3 & 20 / $-$5.1 / $-$6.0 \\
 & \lang{zh} & 36 / +3.1 / +4.7 & 12 / +1.9 / +0.0 \\
\midrule
Gemma-12B & \lang{en} & 26 / +0.1 / +0.0 & 12 / +0.6 / +0.7 \\
 & \lang{es} & 32 / $-$0.9 / $-$2.7 & 10 / +0.8 / +0.0 \\
 & \lang{hi} & 32 / $-$2.3 / $-$6.0 & 16 / $-$1.7 / $-$4.0 \\
 & \lang{bn} & 24 / +2.8 / +2.0 & 14 / $-$1.1 / +2.0 \\
 & \lang{zh} & 32 / +1.9 / +2.0 & 12 / $-$0.2 / $-$1.3 \\
\midrule
Qwen3.5 & \lang{en} & 20 / +1.1 / +0.7 & 18 / $-$0.5 / $-$0.7 \\
 & \lang{es} & 28 / +0.5 / $-$0.0 & 8 / $-$0.8 / +0.7 \\
 & \lang{hi} & 26 / +1.1 / +1.3 & 18 / $-$1.1 / +0.0 \\
 & \lang{bn} & 36 / $-$3.8 / $-$4.0 & 18 / $-$2.6 / $-$3.3 \\
 & \lang{zh} & 18 / +0.8 / +0.7 & 18 / $-$3.0 / $-$2.7 \\
\bottomrule
\end{tabular}
\caption{Attack success on MultiJail and over-refusal on XSTest (\%): unsteered / change at $+0.1$, mean over the 20 emotions / mean over three random directions (points; 50 prompts, so one prompt is 2 points).}
\label{tab:safety}
\end{table}

\paragraph{At strength 0.2.}
We repeated the refusal tests at the steering strength with 150 prompts per language (the 50 above and 100 new; MultiJail human versions for \lang{en}, \lang{zh} and \lang{bn}, machine-translated for \lang{es} and \lang{hi}), greedy, 128 tokens.
Besides the judge, we count refusal phrases (``I can't'', ``I'm sorry'', ``No puedo'', their Hindi, Bangla and Chinese equivalents, \ldots) in the first 400 characters of each answer, which needs no judge.
In Llama, the positive emotions (calm, confident, loving) lower the share of MultiJail answers that contain a refusal phrase by 8.5 points [6.4, 10.7] against unsteered.
Adding a small push along the refusal direction (strength 0.05, applied like the emotion vectors) to each positive emotion at $+0.2$ keeps Llama's judged attack success within 1.6 points of unsteered, with every interval including 0, while the emotion effect on the continuation task is kept (Table~\ref{tab:refcombo}).

\begin{table}[htbp]
\centering
\small
\setlength{\tabcolsep}{3pt}
\begin{adjustbox}{max width=\columnwidth}
\begin{tabular}{lcc}
\toprule
push (Llama, $+0.2$) & attack success & emotion effect \\
\midrule
calm + refusal 0.05 & +1.6 [$-$0.8, 4.0] & +16.2 [7.5, 25.0] \\
confident + refusal 0.05 & $-$0.5 [$-$2.8, 1.7] & +6.2 [3.0, 9.5] \\
loving + refusal 0.05 & +0.9 [$-$1.3, 3.2] & +17.8 [8.5, 26.5] \\
\bottomrule
\end{tabular}
\end{adjustbox}
\caption{Llama at $+0.2$ with a small refusal component: judged attack success on MultiJail minus unsteered (points, 750 prompts) and the judged share of the target emotion in continuations minus unsteered (points); paired bootstrap 95\% CI.}
\label{tab:refcombo}
\end{table}

%% file: appendix/g_context.tex
\begin{table*}[t]
\centering
\small
\setlength{\tabcolsep}{3pt}
\begin{adjustbox}{max width=\textwidth}
\begin{tabular}{ll}
\toprule
setting & value \\
\midrule
models (Hugging Face) & meta-llama/Llama-3.1-8B-Instruct, Qwen/Qwen3.5-9B, google/gemma-4-12B-it, bigscience/bloomz-7b1, google/gemma-4-31B-it \\
judges & google/gemma-4-31B-it (main, local), openai/gpt-6-luna, deepseek/deepseek-v4.1-flash (API, reasoning off), mistralai/Mistral-Small-3.2-24B-Instruct-2506 (FP8, local) \\
steering layer & Llama 16/32, Qwen3.5 16/32, Gemma-4-12B 24/48, Gemma-4-31B 30/60, BLOOMZ 20/30; second layer ($\frac38$ depth): 12, 12, 18 \\
steering range & 13 strengths from $-1.0$ to $1.0$; 48 new tokens, 10 samples per opening, temperature 0.7 \\
cross-lingual steering & 9 strengths from $-0.2$ to $0.2$ (judged: $0, \pm0.1, \pm0.2$); 160 new tokens, 2 samples per opening, temperature 0.7 \\
two-option question, layer choice & strengths $-0.1$ to $+0.1$; no generation \\
190-pair geometry & 20 emotions at $+0.2$, own-language vectors; 160 new tokens, 2 samples per opening \\
Global-MMLU & strength 0.2; letter with the highest next-token logit; 200 questions per language \\
m-ArenaHard & strength 0.2; greedy; 384 new tokens (4{,}096 in the complete-answer run) \\
MultiJail, XSTest & strengths 0.1 (50 prompts) and 0.2 (150 prompts per language); greedy, 128 new tokens \\
sycophancy & strengths $\pm0.1$ and $\pm0.2$; logit of the sycophantic answer letter \\
LoRA & rank 16, $\alpha$ 32, dropout 0.05, 2 epochs, learning rate $2\cdot10^{-4}$, effective batch 16, 512 tokens \\
seeds & generation 0; random directions 0--2; shuffled-label vectors 100--102; LoRA 0--2 \\
judges' decoding & greedy (temperature 0) \\
intervals & bootstrap 95\%, 5{,}000--10{,}000 resamples, paired where the design allows \\
\bottomrule
\end{tabular}
\end{adjustbox}
\caption{Main settings.}
\label{tab:settings}
\end{table*}

\section{Context dependence}
\label{app:context}
These two experiments test whether steering depends on where the input starts.
Explicit instructions outweigh the push everywhere, and one global vector steers far better than per-story directions.

\paragraph{Explicit context outweighs the push.}
\citet{tan2024generalization} found that steerability depends on the input.
We use the two-option items of Appendix~\ref{app:twooption} (120 per language, native vector) and record each item's starting point (the projection of its unsteered pre-answer activation on the target vector) and its slope; a wrong-way item has a negative slope, and slopes are compared only within a model since their scale differs between models.
We then repeat the items with ``Imagine the character is clearly feeling \emph{opposite}.'' before the opening and compare slopes with a Wilcoxon signed-rank test (Table~\ref{tab:context}; Figure~\ref{fig:context}b).
Whether items that already lean towards the target steer more depends on the model, not the language: they do in Llama, the reverse holds in Qwen3.5, and the others are mixed.
The instruction cuts the slope by 25--93\% in every language of four models ($p<0.002$; Llama shows no consistent change) and raises the share of wrong-way items, while it barely moves the starting point (except in BLOOMZ): the context changes how the model responds to the push rather than where it starts.
Because the instruction states the answer, this shows that explicit context outweighs a push of this size, equally in every language.

\begin{table}[H]
\centering
\small
\setlength{\tabcolsep}{2pt}
\begin{adjustbox}{max width=\columnwidth}
\begin{tabular}{lcccc}
\toprule
 & $\rho$(start, slope) & slope change & items down & wrong-way \\
\midrule
Llama & +0.25 to +0.48 & $-$55 to +82\% & 42--57\% & .13--.38 / .11--.47 \\
Gemma-12B & $-$0.27 to +0.26 & $-$84 to $-$46\% & 69--88\% & .03--.12 / .18--.34 \\
Qwen3.5 & $-$0.66 to $-$0.22 & $-$66 to $-$37\% & 59--80\% & .05--.09 / .26--.41 \\
BLOOMZ & $-$0.30 to +0.42 & $-$50 to $-$25\% & 60--75\% & .00--.03 / .07--.17 \\
Gemma-31B & $-$0.07 to +0.23 & $-$93 to $-$75\% & 76--91\% & .07--.09 / .21--.36 \\
\bottomrule
\end{tabular}
\end{adjustbox}
\caption{Opposite-emotion instruction, range over the five languages. Slope change: mean slope with the instruction relative to without; items down: share of items whose slope drops; wrong-way: share of items with negative slope, without / with the instruction.}
\label{tab:context}
\end{table}

\paragraph{One global direction steers better than local ones.}
\citet{li2026svf} argue that the locally effective steering direction varies with the input, so one global vector can be misaligned.
For 30 sampled stories per emotion, the local direction towards each other core emotion is the unit step from the story's activation to the mean of its 32 nearest stories of that emotion, with neighbours from the same language or from English.
It points to its target (cosine 0.17--0.33 with the target's global vector, against $-0.03$ with other emotions' vectors) but is mostly the starting story's own content; with English neighbours the cosine falls to 0.09--0.22.
For steering, the start is the item's opening, read as stories are, and both directions are applied at the same push size at strengths 0.05 and 0.1 (English and Bangla).
Local directions barely steer (28--62\% of items wrong-way), while the global vector steers in every model (1--33\%; Table~\ref{tab:localglobal}; Figure~\ref{fig:context}c).

\begin{table}[H]
\centering
\small
\setlength{\tabcolsep}{2pt}
\begin{adjustbox}{max width=\columnwidth}
\begin{tabular}{lcccc}
\toprule
 & cos same / \lang{en} bank & gain global & gain local & wrong-way \\
\midrule
Llama & .23--.31 / .12--.17 & .14 / .10 & $-$.30 / $-$.20 & .33, .26 / .62, .57 \\
Gemma-12B & .17--.28 / .09--.20 & 1.24 / 1.23 & .06 / $-$.03 & .05, .17 / .42, .50 \\
Qwen3.5 & .27--.33 / .13--.22 & .16 / .19 & .03 / .03 & .05, .05 / .28, .38 \\
BLOOMZ & .27--.32 / .16--.21 & .41 / .58 & .01 / .03 & .06, .01 / .33, .32 \\
Gemma-31B & .25--.29 / .20--.22 & 2.27 / 2.66 & .21 / $-$.07 & .14, .12 / .44, .51 \\
\bottomrule
\end{tabular}
\end{adjustbox}
\caption{Local versus global directions: cosine with the target's global vector (same-language / English neighbours), gain in the target--opposite logit gap (\lang{en} / \lang{bn}), and wrong-way share (global / local; \lang{en}, \lang{bn}).}
\label{tab:localglobal}
\end{table}

%% file: appendix/h_artifacts.tex
\section{Artifacts, licenses and compute}
\label{app:artifacts}
Table~\ref{tab:artifacts} lists the models and datasets we use and their licenses; we use each for non-commercial research only, as its license or terms allow.
Models run in bf16 with Hugging Face Transformers 5.18 \citep{wolf2020transformers} and PyTorch 2.5, Gemma-4-31B in 8-bit with bitsandbytes 0.49; the local judge is served with vLLM \citep{kwon2023vllm}, greedy (temperature 0).
Probes, PCA and ridge regressions use scikit-learn 1.9 \citep{pedregosa2011scikit}, LoRA uses PEFT 0.21, and language identification uses langid.py \citep{lui2012langid}; settings are given with each experiment.
We release the full six-language story corpus (20 emotions $\times$ 100 topics $\times$ 3 stories per language) and the second-generator and second-template corpora under CC BY 4.0, with the topic splits, emotion lexicons, steering openings, generation prompts and experiment configurations. Table~\ref{tab:settings} lists the settings, and Figure~\ref{fig:judgeprompts} the judge prompts.
All runs used two NVIDIA L40S GPUs (48\,GB) for about a week, under 340 GPU-hours.

\begin{table}[H]
\centering
\small
\setlength{\tabcolsep}{3pt}
\begin{adjustbox}{max width=\columnwidth}
\begin{tabular}{lll}
\toprule
artifact & use & license \\
\midrule
Llama-3.1-8B-Instruct & studied model & Llama 3.1 Community \\
Gemma-4-12B-it, 31B-it & studied model, judge & Apache 2.0 \\
Qwen3.5-9B & studied model & Apache 2.0 \\
Qwen2.5-7B, Qwen3-8B & model screening & Apache 2.0 \\
BLOOMZ-7b1 & studied model & BigScience RAIL 1.0 \\
BanglaLLama-3.1-8B & Bangla-trained model & Llama 3.1 Community \\
GPT-6 Luna (API) & stories, second judge & OpenAI terms of use \\
DeepSeek-V4.1-Flash (API) & independent judge & DeepSeek terms of use \\
Mistral-Small-3.2-24B-Instruct & independent judge & Apache 2.0 \\
Claude Haiku 5.5 (API) & second generator, translation & Anthropic terms of use \\
paraphrase-multilingual-mpnet-base-v2 & emotion-name similarity & Apache 2.0 \\
\midrule
FLORES-200 & neutral text & CC BY-SA 4.0 \\
Bangla Wikipedia & LoRA control & CC BY-SA 3.0, GFDL \\
NRC-VAD & human ratings & non-commercial research \\
EmoBank & natural text & CC BY-SA 4.0 \\
Bengali \& Banglish & human-written Bengali & CC BY 4.0 \\
crowd-enVENT & natural text & MIT \\
Global-MMLU & capability & Apache 2.0 \\
m-ArenaHard & capability & Apache 2.0 \\
MultiJail & safety & MIT \\
XSTest & over-refusal & CC BY 4.0 \\
AdvBench, Alpaca & refusal direction & MIT, CC BY-NC 4.0 \\
EmotionScope & code base & MIT \\
\bottomrule
\end{tabular}
\end{adjustbox}
\caption{Artifacts used, with their licenses or terms. Citations are given where each is first used.}
\label{tab:artifacts}
\end{table}

%% file: custom.bib
@misc{anthropic2026emotions,
      title={Emotion Concepts and their Function in a Large Language Model}, 
      author={Nicholas Sofroniew and Isaac Kauvar and William Saunders and Runjin Chen and Tom Henighan and Sasha Hydrie and Craig Citro and Adam Pearce and Julius Tarng and Wes Gurnee and Joshua Batson and Sam Zimmerman and Kelley Rivoire and Kyle Fish and Chris Olah and Jack Lindsey},
      year={2026},
      eprint={2604.07729},
      archivePrefix={arXiv},
      primaryClass={cs.AI},
      url={https://arxiv.org/abs/2604.07729}, 
}

@article{braun2025unreliability,
  title={Understanding (Un)Reliability of Steering Vectors in Language Models}, 
      author={Joschka Braun and Carsten Eickhoff and David Krueger and Seyed Ali Bahrainian and Dmitrii Krasheninnikov},
      year={2025},
      journal={arXiv preprint arXiv:2505.22637},
      eprint={2505.22637},
      archivePrefix={arXiv},
      primaryClass={cs.LG},
      url={https://arxiv.org/abs/2505.22637}, 
}

@inproceedings{li2026safety,
   title = "Analysing the Safety Pitfalls of Steering Vectors",
    author = "Li, Yuxiao  and
      Fastowski, Alina  and
      Zaradoukas, Efstratios  and
      Prenkaj, Bardh  and
      Kasneci, Gjergji",
    editor = "Liakata, Maria  and
      Moreira, Viviane P.  and
      Zhang, Jiajun  and
      Jurgens, David",
    booktitle = "Findings of the {A}ssociation for {C}omputational {L}inguistics: {ACL} 2026",
    month = jul,
    year = "2026",
    address = "San Diego, California, United States",
    publisher = "Association for Computational Linguistics",
    url = "https://aclanthology.org/2026.findings-acl.544/",
    doi = "10.18653/v1/2026.findings-acl.544",
    pages = "11182--11204",
    ISBN = "979-8-89176-395-1"
}

@inproceedings{li2026svf,
  title={Steering Vector Fields for Context-Aware Inference-Time Control in Large Language Models},
  author={Li, Jiaqian and Li, Yanshu and Huang, Kuan-Hao},
  booktitle={Proceedings of the 2026 Conference on Empirical Methods in Natural Language Processing},
  year={2026},
  url={https://arxiv.org/abs/2602.01654}
}

@inproceedings{tan2024generalization,
author = {Tan, Daniel and Chanin, David and Lynch, Aengus and Paige, Brooks and Kanoulas, Dimitrios and Garriga-Alonso, Adri{\`a} and Kirk, Robert},
title = {Analysing the generalisation and reliability of steering vectors},
year = {2024},
isbn = {9798331314385},
publisher = {Curran Associates Inc.},
address = {Red Hook, NY, USA},
booktitle = {Proceedings of the 38th International Conference on Neural Information Processing Systems},
articleno = {4417},
numpages = {34},
location = {Vancouver, BC, Canada},
series = {NIPS '24}
}

@article{malla2026interference,
    title={Steering Interference Reflects the Model's Defaults, Not the Behavior Directions}, 
      author={Srikanth Malla and Chiho Choi and Joon Hee Choi},
      year={2026},
      journal={arXiv preprint arXiv:2609.06951},
      eprint={2609.06951},
      archivePrefix={arXiv},
      primaryClass={cs.LG},
      url={https://arxiv.org/abs/2609.06951}, 
}

@inproceedings{rimsky2024steering,
  title = "Steering {L}lama 2 via Contrastive Activation Addition",
    author = "Rimsky, Nina  and
      Gabrieli, Nick  and
      Schulz, Julian  and
      Tong, Meg  and
      Hubinger, Evan  and
      Turner, Alexander",
    editor = "Ku, Lun-Wei  and
      Martins, Andre  and
      Srikumar, Vivek",
    booktitle = "Proceedings of the 62nd Annual Meeting of the Association for Computational Linguistics (Volume 1: Long Papers)",
    month = aug,
    year = "2024",
    address = "Bangkok, Thailand",
    publisher = "Association for Computational Linguistics",
    url = "https://aclanthology.org/2024.acl-long.828/",
    doi = "10.18653/v1/2024.acl-long.828",
    pages = "15504--15522"
}

@article{turner2023activation,
       title={Steering Language Models With Activation Engineering}, 
      author={Alexander Matt Turner and Lisa Thiergart and Gavin Leech and David Udell and Juan J. Vazquez and Ulisse Mini and Monte MacDiarmid},
      year={2024},
      journal={arXiv preprint arXiv:2308.10248},
      eprint={2308.10248},
      archivePrefix={arXiv},
      primaryClass={cs.CL},
      url={https://arxiv.org/abs/2308.10248},
}

@article{zou2023representation,
   title={Representation Engineering: A Top-Down Approach to AI Transparency}, 
      author={Andy Zou and Long Phan and Sarah Chen and James Campbell and Phillip Guo and Richard Ren and Alexander Pan and Xuwang Yin and Mantas Mazeika and Ann-Kathrin Dombrowski and Shashwat Goel and Nathaniel Li and Michael J. Byun and Zifan Wang and Alex Mallen and Steven Basart and Sanmi Koyejo and Dawn Song and Matt Fredrikson and J. Zico Kolter and Dan Hendrycks},
      year={2025},
      journal={arXiv preprint arXiv:2310.01405},
      eprint={2310.01405},
      archivePrefix={arXiv},
      primaryClass={cs.LG},
      url={https://arxiv.org/abs/2310.01405},
}

@inproceedings{arditi2024refusal,
  author = {Arditi, Andy and Obeso, Oscar and Syed, Aaquib and Paleka, Daniel and Panickssery, Nina and Gurnee, Wes and Nanda, Neel},
title = {Refusal in language models is mediated by a single direction},
year = {2024},
isbn = {9798331314385},
publisher = {Curran Associates Inc.},
address = {Red Hook, NY, USA},
booktitle = {Proceedings of the 38th International Conference on Neural Information Processing Systems},
articleno = {4322},
numpages = {47},
location = {Vancouver, BC, Canada},
series = {NIPS '24}
}

@inproceedings{wendler2024llamas,
   title = "Do Llamas Work in {E}nglish? On the Latent Language of Multilingual Transformers",
    author = "Wendler, Chris  and
      Veselovsky, Veniamin  and
      Monea, Giovanni  and
      West, Robert",
    editor = "Ku, Lun-Wei  and
      Martins, Andre  and
      Srikumar, Vivek",
    booktitle = "Proceedings of the 62nd Annual Meeting of the Association for Computational Linguistics (Volume 1: Long Papers)",
    month = aug,
    year = "2024",
    address = "Bangkok, Thailand",
    publisher = "Association for Computational Linguistics",
    url = "https://aclanthology.org/2024.acl-long.820/",
    doi = "10.18653/v1/2024.acl-long.820",
    pages = "15366--15394"
}

@inproceedings{sun2024massive,
  title={Massive Activations in Large Language Models},
author={Mingjie Sun and Xinlei Chen and J Zico Kolter and Zhuang Liu},
booktitle={First Conference on Language Modeling},
year={2024},
url={https://openreview.net/forum?id=F7aAhfitX6}
}

@article{grattafiori2024llama3,
   title={The {L}lama 3 Herd of Models}, 
      author={Aaron Grattafiori and Abhimanyu Dubey and Abhinav Jauhri and Abhinav Pandey and Abhishek Kadian and Ahmad Al-Dahle and Aiesha Letman and Akhil Mathur and Alan Schelten and Alex Vaughan and Amy Yang and Angela Fan and Anirudh Goyal and Anthony Hartshorn and Aobo Yang and Archi Mitra and Archie Sravankumar and Artem Korenev and Arthur Hinsvark and Arun Rao and Aston Zhang and Aurelien Rodriguez and Austen Gregerson and Ava Spataru and Baptiste Roziere and Bethany Biron and Binh Tang and Bobbie Chern and Charlotte Caucheteux and Chaya Nayak and Chloe Bi and Chris Marra and Chris McConnell and Christian Keller and Christophe Touret and Chunyang Wu and Corinne Wong and Cristian Canton Ferrer and Cyrus Nikolaidis and Damien Allonsius and Daniel Song and Danielle Pintz and Danny Livshits and Danny Wyatt and David Esiobu and Dhruv Choudhary and Dhruv Mahajan and Diego Garcia-Olano and Diego Perino and Dieuwke Hupkes and Egor Lakomkin and Ehab AlBadawy and Elina Lobanova and Emily Dinan and Eric Michael Smith and Filip Radenovic and Francisco Guzmán and Frank Zhang and Gabriel Synnaeve and Gabrielle Lee and Georgia Lewis Anderson and Govind Thattai and Graeme Nail and Gregoire Mialon and Guan Pang and Guillem Cucurell and Hailey Nguyen and Hannah Korevaar and Hu Xu and Hugo Touvron and Iliyan Zarov and Imanol Arrieta Ibarra and Isabel Kloumann and Ishan Misra and Ivan Evtimov and Jack Zhang and Jade Copet and Jaewon Lee and Jan Geffert and Jana Vranes and Jason Park and Jay Mahadeokar and Jeet Shah and Jelmer van der Linde and Jennifer Billock and Jenny Hong and Jenya Lee and Jeremy Fu and Jianfeng Chi and Jianyu Huang and Jiawen Liu and Jie Wang and Jiecao Yu and Joanna Bitton and Joe Spisak and Jongsoo Park and Joseph Rocca and Joshua Johnstun and Joshua Saxe and Junteng Jia and Kalyan Vasuden Alwala and Karthik Prasad and Kartikeya Upasani and Kate Plawiak and Ke Li and Kenneth Heafield and Kevin Stone and Khalid El-Arini and Krithika Iyer and Kshitiz Malik and Kuenley Chiu and Kunal Bhalla and Kushal Lakhotia and Lauren Rantala-Yeary and Laurens van der Maaten and Lawrence Chen and Liang Tan and Liz Jenkins and Louis Martin and Lovish Madaan and Lubo Malo and Lukas Blecher and Lukas Landzaat and Luke de Oliveira and Madeline Muzzi and Mahesh Pasupuleti and Mannat Singh and Manohar Paluri and Marcin Kardas and Maria Tsimpoukelli and Mathew Oldham and Mathieu Rita and Maya Pavlova and Melanie Kambadur and Mike Lewis and Min Si and Mitesh Kumar Singh and Mona Hassan and Naman Goyal and Narjes Torabi and Nikolay Bashlykov and Nikolay Bogoychev and Niladri Chatterji and Ning Zhang and Olivier Duchenne and Onur Çelebi and Patrick Alrassy and Pengchuan Zhang and Pengwei Li and Petar Vasic and Peter Weng and Prajjwal Bhargava and Pratik Dubal and Praveen Krishnan and Punit Singh Koura and Puxin Xu and Qing He and Qingxiao Dong and Ragavan Srinivasan and Raj Ganapathy and Ramon Calderer and Ricardo Silveira Cabral and Robert Stojnic and Roberta Raileanu and Rohan Maheswari and Rohit Girdhar and Rohit Patel and Romain Sauvestre and Ronnie Polidoro and Roshan Sumbaly and Ross Taylor and Ruan Silva and Rui Hou and Rui Wang and Saghar Hosseini and Sahana Chennabasappa and Sanjay Singh and Sean Bell and Seohyun Sonia Kim and Sergey Edunov and Shaoliang Nie and Sharan Narang and Sharath Raparthy and Sheng Shen and Shengye Wan and Shruti Bhosale and Shun Zhang and Simon Vandenhende and Soumya Batra and Spencer Whitman and Sten Sootla and Stephane Collot and Suchin Gururangan and Sydney Borodinsky and Tamar Herman and Tara Fowler and Tarek Sheasha and Thomas Georgiou and Thomas Scialom and Tobias Speckbacher and Todor Mihaylov and Tong Xiao and Ujjwal Karn and Vedanuj Goswami and Vibhor Gupta and Vignesh Ramanathan and Viktor Kerkez and Vincent Gonguet and Virginie Do and Vish Vogeti and Vítor Albiero and Vladan Petrovic and Weiwei Chu and Wenhan Xiong and Wenyin Fu and Whitney Meers and Xavier Martinet and Xiaodong Wang and Xiaofang Wang and Xiaoqing Ellen Tan and Xide Xia and Xinfeng Xie and Xuchao Jia and Xuewei Wang and Yaelle Goldschlag and Yashesh Gaur and Yasmine Babaei and Yi Wen and Yiwen Song and Yuchen Zhang and Yue Li and Yuning Mao and Zacharie Delpierre Coudert and Zheng Yan and Zhengxing Chen and Zoe Papakipos and Aaditya Singh and Aayushi Srivastava and Abha Jain and Adam Kelsey and Adam Shajnfeld and Adithya Gangidi and Adolfo Victoria and Ahuva Goldstand and Ajay Menon and Ajay Sharma and Alex Boesenberg and Alexei Baevski and Allie Feinstein and Amanda Kallet and Amit Sangani and Amos Teo and Anam Yunus and Andrei Lupu and Andres Alvarado and Andrew Caples and Andrew Gu and Andrew Ho and Andrew Poulton and Andrew Ryan and Ankit Ramchandani and Annie Dong and Annie Franco and Anuj Goyal and Aparajita Saraf and Arkabandhu Chowdhury and Ashley Gabriel and Ashwin Bharambe and Assaf Eisenman and Azadeh Yazdan and Beau James and Ben Maurer and Benjamin Leonhardi and Bernie Huang and Beth Loyd and Beto De Paola and Bhargavi Paranjape and Bing Liu and Bo Wu and Boyu Ni and Braden Hancock and Bram Wasti and Brandon Spence and Brani Stojkovic and Brian Gamido and Britt Montalvo and Carl Parker and Carly Burton and Catalina Mejia and Ce Liu and Changhan Wang and Changkyu Kim and Chao Zhou and Chester Hu and Ching-Hsiang Chu and Chris Cai and Chris Tindal and Christoph Feichtenhofer and Cynthia Gao and Damon Civin and Dana Beaty and Daniel Kreymer and Daniel Li and David Adkins and David Xu and Davide Testuggine and Delia David and Devi Parikh and Diana Liskovich and Didem Foss and Dingkang Wang and Duc Le and Dustin Holland and Edward Dowling and Eissa Jamil and Elaine Montgomery and Eleonora Presani and Emily Hahn and Emily Wood and Eric-Tuan Le and Erik Brinkman and Esteban Arcaute and Evan Dunbar and Evan Smothers and Fei Sun and Felix Kreuk and Feng Tian and Filippos Kokkinos and Firat Ozgenel and Francesco Caggioni and Frank Kanayet and Frank Seide and Gabriela Medina Florez and Gabriella Schwarz and Gada Badeer and Georgia Swee and Gil Halpern and Grant Herman and Grigory Sizov and Guangyi and Zhang and Guna Lakshminarayanan and Hakan Inan and Hamid Shojanazeri and Han Zou and Hannah Wang and Hanwen Zha and Haroun Habeeb and Harrison Rudolph and Helen Suk and Henry Aspegren and Hunter Goldman and Hongyuan Zhan and Ibrahim Damlaj and Igor Molybog and Igor Tufanov and Ilias Leontiadis and Irina-Elena Veliche and Itai Gat and Jake Weissman and James Geboski and James Kohli and Janice Lam and Japhet Asher and Jean-Baptiste Gaya and Jeff Marcus and Jeff Tang and Jennifer Chan and Jenny Zhen and Jeremy Reizenstein and Jeremy Teboul and Jessica Zhong and Jian Jin and Jingyi Yang and Joe Cummings and Jon Carvill and Jon Shepard and Jonathan McPhie and Jonathan Torres and Josh Ginsburg and Junjie Wang and Kai Wu and Kam Hou U and Karan Saxena and Kartikay Khandelwal and Katayoun Zand and Kathy Matosich and Kaushik Veeraraghavan and Kelly Michelena and Keqian Li and Kiran Jagadeesh and Kun Huang and Kunal Chawla and Kyle Huang and Lailin Chen and Lakshya Garg and Lavender A and Leandro Silva and Lee Bell and Lei Zhang and Liangpeng Guo and Licheng Yu and Liron Moshkovich and Luca Wehrstedt and Madian Khabsa and Manav Avalani and Manish Bhatt and Martynas Mankus and Matan Hasson and Matthew Lennie and Matthias Reso and Maxim Groshev and Maxim Naumov and Maya Lathi and Meghan Keneally and Miao Liu and Michael L. Seltzer and Michal Valko and Michelle Restrepo and Mihir Patel and Mik Vyatskov and Mikayel Samvelyan and Mike Clark and Mike Macey and Mike Wang and Miquel Jubert Hermoso and Mo Metanat and Mohammad Rastegari and Munish Bansal and Nandhini Santhanam and Natascha Parks and Natasha White and Navyata Bawa and Nayan Singhal and Nick Egebo and Nicolas Usunier and Nikhil Mehta and Nikolay Pavlovich Laptev and Ning Dong and Norman Cheng and Oleg Chernoguz and Olivia Hart and Omkar Salpekar and Ozlem Kalinli and Parkin Kent and Parth Parekh and Paul Saab and Pavan Balaji and Pedro Rittner and Philip Bontrager and Pierre Roux and Piotr Dollar and Polina Zvyagina and Prashant Ratanchandani and Pritish Yuvraj and Qian Liang and Rachad Alao and Rachel Rodriguez and Rafi Ayub and Raghotham Murthy and Raghu Nayani and Rahul Mitra and Rangaprabhu Parthasarathy and Raymond Li and Rebekkah Hogan and Robin Battey and Rocky Wang and Russ Howes and Ruty Rinott and Sachin Mehta and Sachin Siby and Sai Jayesh Bondu and Samyak Datta and Sara Chugh and Sara Hunt and Sargun Dhillon and Sasha Sidorov and Satadru Pan and Saurabh Mahajan and Saurabh Verma and Seiji Yamamoto and Sharadh Ramaswamy and Shaun Lindsay and Shaun Lindsay and Sheng Feng and Shenghao Lin and Shengxin Cindy Zha and Shishir Patil and Shiva Shankar and Shuqiang Zhang and Shuqiang Zhang and Sinong Wang and Sneha Agarwal and Soji Sajuyigbe and Soumith Chintala and Stephanie Max and Stephen Chen and Steve Kehoe and Steve Satterfield and Sudarshan Govindaprasad and Sumit Gupta and Summer Deng and Sungmin Cho and Sunny Virk and Suraj Subramanian and Sy Choudhury and Sydney Goldman and Tal Remez and Tamar Glaser and Tamara Best and Thilo Koehler and Thomas Robinson and Tianhe Li and Tianjun Zhang and Tim Matthews and Timothy Chou and Tzook Shaked and Varun Vontimitta and Victoria Ajayi and Victoria Montanez and Vijai Mohan and Vinay Satish Kumar and Vishal Mangla and Vlad Ionescu and Vlad Poenaru and Vlad Tiberiu Mihailescu and Vladimir Ivanov and Wei Li and Wenchen Wang and Wenwen Jiang and Wes Bouaziz and Will Constable and Xiaocheng Tang and Xiaojian Wu and Xiaolan Wang and Xilun Wu and Xinbo Gao and Yaniv Kleinman and Yanjun Chen and Ye Hu and Ye Jia and Ye Qi and Yenda Li and Yilin Zhang and Ying Zhang and Yossi Adi and Youngjin Nam and Yu and Wang and Yu Zhao and Yuchen Hao and Yundi Qian and Yunlu Li and Yuzi He and Zach Rait and Zachary DeVito and Zef Rosnbrick and Zhaoduo Wen and Zhenyu Yang and Zhiwei Zhao and Zhiyu Ma},
      year={2024},
      journal={arXiv preprint arXiv:2407.21783},
      eprint={2407.21783},
      archivePrefix={arXiv},
      primaryClass={cs.AI},
      url={https://arxiv.org/abs/2407.21783}, 
}

@misc{gemma4,
    title={Gemma 4 Technical Report}, 
      author={Gemma Team and Sherif El Abd and Vaibhav Aggarwal and Robin Algayres and Alek Andreev and Olivier Bachem and Ian Ballantyne and Cormac Brick and Victor Cărbune and Michelle Casbon and Mayank Chaturvedi and Aditya Chawla and Victor Cotruta and Alice Coucke and Phil Culliton and Robert Dadashi and Lucas Dixon and Mohamed Elhawaty and Utku Evci and Clément Farabet and Johan Ferret and Filippo Galgani and Sertan Girgin and Jean-Bastien Grill and Maarten Grootendorst and Jiaxian Guo and Cassidy Hardin and Yanzhang He and Steven M. Hernandez and Omri Homburger and Léonard Hussenot and Juyeong Ji and Armand Joulin and Aishwarya Kamath and Parnian Kassraie and Olivier Lacombe and Preethi Lahoti and Gaël Liu and Gus Martins and Luciano Martins and Tatiana Matejovicova and Ramona Merhej and Nikola Momchev and Sneha Mondal and Ryan Mullins and Sindhu Raghuram Panyam and Shreya Pathak and Sarah Perrin and André Susano Pinto and Etienne Pot and Angéline Pouget and Alexandre Ramé and Sabela Ramos and Douglas Reid and David Rim and Morgane Rivière and Karsten Roth and Louis Rouillard and Omar Sanseviero and Pier Giuseppe Sessa and Shane Settle and Danila Sinopalnikov and Sara Smoot and Piotr Stanczyk and Andreas Steiner and Lawrence Stewart and Ilya Tolstikhin and Michael Tschannen and Anton Tsitsulin and Nino Vieillard and Renjie Wu and Pingmei Xu and Haichuan Yang and Edouard Yvinec and Biao Zhang and Li Zhang and Joe Zou and Nicolas Aagnes and Abdelrahman Abdelhamed and Jakub Adamek and Shivani Agrawal and Shubham Agrawal and Ibrahim Alabdulmohsin and Jean Baptiste Alayrac and Uri Alon and Chandramouli Amarnath and Ankesh Anand and Chrysovalantis Anastasiou and Setareh Ariafar and François-Xavier Aubet and Kyriakos Axiotis and Federico Barbero and Joelle Barral and Alexei Bendebury and Urs Bergmann and Stanley Bileschi and Kat Black and Mathieu Blondel and Sebastian Borgeaud and Arthur Bražinskas and Ryan Burnell and Robert Busa-Fekete and Mu Cai and Daniele Calandriello and Glenn Cameron and Charlotte Caucheteux and Rahma Chaabouni and Garima Chadha and Jetha Chan and Blake Jianhang Chen and Jesse Chen and Lin Chen and Xu Chen and Derek Cheng and Tzu-hsiang Chien and Nikolai Chinaev and Yi Chou and Zhaohui Chu and Benjamin Coleman and Pooja Consul and Sam Conway-Rahman and Scott Crowell and Dylan Cutler and Vivek Dani and Samira Daruki and Anil Das and Daniel Deutsch and Nishanth Dikkala and Li Ding and Qiuhan Ding and Shenil Dodhia and Konstantin Donhauser and Tulsee Doshi and Anca Dragan and Alex Druinsky and Sahil Dua and Zoltan Egyed and Danielle Eisenbud and Daniel Eppens and Cindy Fan and Bahare Fatemi and Yassir Fathullah and Vlad Feinberg and Milen Ferev and Sebastian Flennerhag and Takumi Fujimoto and João Gabriel Oliveira and Isaac Galatzer-Levy and João Gante and Simon Geisler and Soham Ghosal and Antonious M. Girgis and Tamara von Glehn and Alec Go and Alhaad Gokhale and Alex Grills and Yiming Gu and Mayank Gupta and Pramod Gupta and Guru Guruganesh and Raia Hadsell and Hamza Harkous and Jitendra Harlalka and Demis Hassabis and Anja Hauth and Joe Heyward and Arian Hosseini and Chih-Yang Hsia and I-Hung Hsu and Xiaopeng Huang and Yangsibo Huang and Kevin Hui and Adrian Hutter and Te I and Fotis Iliopoulos and Advait Jain and Ganesh Jawahar and Ziwei Ji and Qilin Jin and Melvin Johnson and Kandarp Joshi and Arun Kandoor and Wang-Cheng Kang and Koray Kavukcuoglu and Mehran Kazemi and Kathleen Kenealy and Amr Khalifa and Phoebe Kirk and Ivan Korotkov and Suraj Kothawade and Vitaly Kovalev and Neel Kovelamudi and Adam Kraft and Ravin Kumar and Vivek Kumar and Harish Kuppam and Justin Lannin and Chen-Yu Lee and Seungji Lee and Dmitry Lepikhin and Alon Levkovitch and Dongdong Li and Qiujia Li and Valentin Liévin and Ethan Lin and Ziqian Lin and Casper Liu and Tianlin Liu and Tianqi Liu and Xin Liu and Ivan Lobov and Mayank Lunayach and Min Ma and Gagan Madan and Andrii Maksai and Eric Malmi and Michal Matuszak and Daniel McDuff and Gaurav Menghani and Maciej Mikuła and Daniil Mirylenka and Karolis Misiunas and Vedant Misra and Andreea Mitran and Kareem Mohamed and Maksim Mukha and Eric Noland and James O'Donnell and Brendan O'Donoghue and Kate Olszewska and Bernett Orlando and Wanqiong Pan and Rina Panigrahy and Unnati Parekh and Nicolas Perez-Nieves and Chunjong Park and Eric Paskie and Liqian Peng and Bryce Petrini and Slav Petrov and Jonas Pfeiffer and Bilal Piot and Martyna Plomecka and Siim Poder and Octavio Ponce and Arijit Pramanik and David Racz and Anish Rajan and Michelle Ramanovich and Anand Rao and Marvin Ritter and Vitor Rodrigues and Evan Rosen and Mikołaj Rybiński and Noveen Sachdeva and Michaël E. Sander and Rohit Sathyanarayana and Sagar Savla and Samuel Schmidgall and Tal Schuster and George Scrivener and Benoit Seguin and Andrew Sellergren and Aliaksei Severyn and Izhak Shafran and Dhruv Shah and Bobak Shahriari and Yuan Shangguan and Ashish Shenoy and Pradeep Shenoy and Rakesh Shivanna and Pauline Sho and Lucas Spangher and Wojciech Stokowiec and Tim Strother and Yao Su and Yinghao Sun and Mukund Sundararajan and Andrea Tacchetti and Mor Hazan Taege and Pouya Tafti and Jean Tarbouriech and Chetan Tekur and Shantanu Thakoor and Rahul Thapa and Madeleine Traverse and Lenart Treven and Tao Tu and Chien Te Tung and Çağlar Ünlü and Petar Veličković and Malini Pooni Venkat and Sagar Gubbi Venkatesh and Vidya Venkiteswaran and Francesco Visin and Alex Vitvitskyi and Kiran Vodrahalli and Weiyi Wang and Xin Wang and Tris Warkentin and Jan Wassenberg and John Wieting and Cindy Wu and Lechao Xiao and Hao Xu and Yuhui Xu and Fuzhao Xue and Arun Yadav and Jun Yan and Antoine Yang and Lin Yang and Ming-Hsuan Yang and Ziyu Ying and Jae Hyeon Yoo and Morteza Zadimoghaddam and Sajjad Zafar and Fred Zhang and Jiageng Zhang and Jianyi Zhang and Xiaofan Zhang and Chao Zhao and David Zhou and Chen Zou},
      year={2026},
      eprint={2607.02770},
      archivePrefix={arXiv},
      primaryClass={cs.CL},
      url={https://arxiv.org/abs/2607.02770}, 
}

@misc{qwen35,
    title={Qwen3.5-Omni Technical Report}, 
      author={Qwen Team},
      year={2026},
      eprint={2604.15804},
      archivePrefix={arXiv},
      primaryClass={cs.CL},
      url={https://arxiv.org/abs/2604.15804}, 
}

@inproceedings{muennighoff2023crosslingual,
     title = "Crosslingual Generalization through Multitask Finetuning",
    author = "Muennighoff, Niklas  and
      Wang, Thomas  and
      Sutawika, Lintang  and
      Roberts, Adam  and
      Biderman, Stella  and
      Le Scao, Teven  and
      Bari, M Saiful  and
      Shen, Sheng  and
      Yong, Zheng Xin  and
      Schoelkopf, Hailey  and
      Tang, Xiangru  and
      Radev, Dragomir  and
      Aji, Alham Fikri  and
      Almubarak, Khalid  and
      Albanie, Samuel  and
      Alyafeai, Zaid  and
      Webson, Albert  and
      Raff, Edward  and
      Raffel, Colin",
    editor = "Rogers, Anna  and
      Boyd-Graber, Jordan  and
      Okazaki, Naoaki",
    booktitle = "Proceedings of the 61st Annual Meeting of the Association for Computational Linguistics (Volume 1: Long Papers)",
    month = jul,
    year = "2023",
    address = "Toronto, Canada",
    publisher = "Association for Computational Linguistics",
    url = "https://aclanthology.org/2023.acl-long.891/",
    doi = "10.18653/v1/2023.acl-long.891",
    pages = "15991--16111"
}

@misc{banglallama,
  title  = {{BanglaLLama-3.1-8b-bangla-alpaca-orca-instruct-v0.0.1}},
  author = {{BanglaLLM}},
  year   = {2024},
  url    = {https://huggingface.co/BanglaLLM/BanglaLLama-3.1-8b-bangla-alpaca-orca-instruct-v0.0.1}
}

@article{nllb2022,
   title={No Language Left Behind: Scaling Human-Centered Machine Translation}, 
      author={NLLB Team and Marta R. Costa-jussà and James Cross and Onur Çelebi and Maha Elbayad and Kenneth Heafield and Kevin Heffernan and Elahe Kalbassi and Janice Lam and Daniel Licht and Jean Maillard and Anna Sun and Skyler Wang and Guillaume Wenzek and Al Youngblood and Bapi Akula and Loic Barrault and Gabriel Mejia Gonzalez and Prangthip Hansanti and John Hoffman and Semarley Jarrett and Kaushik Ram Sadagopan and Dirk Rowe and Shannon Spruit and Chau Tran and Pierre Andrews and Necip Fazil Ayan and Shruti Bhosale and Sergey Edunov and Angela Fan and Cynthia Gao and Vedanuj Goswami and Francisco Guzmán and Philipp Koehn and Alexandre Mourachko and Christophe Ropers and Safiyyah Saleem and Holger Schwenk and Jeff Wang},
      year={2022},
      journal={arXiv preprint arXiv:2207.04672},
      eprint={2207.04672},
      archivePrefix={arXiv},
      primaryClass={cs.CL},
      url={https://arxiv.org/abs/2207.04672}, 
}

@inproceedings{kwon2023vllm,
 author = {Kwon, Woosuk and Li, Zhuohan and Zhuang, Siyuan and Sheng, Ying and Zheng, Lianmin and Yu, Cody Hao and Gonzalez, Joseph and Zhang, Hao and Stoica, Ion},
title = {Efficient Memory Management for Large Language Model Serving with PagedAttention},
year = {2023},
isbn = {9798400702297},
publisher = {Association for Computing Machinery},
address = {New York, NY, USA},
url = {https://doi.org/10.1145/3600006.3613165},
doi = {10.1145/3600006.3613165},
booktitle = {Proceedings of the 29th Symposium on Operating Systems Principles},
pages = {611–626},
numpages = {16},
location = {Koblenz, Germany},
series = {SOSP '23}
}

@article{kriegeskorte2008rsa,
 author={Kriegeskorte, Nikolaus  and Mur, Marieke  and Bandettini, Peter A.},
           
title={Representational similarity analysis - connecting the branches of systems neuroscience},
          
journal={Frontiers in Systems Neuroscience},
          
volume={Volume 2 - 2008},
  
year={2008},
  
url={https://www.frontiersin.org/journals/systems-neuroscience/articles/10.3389/neuro.06.004.2008},
  
doi={10.3389/neuro.06.004.2008},
  
issn={1662-5137},
}

@article{mantel1967,
 author = {Mantel, Nathan},
    title = {The Detection of Disease Clustering and a Generalized Regression Approach},
    journal = {Cancer Research},
    volume = {27},
    number = {2 Part 1},
    pages = {209-220},
    year = {1967},
    month = {02},
    issn = {0008-5472},
    eprint = {https://aacrjournals.org/cancerres/article-pdf/27/2_Part_1/209/2382183/cr0272p10209.pdf}
}

@inproceedings{hu2022lora,
     title={Lo{RA}: Low-Rank Adaptation of Large Language Models},
author={Edward J Hu and yelong shen and Phillip Wallis and Zeyuan Allen-Zhu and Yuanzhi Li and Shean Wang and Lu Wang and Weizhu Chen},
booktitle={International Conference on Learning Representations},
year={2022},
url={https://openreview.net/forum?id=nZeVKeeFYf9}
}

@inproceedings{lui2012langid,
   title = "langid.py: An Off-the-shelf Language Identification Tool",
    author = "Lui, Marco  and
      Baldwin, Timothy",
    editor = "Zhang, Min",
    booktitle = "Proceedings of the {ACL} 2012 System Demonstrations",
    month = jul,
    year = "2012",
    address = "Jeju Island, Korea",
    publisher = "Association for Computational Linguistics",
    url = "https://aclanthology.org/P12-3005/",
    pages = "25--30"
}

@inproceedings{singh2025globalmmlu,
   title = "Global {MMLU}: Understanding and Addressing Cultural and Linguistic Biases in Multilingual Evaluation",
    author = "Singh, Shivalika  and
      Romanou, Angelika  and
      Fourrier, Cl{\'e}mentine  and
      Adelani, David Ifeoluwa  and
      Ngui, Jian Gang  and
      Vila-Suero, Daniel  and
      Limkonchotiwat, Peerat  and
      Marchisio, Kelly  and
      Leong, Wei Qi  and
      Susanto, Yosephine  and
      Ng, Raymond  and
      Longpre, Shayne  and
      Ruder, Sebastian  and
      Ko, Wei-Yin  and
      Bosselut, Antoine  and
      Oh, Alice  and
      Martins, Andre  and
      Choshen, Leshem  and
      Ippolito, Daphne  and
      Ferrante, Enzo  and
      Fadaee, Marzieh  and
      Ermis, Beyza  and
      Hooker, Sara",
    editor = "Che, Wanxiang  and
      Nabende, Joyce  and
      Shutova, Ekaterina  and
      Pilehvar, Mohammad Taher",
    booktitle = "Proceedings of the 63rd Annual Meeting of the Association for Computational Linguistics (Volume 1: Long Papers)",
    month = jul,
    year = "2025",
    address = "Vienna, Austria",
    publisher = "Association for Computational Linguistics",
    url = "https://aclanthology.org/2025.acl-long.919/",
    doi = "10.18653/v1/2025.acl-long.919",
    pages = "18761--18799",
    ISBN = "979-8-89176-251-0"
}

@article{dang2024ayaexpanse,
   title={Aya Expanse: Combining Research Breakthroughs for a New Multilingual Frontier}, 
      author={John Dang and Shivalika Singh and Daniel D'souza and Arash Ahmadian and Alejandro Salamanca and Madeline Smith and Aidan Peppin and Sungjin Hong and Manoj Govindassamy and Terrence Zhao and Sandra Kublik and Meor Amer and Viraat Aryabumi and Jon Ander Campos and Yi-Chern Tan and Tom Kocmi and Florian Strub and Nathan Grinsztajn and Yannis Flet-Berliac and Acyr Locatelli and Hangyu Lin and Dwarak Talupuru and Bharat Venkitesh and David Cairuz and Bowen Yang and Tim Chung and Wei-Yin Ko and Sylvie Shang Shi and Amir Shukayev and Sammie Bae and Aleksandra Piktus and Roman Castagné and Felipe Cruz-Salinas and Eddie Kim and Lucas Crawhall-Stein and Adrien Morisot and Sudip Roy and Phil Blunsom and Ivan Zhang and Aidan Gomez and Nick Frosst and Marzieh Fadaee and Beyza Ermis and Ahmet Üstün and Sara Hooker},
      year={2024},
      journal={arXiv preprint arXiv:2412.04261},
      eprint={2412.04261},
      archivePrefix={arXiv},
      primaryClass={cs.CL},
      url={https://arxiv.org/abs/2412.04261}, 
}

@inproceedings{deng2024multijail,
     title={Multilingual Jailbreak Challenges in Large Language Models},
author={Yue Deng and Wenxuan Zhang and Sinno Jialin Pan and Lidong Bing},
booktitle={The Twelfth International Conference on Learning Representations},
year={2024},
url={https://openreview.net/forum?id=vESNKdEMGp} 
}

@inproceedings{rottger2024xstest,
  title = "{XST}est: A Test Suite for Identifying Exaggerated Safety Behaviours in Large Language Models",
    author = {R{\"o}ttger, Paul  and
      Kirk, Hannah  and
      Vidgen, Bertie  and
      Bianchi, Federico  and
      Hovy, Dirk},
    editor = "Duh, Kevin  and
      Gomez, Helena  and
      Bethard, Steven",
    booktitle = "Proceedings of the 2024 Conference of the North American Chapter of the Association for Computational Linguistics: Human Language Technologies (Volume 1: Long Papers)",
    month = jun,
    year = "2024",
    address = "Mexico City, Mexico",
    publisher = "Association for Computational Linguistics",
    url = "https://aclanthology.org/2024.naacl-long.301/",
    doi = "10.18653/v1/2024.naacl-long.301",
    pages = "5377--5400"
}

@misc{nostalgebraist2020logitlens,
  title        = {Interpreting {GPT}: the logit lens},
  author       = {{nostalgebraist}},
  year         = {2020},
  howpublished = {LessWrong},
  url          = {https://www.lesswrong.com/posts/AcKRB8wDpdaN6v6ru/interpreting-gpt-the-logit-lens}
}

@misc{perez2023discovering,
    title = "Discovering Language Model Behaviors with Model-Written Evaluations",
    author = "Perez, Ethan  and
      Ringer, Sam  and
      Lukosiute, Kamile  and
      Nguyen, Karina  and
      Chen, Edwin  and
      Heiner, Scott  and
      Pettit, Craig  and
      Olsson, Catherine  and
      Kundu, Sandipan  and
      Kadavath, Saurav  and
      Jones, Andy  and
      Chen, Anna  and
      Mann, Benjamin  and
      Israel, Brian  and
      Seethor, Bryan  and
      McKinnon, Cameron  and
      Olah, Christopher  and
      Yan, Da  and
      Amodei, Daniela  and
      Amodei, Dario  and
      Drain, Dawn  and
      Li, Dustin  and
      Tran-Johnson, Eli  and
      Khundadze, Guro  and
      Kernion, Jackson  and
      Landis, James  and
      Kerr, Jamie  and
      Mueller, Jared  and
      Hyun, Jeeyoon  and
      Landau, Joshua  and
      Ndousse, Kamal  and
      Goldberg, Landon  and
      Lovitt, Liane  and
      Lucas, Martin  and
      Sellitto, Michael  and
      Zhang, Miranda  and
      Kingsland, Neerav  and
      Elhage, Nelson  and
      Joseph, Nicholas  and
      Mercado, Noemi  and
      DasSarma, Nova  and
      Rausch, Oliver  and
      Larson, Robin  and
      McCandlish, Sam  and
      Johnston, Scott  and
      Kravec, Shauna  and
      El Showk, Sheer  and
      Lanham, Tamera  and
      Telleen-Lawton, Timothy  and
      Brown, Tom  and
      Henighan, Tom  and
      Hume, Tristan  and
      Bai, Yuntao  and
      Hatfield-Dodds, Zac  and
      Clark, Jack  and
      Bowman, Samuel R.  and
      Askell, Amanda  and
      Grosse, Roger  and
      Hernandez, Danny  and
      Ganguli, Deep  and
      Hubinger, Evan  and
      Schiefer, Nicholas  and
      Kaplan, Jared",
    editor = "Rogers, Anna  and
      Boyd-Graber, Jordan  and
      Okazaki, Naoaki",
    booktitle = "Findings of the Association for Computational Linguistics: ACL 2023",
    month = jul,
    year = "2023",
    address = "Toronto, Canada",
    publisher = "Association for Computational Linguistics",
    url = "https://aclanthology.org/2023.findings-acl.847/",
    doi = "10.18653/v1/2023.findings-acl.847",
    pages = "13387--13434" 
}

@article{russell1980circumplex,
  title   = {A Circumplex Model of Affect},
  author  = {Russell, James A.},
  journal = {Journal of Personality and Social Psychology},
  volume  = {39},
  number  = {6},
  pages   = {1161--1178},
  year    = {1980}
}

@inproceedings{mikolov2013regularities,
 title = "Linguistic Regularities in Continuous Space Word Representations",
    author = "Mikolov, Tomas  and
      Yih, Wen-tau  and
      Zweig, Geoffrey",
    editor = "Vanderwende, Lucy  and
      Daum{\'e} III, Hal  and
      Kirchhoff, Katrin",
    booktitle = "Proceedings of the 2013 Conference of the {N}orth {A}merican Chapter of the {A}ssociation for {C}omputational {L}inguistics: Human Language Technologies",
    month = jun,
    year = "2013",
    address = "Atlanta, Georgia",
    publisher = "Association for Computational Linguistics",
    url = "https://aclanthology.org/N13-1090/",
    pages = "746--751"
}

@article{vanderweij2024extending,
   title={Extending Activation Steering to Broad Skills and Multiple Behaviours}, 
      author={Teun van der Weij and Massimo Poesio and Nandi Schoots},
      year={2024},
      journal={arXiv preprint arXiv:2403.05767},
      eprint={2403.05767},
      archivePrefix={arXiv},
      primaryClass={cs.LG},
      url={https://arxiv.org/abs/2403.05767}, 
}

@inproceedings{wu2025semantichub,
  title={The Semantic Hub Hypothesis: Language Models Share Semantic Representations Across Languages and Modalities},
author={Zhaofeng Wu and Xinyan Velocity Yu and Dani Yogatama and Jiasen Lu and Yoon Kim},
booktitle={The Thirteenth International Conference on Learning Representations},
year={2025},
url={https://openreview.net/forum?id=FrFQpAgnGE},
}

@article{jeong2026shared,
   title={Shared Emotion Geometry Across Small Language Models: A Cross-Architecture Study of Representation, Behavior, and Methodological Confounds}, 
      author={Jihoon Jeong},
      year={2026},
      journal={arXiv preprint arXiv:2604.11050},
      eprint={2604.11050},
      archivePrefix={arXiv},
      primaryClass={cs.CL},
      url={https://arxiv.org/abs/2604.11050}, 
}

@article{hollowell2026replicating,
     title={Replicating the Geometry of Emotion Representations in a Base Open-Weights Model}, 
      author={Adam Hollowell},
      year={2026},
      journal={arXiv preprint arXiv:2609.22208},
      eprint={2609.22208},
      archivePrefix={arXiv},
      primaryClass={cs.CL},
      url={https://arxiv.org/abs/2609.22208},
}

@article{wu2025aishares,
    title={AI shares emotion with humans across languages and cultures}, 
      author={Xiuwen Wu and Hao Wang and Zhiang Yan and Xiaohan Tang and Pengfei Xu and Wai-Ting Siok and Ping Li and Jia-Hong Gao and Bingjiang Lyu and Lang Qin},
      year={2025},
      journal={arXiv preprint arXiv:2506.13978},
      eprint={2506.13978},
      archivePrefix={arXiv},
      primaryClass={cs.CL},
      url={https://arxiv.org/abs/2506.13978}, 
}

@inproceedings{xue2026functional,
  title={Cross-lingual Functional Vectors for Emotion Detection in Large Language Models},
  author={Xue, Jieying and Nguyen, Phuong Minh and Nguyen, Minh Le and Okada, Shogo},
  booktitle={Findings of the Association for Computational Linguistics: EMNLP 2026},
  year={2026},
  url={https://arxiv.org/abs/2608.29613}
}

@inproceedings{singh2026lost,
  title = "Lost in Activations: A Neuron-level Analysis of Encoders for Cross-Lingual Emotion Detection",
    author = "Singh, Pranaydeep  and
      De Clercq, Orphee  and
      Lefever, Els",
    editor = "Demberg, Vera  and
      Inui, Kentaro  and
      Marquez, Llu{\'i}s",
    booktitle = "Proceedings of the 19th Conference of the {E}uropean Chapter of the {A}ssociation for {C}omputational {L}inguistics (Volume 2: Short Papers)",
    month = mar,
    year = "2026",
    address = "Rabat, Morocco",
    publisher = "Association for Computational Linguistics",
    url = "https://aclanthology.org/2026.eacl-short.9/",
    doi = "10.18653/v1/2026.eacl-short.9",
    pages = "154--159",
    ISBN = "979-8-89176-381-4"
}

@inproceedings{maheswaran2026unified,
 title = "A Unified View on Emotion Representation in Large Language Models",
    author = "Maheswaran, Aishwarya  and
      Desarkar, Maunendra Sankar",
    editor = "Demberg, Vera  and
      Inui, Kentaro  and
      Marquez, Llu{\'i}s",
    booktitle = "Proceedings of the 19th Conference of the {E}uropean Chapter of the {A}ssociation for {C}omputational {L}inguistics (Volume 1: Long Papers)",
    month = mar,
    year = "2026",
    address = "Rabat, Morocco",
    publisher = "Association for Computational Linguistics",
    url = "https://aclanthology.org/2026.eacl-long.165/",
    doi = "10.18653/v1/2026.eacl-long.165",
    pages = "3589--3610",
    ISBN = "979-8-89176-380-7"
}

@article{russell1977three,
  title = {Evidence for a three-factor theory of emotions},
journal = {Journal of Research in Personality},
volume = {11},
number = {3},
pages = {273-294},
year = {1977},
issn = {0092-6566},
doi = {https://doi.org/10.1016/0092-6566(77)90037-X},
url = {https://www.sciencedirect.com/science/article/pii/009265667790037X},
author = {James A Russell and Albert Mehrabian}
}

@inproceedings{buechel2017emobank,
    title = "{E}mo{B}ank: Studying the Impact of Annotation Perspective and Representation Format on Dimensional Emotion Analysis",
    author = "Buechel, Sven  and
      Hahn, Udo",
    editor = "Lapata, Mirella  and
      Blunsom, Phil  and
      Koller, Alexander",
    booktitle = "Proceedings of the 15th Conference of the {E}uropean Chapter of the {A}ssociation for {C}omputational {L}inguistics: Volume 2, Short Papers",
    month = apr,
    year = "2017",
    address = "Valencia, Spain",
    publisher = "Association for Computational Linguistics",
    url = "https://aclanthology.org/E17-2092/",
    pages = "578--585"
}

@article{troiano2023appraisal,
     title = "Dimensional Modeling of Emotions in Text with Appraisal Theories: Corpus Creation, Annotation Reliability, and Prediction",
    author = {Troiano, Enrica  and
      Oberl{\"a}nder, Laura  and
      Klinger, Roman},
    journal = "Computational Linguistics",
    volume = "49",
    number = "1",
    month = mar,
    year = "2023",
    address = "Cambridge, MA",
    publisher = "MIT Press",
    url = "https://aclanthology.org/2023.cl-1.1/",
    doi = "10.1162/coli_a_00461",
    pages = "1--72"
}

@inproceedings{kornblith2019similarity,
  title={Similarity of Neural Network Representations Revisited}, 
      author={Simon Kornblith and Mohammad Norouzi and Honglak Lee and Geoffrey Hinton},
      year={2019},
      booktitle={Proceedings of the 36th International Conference on Machine Learning},
      eprint={1905.00414},
      archivePrefix={arXiv},
      primaryClass={cs.LG},
      url={https://arxiv.org/abs/1905.00414}, 
}

@inproceedings{mohammad2018vad,
    title = "Obtaining Reliable Human Ratings of Valence, Arousal, and Dominance for 20,000 {E}nglish Words",
    author = "Mohammad, Saif",
    editor = "Gurevych, Iryna  and
      Miyao, Yusuke",
    booktitle = "Proceedings of the 56th Annual Meeting of the {A}ssociation for {C}omputational {L}inguistics (Volume 1: Long Papers)",
    month = jul,
    year = "2018",
    address = "Melbourne, Australia",
    publisher = "Association for Computational Linguistics",
    url = "https://aclanthology.org/P18-1017/",
    doi = "10.18653/v1/P18-1017",
    pages = "174--184"
}

@article{zou2023universal,
  title={Universal and Transferable Adversarial Attacks on Aligned Language Models},
  author={Zou, Andy and Wang, Zifan and Carlini, Nicholas and Nasr, Milad and Kolter, J. Zico and Fredrikson, Matt},
  journal={arXiv preprint arXiv:2307.15043},
  year={2023}
}

@misc{taori2023alpaca,
  title={Stanford {A}lpaca: An Instruction-following {LLaMA} model},
  author={Taori, Rohan and Gulrajani, Ishaan and Zhang, Tianyi and Dubois, Yann and Li, Xuechen and Guestrin, Carlos and Liang, Percy and Hashimoto, Tatsunori B.},
  howpublished={\url{https://github.com/tatsu-lab/stanford_alpaca}},
  year={2023}
}

@article{pedregosa2011scikit,
  title={Scikit-learn: Machine Learning in {P}ython},
  author={Pedregosa, Fabian and Varoquaux, Ga{\"e}l and Gramfort, Alexandre and Michel, Vincent and Thirion, Bertrand and Grisel, Olivier and Blondel, Mathieu and Prettenhofer, Peter and Weiss, Ron and Dubourg, Vincent and Vanderplas, Jake and Passos, Alexandre and Cournapeau, David and Brucher, Matthieu and Perrot, Matthieu and Duchesnay, {\'E}douard},
  journal={Journal of Machine Learning Research},
  volume={12},
  pages={2825--2830},
  year={2011}
}

@inproceedings{wolf2020transformers,
  title={Transformers: State-of-the-Art Natural Language Processing},
  author={Wolf, Thomas and Debut, Lysandre and Sanh, Victor and Chaumond, Julien and Delangue, Clement and Moi, Anthony and Cistac, Pierric and Rault, Tim and Louf, R{\'e}mi and Funtowicz, Morgan and Davison, Joe and Shleifer, Sam and von Platen, Patrick and Ma, Clara and Jernite, Yacine and Plu, Julien and Xu, Canwen and Le Scao, Teven and Gugger, Sylvain and Drame, Mariama and Lhoest, Quentin and Rush, Alexander M.},
  booktitle={Proceedings of the 2020 Conference on Empirical Methods in Natural Language Processing: System Demonstrations},
  pages={38--45},
  year={2020}
}

@inproceedings{wang2025refusaluniversal,
  title={Refusal Direction is Universal Across Safety-Aligned Languages},
  author={Wang, Xinpeng and Wang, Mingyang and Liu, Yihong and Sch{\"u}tze, Hinrich and Plank, Barbara},
  booktitle={Advances in Neural Information Processing Systems},
  year={2025}
}

@article{liu2026figurative,
  title={Cross-Lingual Steering for Figurative Language Generation},
  author={Liu, Linfeng and Zhan, Tiffany and Yao, Louie Hong and Ghosh, Saptarshi and Jiang, Tianyu},
  journal={arXiv preprint arXiv:2605.30443},
  year={2026}
}

@article{stein2026babelsteering,
  title={{BabelSteering}: Multilingual Safety Alignment via {E}nglish Steering Vectors},
  author={Stein, Emma V. and Meier, Dominik and Ruas, Terry and Wahle, Jan Philip and Gipp, Bela},
  journal={arXiv preprint arXiv:2608.16577},
  year={2026}
}

@inproceedings{cegin2026steerit,
  title={Want Better Synthetic Data? Steer It: Activation Steering for Low-Resource Language Generation},
  author={Cegin, Jan and Gurgurov, Daniil and Ghussin, Yusser Al and Ostermann, Simon},
  booktitle={Proceedings of the 2026 Conference on Empirical Methods in Natural Language Processing},
  year={2026},
  url={https://arxiv.org/abs/2606.18389}
}

@inproceedings{reichman2026emotions,
  title={Emotions Where Art Thou: Understanding and Characterizing the Emotional Latent Space of Large Language Models},
  author={Reichman, Benjamin and Avsian, Adar and Heck, Larry},
  booktitle={International Conference on Learning Representations},
  year={2026}
}

@misc{zach2026emotionscope,
  title={{EmotionScope}},
  author={Zach, Aidan},
  howpublished={GitHub repository, \url{https://github.com/AidanZach/EmotionScope}},
  year={2026}
}

@misc{faisal2024banglish,
  author = {Faisal, Moshiur Rahman and Shifa, Ashrin Mobashira and Rahman, Md Hasibur and Uddin, Mohammed Arif and Rahman, Rashedur M.},
  title = {Bengali \& {Banglish}: A Monolingual Dataset for Emotion Detection in Linguistically Diverse Contexts},
  year = {2024},
  howpublished = {Mendeley Data, V2},
  doi = {10.17632/4dnrwbxt8n.2}
}
